\documentclass[11pt]{article}
\usepackage[margin=1in]{geometry}
\usepackage[T1]{fontenc}
\usepackage[utf8]{inputenc}
\usepackage{lmodern}
\usepackage{microtype}
\usepackage[round]{natbib}
\usepackage{booktabs,array,amsmath,amsfonts,graphicx,xcolor,placeins,float,tabularx}
\usepackage{caption}
\definecolor{thawblue}{HTML}{2A78D6}
\definecolor{thaworange}{HTML}{EB6834}
\definecolor{thawaqua}{HTML}{1BAF7A}
\definecolor{thawviolet}{HTML}{4A3AA7}
\definecolor{thawgray}{HTML}{6B6A66}
\usepackage{listings}
\usepackage{tikz}
\usetikzlibrary{positioning,fit,arrows.meta,calc,shapes.geometric,decorations.pathreplacing,backgrounds}
\usepackage[hidelinks]{hyperref}
\hypersetup{
  pdftitle={Thaw: A Continuous-Time World for Cooperative AI Research},
  pdfauthor={Jeffrey Kent and Robert Ronan and Gerasimos Lampouras},
  pdfsubject={A configurable real-time cooperative environment for language-model, learned, scripted and human agents},
  pdfkeywords={multi-agent environments, language-model agents, real-time decision making, human-AI teaming}
}
\usepackage{url}
\newif\ifthawarxiv
\thawarxivtrue

\newcommand{\LedgerError}[1]{%
  \GenericError{}{Missing number macro: #1}{A number macro used by the text is missing.}{Rebuild the macro files, then build again.}%
}

\makeatletter
\newcommand{\ledgerinput}[1]{%
  \IfFileExists{#1}{\input{#1}\relax}{%
    \LedgerError{the generated macro file #1 does not exist}%
  }%
}
\makeatother

\newcommand{\RequireLedgerMacro}[1]{%
  \ifcsname #1\endcsname\else
    \LedgerError{%
      the number macro \string\#1\space is not defined. The generated tables
      reference it, the ledger does not define it%
    }%
  \fi
}

\newcommand{\ledgernum}[1]{%
  \ifcsname #1\endcsname
    \csname #1\endcsname
  \else
    \LedgerError{the number macro \string\#1\space is not defined}%
  \fi
}

\newcommand{\provlabel}[1]{\textsc{\lowercase{#1}}}
\newcommand{\prov}[3]{%
  \par\smallskip\noindent
  {\footnotesize
   \provlabel{provenance}\;
   n #1;\;
   seeds #2;\;
   #3.%
  }%
}

\newcommand{\newterm}[1]{\textbf{#1}}

\newcommand{\numLunaEOneThreeThreeBFiveZeroPausedLowMean}{0.888}
\newcommand{\numLunaEOneThreeThreeBFiveZeroPausedLowCiLo}{0.663}
\newcommand{\numLunaEOneThreeThreeBFiveZeroPausedLowCiHi}{1.000}

\newcommand{\numLunaEOneThreeThreeBFiveZeroPausedLowN}{4}

\newcommand{\numLunaEOneSixZeroSOneThreeZeroBFiveZeroPausedHighMean}{1.000}

\newcommand{\numLunaEOneSixZeroSOneThreeZeroBFiveZeroPausedHighN}{6}

\newcommand{\numLunaEOneSixZeroSOneThreeZeroBFiveZeroPausedLowMean}{0.748}
\newcommand{\numLunaEOneSixZeroSOneThreeZeroBFiveZeroPausedLowCiLo}{0.604}
\newcommand{\numLunaEOneSixZeroSOneThreeZeroBFiveZeroPausedLowCiHi}{0.862}

\newcommand{\numLunaEOneSixZeroSOneThreeZeroBFiveZeroPausedLowN}{10}

\newcommand{\numLunaFloodrThreePausedLowMean}{0.634}
\newcommand{\numLunaFloodrThreePausedLowCiLo}{0.347}
\newcommand{\numLunaFloodrThreePausedLowCiHi}{0.896}

\newcommand{\numLunaFloodrThreePausedLowN}{3}

\newcommand{\numLunaLatstressInjectedFTwoLowMean}{0.986}
\newcommand{\numLunaLatstressInjectedFTwoLowCiLo}{0.958}
\newcommand{\numLunaLatstressInjectedFTwoLowCiHi}{1.000}

\newcommand{\numLunaLatstressInjectedFTwoLowN}{10}
\newcommand{\numLunaLatstressInjectedFTwoLowGap}{10.2}

\newcommand{\numLunaLatstressInjectedFThreeLowMean}{0.490}
\newcommand{\numLunaLatstressInjectedFThreeLowCiLo}{0.452}
\newcommand{\numLunaLatstressInjectedFThreeLowCiHi}{0.528}

\newcommand{\numLunaLatstressInjectedFThreeLowN}{10}
\newcommand{\numLunaLatstressInjectedFThreeLowGap}{18.8}

\newcommand{\numLunaLatstressInjectedFThreeLowCOneTwoFiveMean}{1.000}

\newcommand{\numLunaLatstressInjectedFThreeLowCOneTwoFiveN}{5}
\newcommand{\numLunaLatstressInjectedFThreeLowCOneTwoFiveGap}{3.0}

\newcommand{\numLunaLatstressInjectedFThreeLowUOneFiveZeroZeroMean}{0.520}
\newcommand{\numLunaLatstressInjectedFThreeLowUOneFiveZeroZeroCiLo}{0.468}
\newcommand{\numLunaLatstressInjectedFThreeLowUOneFiveZeroZeroCiHi}{0.579}

\newcommand{\numLunaLatstressInjectedFThreeLowUOneFiveZeroZeroN}{10}
\newcommand{\numLunaLatstressInjectedFThreeLowUOneFiveZeroZeroGap}{18.0}

\newcommand{\numLunaLatstressInjectedFThreeLowUSevenFiveZeroMean}{0.968}
\newcommand{\numLunaLatstressInjectedFThreeLowUSevenFiveZeroCiLo}{0.910}
\newcommand{\numLunaLatstressInjectedFThreeLowUSevenFiveZeroCiHi}{1.000}

\newcommand{\numLunaLatstressInjectedFThreeLowUSevenFiveZeroN}{10}
\newcommand{\numLunaLatstressInjectedFThreeLowUSevenFiveZeroGap}{8.0}

\newcommand{\numLunaLatstressInjectedFFourLowMean}{0.380}
\newcommand{\numLunaLatstressInjectedFFourLowCiLo}{0.361}
\newcommand{\numLunaLatstressInjectedFFourLowCiHi}{0.399}

\newcommand{\numLunaLatstressInjectedFFourLowN}{10}
\newcommand{\numLunaLatstressInjectedFFourLowGap}{30.5}

\newcommand{\numLunaLatstressPausedLowMean}{1.000}

\newcommand{\numLunaLatstressPausedLowN}{10}
\newcommand{\numLunaLatstressPausedLowGap}{4.0}

\newcommand{\numLunaLatstressReplayFThreeLowMean}{0.468}
\newcommand{\numLunaLatstressReplayFThreeLowCiLo}{0.447}
\newcommand{\numLunaLatstressReplayFThreeLowCiHi}{0.491}

\newcommand{\numLunaLatstressReplayFThreeLowN}{39}
\newcommand{\numLunaLatstressReplayFThreeLowGap}{19.0}

\newcommand{\numLunaLatstressReplayFFourLowMean}{0.370}
\newcommand{\numLunaLatstressReplayFFourLowCiLo}{0.356}
\newcommand{\numLunaLatstressReplayFFourLowCiHi}{0.383}

\newcommand{\numLunaLatstressReplayFFourLowN}{39}
\newcommand{\numLunaLatstressReplayFFourLowGap}{27.0}

\newcommand{\numLunaThawPausedLowMean}{0.790}
\newcommand{\numLunaThawPausedLowCiLo}{0.678}
\newcommand{\numLunaThawPausedLowCiHi}{0.936}

\newcommand{\numLunaThawPausedLowN}{4}

\newcommand{\numNemotronEOneThreeThreeBFiveZeroPausedHighMean}{0.535}
\newcommand{\numNemotronEOneThreeThreeBFiveZeroPausedHighCiLo}{0.491}
\newcommand{\numNemotronEOneThreeThreeBFiveZeroPausedHighCiHi}{0.575}

\newcommand{\numNemotronEOneThreeThreeBFiveZeroPausedHighN}{7}

\newcommand{\numNemotronEOneThreeThreeBFiveZeroPausedLowMean}{0.356}
\newcommand{\numNemotronEOneThreeThreeBFiveZeroPausedLowCiLo}{0.316}
\newcommand{\numNemotronEOneThreeThreeBFiveZeroPausedLowCiHi}{0.397}

\newcommand{\numNemotronEOneThreeThreeBFiveZeroPausedLowN}{9}

\newcommand{\numNemotronEOneSixZeroSOneThreeZeroBFiveZeroPausedLowMean}{0.255}
\newcommand{\numNemotronEOneSixZeroSOneThreeZeroBFiveZeroPausedLowCiLo}{0.245}
\newcommand{\numNemotronEOneSixZeroSOneThreeZeroBFiveZeroPausedLowCiHi}{0.267}

\newcommand{\numNemotronEOneSixZeroSOneThreeZeroBFiveZeroPausedLowN}{9}

\newcommand{\numNemotronFloodrThreePausedLowMean}{0.317}
\newcommand{\numNemotronFloodrThreePausedLowCiLo}{0.294}
\newcommand{\numNemotronFloodrThreePausedLowCiHi}{0.337}

\newcommand{\numNemotronFloodrThreePausedLowN}{5}

\newcommand{\numNemotronLatstressInjectedFOneLowNpostMean}{0.585}
\newcommand{\numNemotronLatstressInjectedFOneLowNpostCiLo}{0.532}
\newcommand{\numNemotronLatstressInjectedFOneLowNpostCiHi}{0.642}

\newcommand{\numNemotronLatstressInjectedFOneLowNpostN}{10}
\newcommand{\numNemotronLatstressInjectedFOneLowNpostGap}{11.0}

\newcommand{\numNemotronLatstressInjectedFTwoLowNpostMean}{0.427}
\newcommand{\numNemotronLatstressInjectedFTwoLowNpostCiLo}{0.400}
\newcommand{\numNemotronLatstressInjectedFTwoLowNpostCiHi}{0.457}

\newcommand{\numNemotronLatstressInjectedFTwoLowNpostN}{10}
\newcommand{\numNemotronLatstressInjectedFTwoLowNpostGap}{22.5}

\newcommand{\numNemotronLatstressInjectedFThreeLowCOneTwoFiveMean}{0.636}
\newcommand{\numNemotronLatstressInjectedFThreeLowCOneTwoFiveCiLo}{0.426}
\newcommand{\numNemotronLatstressInjectedFThreeLowCOneTwoFiveCiHi}{0.813}

\newcommand{\numNemotronLatstressInjectedFThreeLowCOneTwoFiveN}{5}
\newcommand{\numNemotronLatstressInjectedFThreeLowCOneTwoFiveGap}{3.0}

\newcommand{\numNemotronLatstressInjectedFThreeLowNpostMean}{0.327}
\newcommand{\numNemotronLatstressInjectedFThreeLowNpostCiLo}{0.310}
\newcommand{\numNemotronLatstressInjectedFThreeLowNpostCiHi}{0.345}

\newcommand{\numNemotronLatstressInjectedFThreeLowNpostN}{10}
\newcommand{\numNemotronLatstressInjectedFThreeLowNpostGap}{31.5}

\newcommand{\numNemotronLatstressInjectedFThreeLowUOneFiveZeroZeroMean}{0.382}
\newcommand{\numNemotronLatstressInjectedFThreeLowUOneFiveZeroZeroCiLo}{0.348}
\newcommand{\numNemotronLatstressInjectedFThreeLowUOneFiveZeroZeroCiHi}{0.413}

\newcommand{\numNemotronLatstressInjectedFThreeLowUOneFiveZeroZeroN}{10}
\newcommand{\numNemotronLatstressInjectedFThreeLowUOneFiveZeroZeroGap}{22.5}

\newcommand{\numNemotronLatstressInjectedFThreeLowUSevenFiveZeroMean}{0.509}
\newcommand{\numNemotronLatstressInjectedFThreeLowUSevenFiveZeroCiLo}{0.475}
\newcommand{\numNemotronLatstressInjectedFThreeLowUSevenFiveZeroCiHi}{0.538}

\newcommand{\numNemotronLatstressInjectedFThreeLowUSevenFiveZeroN}{10}
\newcommand{\numNemotronLatstressInjectedFThreeLowUSevenFiveZeroGap}{13.0}

\newcommand{\numNemotronLatstressPausedLowMean}{0.719}
\newcommand{\numNemotronLatstressPausedLowCiLo}{0.563}
\newcommand{\numNemotronLatstressPausedLowCiHi}{0.879}

\newcommand{\numNemotronLatstressPausedLowN}{6}
\newcommand{\numNemotronLatstressPausedLowGap}{1.0}

\newcommand{\numNemotronLatstressReplayFThreeLowMean}{0.322}
\newcommand{\numNemotronLatstressReplayFThreeLowCiLo}{0.306}
\newcommand{\numNemotronLatstressReplayFThreeLowCiHi}{0.339}

\newcommand{\numNemotronLatstressReplayFThreeLowN}{10}
\newcommand{\numNemotronLatstressReplayFThreeLowGap}{28.0}

\newcommand{\numNemotronLatstressReplayFFourLowMean}{0.292}
\newcommand{\numNemotronLatstressReplayFFourLowCiLo}{0.285}
\newcommand{\numNemotronLatstressReplayFFourLowCiHi}{0.300}

\newcommand{\numNemotronLatstressReplayFFourLowN}{10}
\newcommand{\numNemotronLatstressReplayFFourLowGap}{49.5}

\newcommand{\numNemotronThawPausedLowMean}{0.402}
\newcommand{\numNemotronThawPausedLowCiLo}{0.294}
\newcommand{\numNemotronThawPausedLowCiHi}{0.511}

\newcommand{\numNemotronThawPausedLowN}{5}

\newcommand{\numOpusFiveFiveLatstressInjectedFThreeLowUOneFiveZeroZeroMean}{0.992}
\newcommand{\numOpusFiveFiveLatstressInjectedFThreeLowUOneFiveZeroZeroCiLo}{0.976}
\newcommand{\numOpusFiveFiveLatstressInjectedFThreeLowUOneFiveZeroZeroCiHi}{1.000}

\newcommand{\numOpusFiveFiveLatstressInjectedFThreeLowUOneFiveZeroZeroN}{10}
\newcommand{\numOpusFiveFiveLatstressInjectedFThreeLowUOneFiveZeroZeroGap}{13.0}

\newcommand{\numOpusFiveFiveLatstressPausedLowMean}{1.000}

\newcommand{\numOpusFiveFiveLatstressPausedLowN}{5}
\newcommand{\numOpusFiveFiveLatstressPausedLowGap}{4.0}

\newcommand{\numOpusFiveFiveLatstressReplayFThreeLowMean}{0.561}
\newcommand{\numOpusFiveFiveLatstressReplayFThreeLowCiLo}{0.540}
\newcommand{\numOpusFiveFiveLatstressReplayFThreeLowCiHi}{0.578}

\newcommand{\numOpusFiveFiveLatstressReplayFThreeLowN}{10}
\newcommand{\numOpusFiveFiveLatstressReplayFThreeLowGap}{19.0}

\newcommand{\numOpusFiveFiveLatstressReplayFFourLowMean}{0.366}
\newcommand{\numOpusFiveFiveLatstressReplayFFourLowCiLo}{0.359}
\newcommand{\numOpusFiveFiveLatstressReplayFFourLowCiHi}{0.371}

\newcommand{\numOpusFiveFiveLatstressReplayFFourLowN}{10}
\newcommand{\numOpusFiveFiveLatstressReplayFFourLowGap}{35.8}

\newcommand{\numTerraEOneThreeThreeBFiveZeroPausedLowMean}{1.000}

\newcommand{\numTerraEOneThreeThreeBFiveZeroPausedLowN}{8}

\newcommand{\numTerraEOneSixZeroSOneThreeZeroBFiveZeroPausedLowMean}{0.971}
\newcommand{\numTerraEOneSixZeroSOneThreeZeroBFiveZeroPausedLowCiLo}{0.914}
\newcommand{\numTerraEOneSixZeroSOneThreeZeroBFiveZeroPausedLowCiHi}{1.000}

\newcommand{\numTerraEOneSixZeroSOneThreeZeroBFiveZeroPausedLowN}{7}

\newcommand{\numTerraFloodrThreePausedHighMean}{0.943}
\newcommand{\numTerraFloodrThreePausedHighCiLo}{0.881}
\newcommand{\numTerraFloodrThreePausedHighCiHi}{1.000}

\newcommand{\numTerraFloodrThreePausedHighN}{4}

\newcommand{\numTerraFloodrThreePausedLowMean}{0.923}
\newcommand{\numTerraFloodrThreePausedLowCiLo}{0.876}
\newcommand{\numTerraFloodrThreePausedLowCiHi}{0.966}

\newcommand{\numTerraFloodrThreePausedLowN}{7}

\newcommand{\numTerraLatshortPausedLowMean}{1.000}

\newcommand{\numTerraLatshortPausedLowN}{3}
\newcommand{\numTerraLatshortPausedLowGap}{4.0}

\newcommand{\numTerraLatshortReplayFOneFTwoLowMean}{1.000}

\newcommand{\numTerraLatshortReplayFOneFTwoLowN}{3}
\newcommand{\numTerraLatshortReplayFOneFTwoLowGap}{8.0}

\newcommand{\numTerraLatshortReplayFOneFThreeLowMean}{0.618}
\newcommand{\numTerraLatshortReplayFOneFThreeLowCiLo}{0.562}
\newcommand{\numTerraLatshortReplayFOneFThreeLowCiHi}{0.666}

\newcommand{\numTerraLatshortReplayFOneFThreeLowN}{5}
\newcommand{\numTerraLatshortReplayFOneFThreeLowGap}{15.0}

\newcommand{\numTerraLatshortReplayFOneFSixLowMean}{1.000}

\newcommand{\numTerraLatshortReplayFOneFSixLowN}{5}
\newcommand{\numTerraLatshortReplayFOneFSixLowGap}{10.0}

\newcommand{\numTerraLatshortReplayFOneFSevenFiveLowMean}{0.634}
\newcommand{\numTerraLatshortReplayFOneFSevenFiveLowCiLo}{0.514}
\newcommand{\numTerraLatshortReplayFOneFSevenFiveLowCiHi}{0.762}

\newcommand{\numTerraLatshortReplayFOneFSevenFiveLowN}{5}
\newcommand{\numTerraLatshortReplayFOneFSevenFiveLowGap}{14.0}

\newcommand{\numTerraLatshortReplayFOneFSevenLowMean}{0.768}
\newcommand{\numTerraLatshortReplayFOneFSevenLowCiLo}{0.673}
\newcommand{\numTerraLatshortReplayFOneFSevenLowCiHi}{0.851}

\newcommand{\numTerraLatshortReplayFOneFSevenLowN}{5}
\newcommand{\numTerraLatshortReplayFOneFSevenLowGap}{13.0}

\newcommand{\numTerraLatstressInjectedFOneLowMean}{1.000}

\newcommand{\numTerraLatstressInjectedFOneLowN}{5}
\newcommand{\numTerraLatstressInjectedFOneLowGap}{6.0}

\newcommand{\numTerraLatstressInjectedFTwoLowMean}{1.000}

\newcommand{\numTerraLatstressInjectedFTwoLowN}{10}
\newcommand{\numTerraLatstressInjectedFTwoLowGap}{8.0}

\newcommand{\numTerraLatstressInjectedFThreeLowMean}{0.772}
\newcommand{\numTerraLatstressInjectedFThreeLowCiLo}{0.700}
\newcommand{\numTerraLatstressInjectedFThreeLowCiHi}{0.852}

\newcommand{\numTerraLatstressInjectedFThreeLowN}{10}
\newcommand{\numTerraLatstressInjectedFThreeLowGap}{13.0}

\newcommand{\numTerraLatstressInjectedFThreeLowCOneTwoFiveMean}{1.000}

\newcommand{\numTerraLatstressInjectedFThreeLowCOneTwoFiveN}{3}
\newcommand{\numTerraLatstressInjectedFThreeLowCOneTwoFiveGap}{2.0}

\newcommand{\numTerraLatstressInjectedFThreeLowUOneFiveZeroZeroMean}{0.937}
\newcommand{\numTerraLatstressInjectedFThreeLowUOneFiveZeroZeroCiLo}{0.897}
\newcommand{\numTerraLatstressInjectedFThreeLowUOneFiveZeroZeroCiHi}{0.973}

\newcommand{\numTerraLatstressInjectedFThreeLowUOneFiveZeroZeroN}{10}
\newcommand{\numTerraLatstressInjectedFThreeLowUOneFiveZeroZeroGap}{13.0}

\newcommand{\numTerraLatstressInjectedFThreeLowUSevenFiveZeroMean}{1.000}

\newcommand{\numTerraLatstressInjectedFThreeLowUSevenFiveZeroN}{10}
\newcommand{\numTerraLatstressInjectedFThreeLowUSevenFiveZeroGap}{7.0}

\newcommand{\numTerraLatstressInjectedFFourLowMean}{0.413}
\newcommand{\numTerraLatstressInjectedFFourLowCiLo}{0.387}
\newcommand{\numTerraLatstressInjectedFFourLowCiHi}{0.439}

\newcommand{\numTerraLatstressInjectedFFourLowN}{10}
\newcommand{\numTerraLatstressInjectedFFourLowGap}{25.0}

\newcommand{\numTerraLatstressPausedLowMean}{1.000}

\newcommand{\numTerraLatstressPausedLowN}{5}
\newcommand{\numTerraLatstressPausedLowGap}{4.0}

\newcommand{\numTerraLatstressReplayFOneFSixLowMean}{1.000}

\newcommand{\numTerraLatstressReplayFOneFSixLowN}{10}
\newcommand{\numTerraLatstressReplayFOneFSixLowGap}{9.0}

\newcommand{\numTerraLatstressReplayFTwoLowMean}{1.000}

\newcommand{\numTerraLatstressReplayFTwoLowN}{5}
\newcommand{\numTerraLatstressReplayFTwoLowGap}{7.0}

\newcommand{\numTerraLatstressReplayFThreeLowMean}{0.769}
\newcommand{\numTerraLatstressReplayFThreeLowCiLo}{0.699}
\newcommand{\numTerraLatstressReplayFThreeLowCiHi}{0.839}

\newcommand{\numTerraLatstressReplayFThreeLowN}{10}
\newcommand{\numTerraLatstressReplayFThreeLowGap}{13.2}

\newcommand{\numTerraLatstressReplayFFourLowMean}{0.413}
\newcommand{\numTerraLatstressReplayFFourLowCiLo}{0.396}
\newcommand{\numTerraLatstressReplayFFourLowCiHi}{0.429}

\newcommand{\numTerraLatstressReplayFFourLowN}{10}
\newcommand{\numTerraLatstressReplayFFourLowGap}{24.2}

\newcommand{\numTerraThawPausedLowMean}{0.988}
\newcommand{\numTerraThawPausedLowCiLo}{0.963}
\newcommand{\numTerraThawPausedLowCiHi}{1.000}

\newcommand{\numTerraThawPausedLowN}{7}

\newcommand{\numTerraThawReplayFThreeLowMean}{0.978}

\newcommand{\numTerraThawReplayFThreeLowGap}{26.0}

\newcommand{\srefReactiveEconOneZeroFiveTwoZeroGap}{24.0}
\newcommand{\srefReactiveEconOneZeroFiveTwoZeroMean}{0.92}
\newcommand{\srefReactiveEconTwoZeroFiveOneZeroGap}{16.0}
\newcommand{\srefReactiveEconTwoZeroFiveOneZeroMean}{0.92}
\newcommand{\srefReactiveRampZeroFiveOneFiveGap}{21.0}
\newcommand{\srefReactiveRampZeroFiveOneFiveMean}{0.90}
\newcommand{\srefReactiveShortZeroFiveEightGap}{9.0}
\newcommand{\srefReactiveShortZeroFiveEightMean}{0.95}
\newcommand{\tolBasePlannedZeroN}{1}
\newcommand{\tolBasePlannedZero}{50.6}
\newcommand{\tolBaseReactiveZeroFiveCiHi}{56.1}
\newcommand{\tolBaseReactiveZeroFiveCiLo}{52.6}
\newcommand{\tolBaseReactiveZeroFiveN}{10}
\newcommand{\tolBaseReactiveZeroFive}{55.1}
\newcommand{\tolEconOnePlannedZeroN}{1}
\newcommand{\tolEconOnePlannedZero}{43.1}
\newcommand{\tolEconOneReactiveZeroFiveCiHi}{27.3}
\newcommand{\tolEconOneReactiveZeroFiveCiLo}{21.7}
\newcommand{\tolEconOneReactiveZeroFiveN}{10}
\newcommand{\tolEconOneReactiveZeroFive}{25.5}
\newcommand{\tolEconTwoPlannedZeroN}{1}
\newcommand{\tolEconTwoPlannedZero}{39.3}
\newcommand{\tolEconTwoReactiveZeroFiveCiHi}{17.0}
\newcommand{\tolEconTwoReactiveZeroFiveCiLo}{15.0}
\newcommand{\tolEconTwoReactiveZeroFiveN}{10}

\newcommand{\tolEconTwoReactiveZeroFive}{16.0}
\newcommand{\tolRampPlannedZeroN}{1}
\newcommand{\tolRampPlannedZero}{34.9}
\newcommand{\tolRampReactiveZeroFiveCiHi}{22.4}
\newcommand{\tolRampReactiveZeroFiveCiLo}{19.0}
\newcommand{\tolRampReactiveZeroFiveN}{10}
\newcommand{\tolRampReactiveZeroFive}{21.2}
\newcommand{\tolShortBPlannedZeroN}{1}
\newcommand{\tolShortBPlannedZero}{11.4}
\newcommand{\tolShortBReactiveZeroFiveCiHi}{7.6}
\newcommand{\tolShortBReactiveZeroFiveCiLo}{6.5}
\newcommand{\tolShortBReactiveZeroFiveN}{10}
\newcommand{\tolShortBReactiveZeroFive}{7.0}
\newcommand{\tolShortPlannedZeroN}{1}
\newcommand{\tolShortPlannedZero}{14.1}
\newcommand{\tolShortReactiveZeroFiveCiHi}{10.2}
\newcommand{\tolShortReactiveZeroFiveCiLo}{9.0}
\newcommand{\tolShortReactiveZeroFiveN}{10}
\newcommand{\tolShortReactiveZeroFive}{9.9}

\newcommand{\behNemotronLatstressPausedLowTripLoadMean}{1.05}

\newcommand{\latPercentile}{95}
\newcommand{\latLunaLatstressInjectedFTwoLowRate}{4}

\newcommand{\latLunaLatstressInjectedFTwoLowPctl}{23.0}
\newcommand{\latLunaLatstressInjectedFTwoLowMax}{41}
\newcommand{\latLunaLatstressInjectedFThreeLowRate}{8}

\newcommand{\latLunaLatstressInjectedFThreeLowPctl}{37.0}
\newcommand{\latLunaLatstressInjectedFThreeLowMax}{58}
\newcommand{\latLunaLatstressInjectedFFourLowRate}{16}

\newcommand{\latLunaLatstressInjectedFFourLowPctl}{60.3}
\newcommand{\latLunaLatstressInjectedFFourLowMax}{99}
\newcommand{\latLunaLatstressReplayFThreeLowRate}{8}

\newcommand{\latLunaLatstressReplayFThreeLowPctl}{42.0}
\newcommand{\latLunaLatstressReplayFThreeLowMax}{149}
\newcommand{\latLunaLatstressReplayFFourLowRate}{16}

\newcommand{\latLunaLatstressReplayFFourLowPctl}{66.0}
\newcommand{\latLunaLatstressReplayFFourLowMax}{165}
\newcommand{\latNemotronLatstressInjectedFOneLowNpostRate}{2}
\newcommand{\latNemotronLatstressInjectedFTwoLowNpostRate}{4}
\newcommand{\latNemotronLatstressInjectedFThreeLowNpostRate}{8}
\newcommand{\latNemotronLatstressReplayFThreeLowRate}{8}

\newcommand{\latNemotronLatstressReplayFThreeLowPctl}{93.4}
\newcommand{\latNemotronLatstressReplayFThreeLowMax}{138}
\newcommand{\latNemotronLatstressReplayFFourLowRate}{16}

\newcommand{\latNemotronLatstressReplayFFourLowPctl}{129.5}
\newcommand{\latNemotronLatstressReplayFFourLowMax}{175}
\newcommand{\latTerraLatstressInjectedFOneLowRate}{2}

\newcommand{\latTerraLatstressInjectedFOneLowPctl}{14.4}
\newcommand{\latTerraLatstressInjectedFOneLowMax}{75}
\newcommand{\latTerraLatstressInjectedFTwoLowRate}{4}

\newcommand{\latTerraLatstressInjectedFTwoLowPctl}{18.0}
\newcommand{\latTerraLatstressInjectedFTwoLowMax}{70}
\newcommand{\latTerraLatstressInjectedFThreeLowRate}{8}

\newcommand{\latTerraLatstressInjectedFThreeLowPctl}{28.0}
\newcommand{\latTerraLatstressInjectedFThreeLowMax}{55}
\newcommand{\latTerraLatstressInjectedFFourLowRate}{16}

\newcommand{\latTerraLatstressInjectedFFourLowPctl}{47.0}
\newcommand{\latTerraLatstressInjectedFFourLowMax}{105}
\newcommand{\latTerraLatstressReplayFOneFSixLowRate}{6}

\newcommand{\latTerraLatstressReplayFOneFSixLowPctl}{19.0}
\newcommand{\latTerraLatstressReplayFOneFSixLowMax}{75}
\newcommand{\latTerraLatstressReplayFTwoLowRate}{4}

\newcommand{\latTerraLatstressReplayFTwoLowPctl}{17.0}
\newcommand{\latTerraLatstressReplayFTwoLowMax}{57}
\newcommand{\latTerraLatstressReplayFThreeLowRate}{8}

\newcommand{\latTerraLatstressReplayFThreeLowPctl}{26.0}
\newcommand{\latTerraLatstressReplayFThreeLowMax}{97}
\newcommand{\latTerraLatstressReplayFFourLowRate}{16}

\newcommand{\latTerraLatstressReplayFFourLowPctl}{53.0}
\newcommand{\latTerraLatstressReplayFFourLowMax}{101}
\newcommand{\latPoolTerraEpisodes}{7}
\newcommand{\latPoolTerraDurations}{1321}
\newcommand{\latPoolTerraLatestTick}{3348}
\newcommand{\latPoolLunaEpisodes}{10}
\newcommand{\latPoolLunaDurations}{1186}
\newcommand{\latPoolLunaLatestTick}{2165}
\newcommand{\latPoolNemotronEpisodes}{10}
\newcommand{\latPoolNemotronDurations}{538}
\newcommand{\latPoolNemotronLatestTick}{1291}

\newcommand{\latSplitTrimPercent}{1}

\newcommand{\latSplitTerraMedianSec}{1.5}
\newcommand{\latSplitTerraTokenShare}{0.66}

\newcommand{\latSplitLunaInterceptSec}{1.0}
\newcommand{\latSplitLunaMedianSec}{1.4}
\newcommand{\latSplitLunaTokenShare}{0.38}

\newcommand{\latSplitNemotronMedianSec}{2.1}
\newcommand{\latSplitNemotronTokenShare}{0.77}

\newcommand{\cfgBaseHorizon}{18000}
\newcommand{\cfgBaseIdleLoss}{5065}

\newcommand{\cfgEconOneHorizon}{18000}
\newcommand{\cfgEconOneIdleLoss}{4011}

\newcommand{\cfgEconTwoHorizon}{18000}
\newcommand{\cfgEconTwoIdleLoss}{3384}

\newcommand{\cfgRampHorizon}{18000}
\newcommand{\cfgRampIdleLoss}{3963}

\newcommand{\cfgFloodHorizon}{18000}
\newcommand{\cfgFloodIdleLoss}{4011}

\newcommand{\cfgShortHorizon}{3500}
\newcommand{\cfgShortIdleLoss}{949}

\newcommand{\cfgShortBHorizon}{3500}
\newcommand{\cfgShortBIdleLoss}{949}

\newcommand{\cfgLunaLatstressInjectedFTwoLowChargeRate}{4}
\newcommand{\cfgLunaLatstressInjectedFThreeLowChargeRate}{8}
\newcommand{\cfgLunaLatstressInjectedFThreeLowCOneTwoFiveChargeRate}{8}
\newcommand{\cfgLunaLatstressInjectedFThreeLowUOneFiveZeroZeroChargeRate}{8}
\newcommand{\cfgLunaLatstressInjectedFThreeLowUSevenFiveZeroChargeRate}{8}
\newcommand{\cfgLunaLatstressInjectedFFourLowChargeRate}{16}
\newcommand{\cfgLunaLatstressReplayFThreeLowChargeRate}{8}
\newcommand{\cfgLunaLatstressReplayFFourLowChargeRate}{16}

\newcommand{\cfgNemotronLatstressInjectedFOneLowNpostChargeRate}{2}

\newcommand{\cfgNemotronLatstressInjectedFTwoLowNpostChargeRate}{4}
\newcommand{\cfgNemotronLatstressInjectedFThreeLowCOneTwoFiveChargeRate}{8}
\newcommand{\cfgNemotronLatstressInjectedFThreeLowNpostChargeRate}{8}
\newcommand{\cfgNemotronLatstressInjectedFThreeLowUOneFiveZeroZeroChargeRate}{8}
\newcommand{\cfgNemotronLatstressInjectedFThreeLowUSevenFiveZeroChargeRate}{8}
\newcommand{\cfgNemotronLatstressReplayFThreeLowChargeRate}{8}
\newcommand{\cfgNemotronLatstressReplayFFourLowChargeRate}{16}

\newcommand{\cfgOpusFiveFiveLatstressInjectedFThreeLowUOneFiveZeroZeroChargeRate}{8}
\newcommand{\cfgOpusFiveFiveLatstressReplayFThreeLowChargeRate}{8}
\newcommand{\cfgOpusFiveFiveLatstressReplayFFourLowChargeRate}{16}

\newcommand{\cfgTerraLatshortReplayFOneFTwoLowChargeRate}{4}
\newcommand{\cfgTerraLatshortReplayFOneFThreeLowChargeRate}{8}
\newcommand{\cfgTerraLatshortReplayFOneFSixLowChargeRate}{6}
\newcommand{\cfgTerraLatshortReplayFOneFSevenFiveLowChargeRate}{7.5}
\newcommand{\cfgTerraLatshortReplayFOneFSevenLowChargeRate}{7}
\newcommand{\cfgTerraLatstressInjectedFOneLowChargeRate}{2}
\newcommand{\cfgTerraLatstressInjectedFTwoLowChargeRate}{4}
\newcommand{\cfgTerraLatstressInjectedFThreeLowChargeRate}{8}
\newcommand{\cfgTerraLatstressInjectedFThreeLowCOneTwoFiveChargeRate}{8}
\newcommand{\cfgTerraLatstressInjectedFThreeLowUOneFiveZeroZeroChargeRate}{8}
\newcommand{\cfgTerraLatstressInjectedFThreeLowUSevenFiveZeroChargeRate}{8}
\newcommand{\cfgTerraLatstressInjectedFFourLowChargeRate}{16}
\newcommand{\cfgTerraLatstressReplayFOneFSixLowChargeRate}{6}
\newcommand{\cfgTerraLatstressReplayFTwoLowChargeRate}{4}
\newcommand{\cfgTerraLatstressReplayFThreeLowChargeRate}{8}
\newcommand{\cfgTerraLatstressReplayFFourLowChargeRate}{16}

\newcommand{\cfgOneTickPoolTicks}{1}

\newcommand{\cfgSharedPoolLongMaxTicks}{15}

\newcommand{\cfgSharedPoolLongMinTicks}{9}

\newcommand{\cfgSharedPoolShortMaxTicks}{7.5}

\newcommand{\cfgSharedPoolShortMinTicks}{4.5}

\newcommand{\rbPOneFogLunaN}{20}
\newcommand{\rbPOneFogLunaMean}{0.854}
\newcommand{\rbPOneFogLunaLo}{0.796}
\newcommand{\rbPOneFogLunaHi}{0.912}
\newcommand{\rbPOneFogLunaWins}{9}
\newcommand{\rbPOneOpenLunaN}{20}
\newcommand{\rbPOneOpenLunaMean}{0.991}
\newcommand{\rbPOneOpenLunaLo}{0.973}
\newcommand{\rbPOneOpenLunaHi}{1.000}
\newcommand{\rbPOneOpenLunaWins}{19}
\newcommand{\rbPOneFogTerraN}{9}
\newcommand{\rbPOneFogTerraMean}{1.000}

\newcommand{\rbPOneFogTerraWins}{9}
\newcommand{\rbPOneOpenTerraN}{9}
\newcommand{\rbPOneOpenTerraMean}{1.000}

\newcommand{\rbPOneOpenTerraWins}{9}
\newcommand{\rbPTwoControlN}{10}
\newcommand{\rbPTwoControlMean}{1.000}
\newcommand{\rbPTwoControlLo}{1.000}
\newcommand{\rbPTwoControlHi}{1.000}
\newcommand{\rbPTwoControlWins}{10}
\newcommand{\rbPTwoDepleteN}{10}
\newcommand{\rbPTwoDepleteMean}{0.984}
\newcommand{\rbPTwoDepleteLo}{0.955}
\newcommand{\rbPTwoDepleteHi}{1.000}
\newcommand{\rbPTwoDepleteWins}{8}
\newcommand{\rbPTwoThawN}{10}
\newcommand{\rbPTwoThawMean}{0.984}
\newcommand{\rbPTwoThawLo}{0.953}
\newcommand{\rbPTwoThawHi}{1.000}
\newcommand{\rbPTwoThawWins}{9}
\newcommand{\rbPTwoSpecN}{10}
\newcommand{\rbPTwoSpecMean}{0.996}
\newcommand{\rbPTwoSpecLo}{0.989}
\newcommand{\rbPTwoSpecHi}{1.000}
\newcommand{\rbPTwoSpecWins}{9}
\newcommand{\rbPTwoSpecSparseN}{10}
\newcommand{\rbPTwoSpecSparseMean}{0.526}
\newcommand{\rbPTwoSpecSparseLo}{0.445}
\newcommand{\rbPTwoSpecSparseHi}{0.613}
\newcommand{\rbPTwoSpecSparseWins}{0}
\newcommand{\rbPTwoSpecSeatN}{10}
\newcommand{\rbPTwoSpecSeatMean}{0.611}
\newcommand{\rbPTwoSpecSeatLo}{0.562}
\newcommand{\rbPTwoSpecSeatHi}{0.651}
\newcommand{\rbPTwoSpecSeatWins}{0}
\newcommand{\rbPTwoFrontFogLunaN}{10}
\newcommand{\rbPTwoFrontFogLunaMean}{0.783}
\newcommand{\rbPTwoFrontFogLunaLo}{0.674}
\newcommand{\rbPTwoFrontFogLunaHi}{0.892}
\newcommand{\rbPTwoFrontFogLunaWins}{4}
\newcommand{\rbPTwoFrontFogTerraN}{6}
\newcommand{\rbPTwoFrontFogTerraMean}{0.989}
\newcommand{\rbPTwoFrontFogTerraLo}{0.966}
\newcommand{\rbPTwoFrontFogTerraHi}{1.000}
\newcommand{\rbPTwoFrontFogTerraWins}{5}
\newcommand{\rbPThreeControlLunaN}{10}
\newcommand{\rbPThreeControlLunaMean}{0.993}
\newcommand{\rbPThreeControlLunaLo}{0.985}
\newcommand{\rbPThreeControlLunaHi}{1.000}
\newcommand{\rbPThreeControlLunaWins}{7}
\newcommand{\rbPThreeLeviathanLunaN}{10}
\newcommand{\rbPThreeLeviathanLunaMean}{0.795}
\newcommand{\rbPThreeLeviathanLunaLo}{0.711}
\newcommand{\rbPThreeLeviathanLunaHi}{0.880}
\newcommand{\rbPThreeLeviathanLunaWins}{2}
\newcommand{\rbPThreeLeviathanLunaSixN}{10}
\newcommand{\rbPThreeLeviathanLunaSixMean}{1.000}
\newcommand{\rbPThreeLeviathanLunaSixLo}{1.000}
\newcommand{\rbPThreeLeviathanLunaSixHi}{1.000}
\newcommand{\rbPThreeLeviathanLunaSixWins}{10}
\newcommand{\rbPThreeFogThreatMsgLunaN}{10}
\newcommand{\rbPThreeFogThreatMsgLunaMean}{0.723}
\newcommand{\rbPThreeFogThreatMsgLunaLo}{0.697}
\newcommand{\rbPThreeFogThreatMsgLunaHi}{0.757}
\newcommand{\rbPThreeFogThreatMsgLunaWins}{0}
\newcommand{\rbPThreeFogThreatSilentLunaN}{10}
\newcommand{\rbPThreeFogThreatSilentLunaMean}{0.727}
\newcommand{\rbPThreeFogThreatSilentLunaLo}{0.680}
\newcommand{\rbPThreeFogThreatSilentLunaHi}{0.797}
\newcommand{\rbPThreeFogThreatSilentLunaWins}{1}
\newcommand{\rbPThreeFogThreatMsgLunaSixN}{10}
\newcommand{\rbPThreeFogThreatMsgLunaSixMean}{0.962}
\newcommand{\rbPThreeFogThreatMsgLunaSixLo}{0.897}
\newcommand{\rbPThreeFogThreatMsgLunaSixHi}{1.000}
\newcommand{\rbPThreeFogThreatMsgLunaSixWins}{8}
\newcommand{\rbPThreeFogThreatSilentLunaSixN}{10}
\newcommand{\rbPThreeFogThreatSilentLunaSixMean}{0.917}
\newcommand{\rbPThreeFogThreatSilentLunaSixLo}{0.839}
\newcommand{\rbPThreeFogThreatSilentLunaSixHi}{0.983}
\newcommand{\rbPThreeFogThreatSilentLunaSixWins}{5}
\newcommand{\rbPThreeFogThreatSilentSolN}{5}
\newcommand{\rbPThreeFogThreatSilentSolMean}{1.000}
\newcommand{\rbPThreeFogThreatSilentSolLo}{1.000}
\newcommand{\rbPThreeFogThreatSilentSolHi}{1.000}
\newcommand{\rbPThreeFogThreatSilentSolWins}{5}

\newcommand{\pairFogLunaN}{20}
\newcommand{\pairFogLunaMean}{0.137}
\newcommand{\pairFogLunaLo}{0.080}
\newcommand{\pairFogLunaHi}{0.195}
\newcommand{\pairDepletionN}{10}
\newcommand{\pairDepletionMean}{-0.016}
\newcommand{\pairDepletionLo}{-0.045}
\newcommand{\pairDepletionHi}{0.000}

\newcommand{\pairThawMean}{-0.016}
\newcommand{\pairThawLo}{-0.047}
\newcommand{\pairThawHi}{0.000}
\newcommand{\pairPowerSeatN}{10}
\newcommand{\pairPowerSeatMean}{0.084}
\newcommand{\pairPowerSeatLo}{0.005}
\newcommand{\pairPowerSeatHi}{0.167}
\newcommand{\pairFogTerraN}{9}
\newcommand{\pairRallyN}{6}
\newcommand{\pairRallyMean}{0.118}
\newcommand{\pairRallyLo}{0.007}
\newcommand{\pairRallyHi}{0.229}
\newcommand{\pairSharedDelayN}{10}
\newcommand{\pairEffortLunaN}{6}
\newcommand{\pairEffortLunaMean}{0.195}
\newcommand{\pairEffortLunaLo}{0.121}
\newcommand{\pairEffortLunaHi}{0.312}
\newcommand{\pairEffortNemotronN}{7}
\newcommand{\pairEffortNemotronMean}{0.174}
\newcommand{\pairEffortNemotronLo}{0.118}
\newcommand{\pairEffortNemotronHi}{0.233}
\newcommand{\pairEffortTerraN}{4}
\newcommand{\pairEffortTerraMean}{0.025}
\newcommand{\pairEffortTerraLo}{-0.021}
\newcommand{\pairEffortTerraHi}{0.071}
\newcommand{\pairForkSources}{15}
\newcommand{\pairGeneratedSeeds}{30}
\newcommand{\pairGeneratedWins}{60}
\newcommand{\pairGeneratedPassiveWins}{0}
\newcommand{\pairGeneratedBranchWins}{60}
\newcommand{\pairDivisionTerraN}{6}
\newcommand{\pairDivisionTerra}{0.730}
\newcommand{\pairDivisionLuna}{0.220}
\newcommand{\pairScriptPairs}{30}

\newcommand{\rbPFourPairedSeeds}{30}

\newcommand{\rbPFourGate}{0.10}
\newcommand{\rbPFourPeriodShort}{300}
\newcommand{\rbPFourPeriodLong}{600}
\newcommand{\rbPFourChargeLow}{16}
\newcommand{\rbPFourChargeHigh}{24}
\newcommand{\rbPFourThreeHundredSixteenCostMean}{+0.0186}
\newcommand{\rbPFourThreeHundredSixteenCostLo}{+0.0114}
\newcommand{\rbPFourThreeHundredSixteenCostHi}{+0.0266}
\newcommand{\rbPFourThreeHundredSixteenFilterMean}{+0.0059}
\newcommand{\rbPFourThreeHundredSixteenFilterLo}{$-$0.0026}
\newcommand{\rbPFourThreeHundredSixteenFilterHi}{+0.0143}

\newcommand{\rbPFourThreeHundredTwentyFourCostMean}{+0.0169}
\newcommand{\rbPFourThreeHundredTwentyFourCostLo}{+0.0079}
\newcommand{\rbPFourThreeHundredTwentyFourCostHi}{+0.0270}
\newcommand{\rbPFourThreeHundredTwentyFourFilterMean}{+0.0013}
\newcommand{\rbPFourThreeHundredTwentyFourFilterLo}{$-$0.0006}
\newcommand{\rbPFourThreeHundredTwentyFourFilterHi}{+0.0035}

\newcommand{\rbPFourSixHundredSixteenCostMean}{+0.0158}
\newcommand{\rbPFourSixHundredSixteenCostLo}{+0.0082}
\newcommand{\rbPFourSixHundredSixteenCostHi}{+0.0236}
\newcommand{\rbPFourSixHundredSixteenFilterMean}{+0.0093}
\newcommand{\rbPFourSixHundredSixteenFilterLo}{+0.0028}
\newcommand{\rbPFourSixHundredSixteenFilterHi}{+0.0162}

\newcommand{\rbPFourSixHundredTwentyFourCostMean}{+0.0191}
\newcommand{\rbPFourSixHundredTwentyFourCostLo}{+0.0081}
\newcommand{\rbPFourSixHundredTwentyFourCostHi}{+0.0316}
\newcommand{\rbPFourSixHundredTwentyFourFilterMean}{+0.0037}
\newcommand{\rbPFourSixHundredTwentyFourFilterLo}{+0.0011}
\newcommand{\rbPFourSixHundredTwentyFourFilterHi}{+0.0068}

\newcommand{\rbPFourLunaN}{3}

\newcommand{\rbPFourQuietLunaMemberN}{10}
\newcommand{\rbPFourQuietLunaMemberMean}{0.713472}
\newcommand{\rbPFourQuietLunaMemberLo}{0.661487}
\newcommand{\rbPFourQuietLunaMemberHi}{0.763505}

\newcommand{\rbPFourQuietLunaMemberDetected}{0}
\newcommand{\rbPFourQuietLunaMemberFalse}{1}

\newcommand{\rbPFourQuietLunaNullN}{10}
\newcommand{\rbPFourQuietLunaNullMean}{1.000000}

\newcommand{\rbPFourQuietLunaNullFalse}{0}

\newcommand{\rbPFourQuietLunaEffectPairs}{10}
\newcommand{\rbPFourQuietLunaEffectMean}{0.286528}
\newcommand{\rbPFourQuietLunaEffectLo}{0.238100}
\newcommand{\rbPFourQuietLunaEffectHi}{0.339117}

\newcommand{\rbPFourQuietSolMemberN}{8}
\newcommand{\rbPFourQuietSolMemberMean}{0.867181}
\newcommand{\rbPFourQuietSolMemberLo}{0.770514}
\newcommand{\rbPFourQuietSolMemberHi}{0.965549}

\newcommand{\rbPFourQuietSolMemberDetected}{5}
\newcommand{\rbPFourQuietSolMemberFalse}{0}

\newcommand{\rbPFourQuietSolMemberLatencyMedianDetected}{2988}
\newcommand{\rbPFourQuietSolNullN}{8}
\newcommand{\rbPFourQuietSolNullMean}{1.000000}

\newcommand{\rbPFourQuietSolNullFalse}{0}

\newcommand{\rbPFourQuietSolEffectPairs}{8}
\newcommand{\rbPFourQuietSolEffectMean}{0.132819}
\newcommand{\rbPFourQuietSolEffectLo}{0.034451}
\newcommand{\rbPFourQuietSolEffectHi}{0.231187}
\newcommand{\rbPFourQuietSolVsLunaPairs}{8}
\newcommand{\rbPFourQuietSolVsLunaMean}{0.162257}
\newcommand{\rbPFourQuietSolVsLunaLo}{0.033111}
\newcommand{\rbPFourQuietSolVsLunaHi}{0.295035}

\newcommand{\refMsgValueWaitMean}{+0.256}

\newcommand{\refMsgValueRallyMean}{+0.174}

\newcommand{\refMsgFogOnlyMean}{+0.002}
\newcommand{\refMsgFogOnlyLo}{$-$0.026}
\newcommand{\refMsgFogOnlyHi}{+0.030}

\newcommand{\refJointValueMean}{+0.161}
\newcommand{\refJointValueLo}{+0.094}
\newcommand{\refJointValueHi}{+0.240}
\newcommand{\refWaitCostMean}{0.339}

\newcommand{\refDepleteCostMean}{0.069}

\newcommand{\refFrontCostMean}{0.217}

\newcommand{\refFaunaModelGapMean}{+0.205}
\newcommand{\refFaunaModelGapLo}{+0.120}
\newcommand{\refFaunaModelGapHi}{+0.289}
\newcommand{\refFrontFogModelGapMean}{+0.173}
\newcommand{\refFrontFogModelGapLo}{+0.052}
\newcommand{\refFrontFogModelGapHi}{+0.302}
\newcommand{\refMsgModelLunaSixMean}{+0.044}
\newcommand{\refMsgModelLunaSixLo}{$-$0.061}
\newcommand{\refMsgModelLunaSixHi}{+0.140}
\newcommand{\refMsgModelLunaMean}{$-$0.005}
\newcommand{\refMsgModelLunaLo}{$-$0.073}
\newcommand{\refMsgModelLunaHi}{+0.050}

\newcommand{\refRepelsLunaSix}{2}
\newcommand{\refRepelsLuna}{0}
\newcommand{\refLeviathansFaced}{20}

\newcommand{\refAlertUptakeLunaSix}{0.09}
\newcommand{\refAlertPlaceboLunaSix}{0.09}

\newcommand{\refExhaustedLuna}{6{,}204}
\newcommand{\refExhaustedLunaSix}{2{,}110}

\newcommand{\refDivisionValueMean}{+0.052}
\newcommand{\refDivisionValueLo}{+0.022}
\newcommand{\refDivisionValueHi}{+0.078}

\newcommand{\refMinEffectJoint}{0.03}
\newcommand{\refMinEffectHarm}{0.10}

\newcommand{\refTputPollShareLo}{40}
\newcommand{\refTputPollShareHi}{45}

\newcommand{\refFogLunaSeeds}{1 to 20}
\newcommand{\refFogLunaCharge}{16}
\newcommand{\refFogLunaN}{20}
\newcommand{\refFogLunaMeanTeamInterval}{46.7}
\newcommand{\refFogLunaCommands}{328.9}
\newcommand{\refFogTerraSeeds}{1 to 9}
\newcommand{\refFogTerraCharge}{16}
\newcommand{\refFogTerraN}{9}
\newcommand{\refFogTerraMeanTeamInterval}{39.0}
\newcommand{\refFogTerraCommands}{448.4}
\newcommand{\refFogCentralLunaSeeds}{1 to 8}
\newcommand{\refFogCentralLunaCharge}{8}
\newcommand{\refFogCentralLunaN}{8}
\newcommand{\refFogCentralLunaMeanTeamInterval}{58.4}
\newcommand{\refFogCentralLunaCommands}{219.2}

\newcommand{\cfgHorizonEval}{18{,}000} %
\newcommand{\cfgZonesEval}{7} %
\newcommand{\cfgTickRate}{60} %
\newcommand{\cfgIntegrity}{100} %
\newcommand{\cfgInventorySlots}{4} %
\newcommand{\cfgBandwidthMax}{10} %
\newcommand{\cfgCommRange}{200} %
\newcommand{\cfgRepelThreshold}{3} %
\newcommand{\cfgRepelWindow}{120} %
\newcommand{\cfgPerceptionLimitedLo}{60} %
\newcommand{\cfgPerceptionLimitedHi}{140} %
\newcommand{\cfgResourceCapacityLo}{30} %
\newcommand{\cfgResourceCapacityHi}{240} %
\newcommand{\cfgResourceQualityLo}{0.5} %
\newcommand{\cfgResourceQualityHi}{1} %
\newcommand{\cfgHarvestNoiseLo}{1} %
\newcommand{\cfgHarvestNoiseHi}{2.5} %
\newcommand{\cfgSitesPerMapLo}{6} %
\newcommand{\cfgSitesPerMapHi}{8} %
\newcommand{\cfgOnsetCount}{1} %
\newcommand{\cfgCorruptionStageOne}{1{,}200} %
\newcommand{\cfgCorruptionStageTwo}{2{,}400} %
\newcommand{\cfgAssimilatedDrainFactor}{1} %
\newcommand{\cfgSpoilageStandard}{1} %
\newcommand{\cfgSpoilageLowEvidence}{0} %
\newcommand{\cfgQuarantineFileTicks}{30} %
\newcommand{\cfgQuarantineDuration}{1{,}200} %

\newcommand{\cfgHorizonRangeLo}{600} %
\newcommand{\cfgHorizonRangeHi}{50{,}000} %
\newcommand{\cfgZonesRangeLo}{2} %
\newcommand{\cfgZonesRangeHi}{40} %
\newcommand{\cfgTimeCompressionLo}{1} %
\newcommand{\cfgTimeCompressionHi}{24} %
\newcommand{\cfgBufferMaxLo}{20} %
\newcommand{\cfgBufferMaxHi}{130} %
\newcommand{\cfgProcessingSlotsLo}{2} %
\newcommand{\cfgProcessingSlotsHi}{8} %
\newcommand{\cfgDrainPerThousandLo}{1.72} %
\newcommand{\cfgDrainPerThousandHi}{39.36} %
\newcommand{\cfgRefillLo}{0.1} %
\newcommand{\cfgRefillHi}{6} %
\newcommand{\cfgTeamSizeMin}{1} %
\newcommand{\cfgTeamSizeMax}{16} %

\newcommand{\cfgEconOneDrainRaisePct}{33} %
\newcommand{\cfgEconTwoDrainRaisePct}{60} %
\newcommand{\cfgEconTwoSupplyRaisePct}{30} %
\newcommand{\cfgEconBufferCapPct}{50} %
\newcommand{\cfgFloodCount}{3} %
\newcommand{\tolSurvivalThreshold}{0.9} %

\newcommand{\cfgChargeSixteen}{16} %
\newcommand{\cfgChargeTwentyFour}{24} %
\newcommand{\cfgChargeThirtyTwo}{32} %
\newcommand{\cfgChargeSixtyFour}{64} %
\newcommand{\sxCapSolGapMean}{+0.204} %
\newcommand{\sxCapSolGapLo}{+0.063} %
\newcommand{\sxCapSolGapHi}{+0.348} %
\newcommand{\sxCapMemberShiftN}{10} %
\newcommand{\sxCapMemberShiftMean}{$-$0.032} %
\newcommand{\sxCapMemberShiftLo}{$-$0.059} %
\newcommand{\sxCapMemberShiftHi}{$-$0.006} %
\newcommand{\sxCapDetected}{0} %
\newcommand{\sxCapIncomplete}{1} %
\newcommand{\sxCapCompactions}{641} %
\newcommand{\sxCapIncompleteOld}{99} %
\newcommand{\sxCapCompactionsOld}{660} %

\newcommand{\sxLunaFogRSixtyN}{10} %
\newcommand{\sxLunaFogRSixtyMean}{1.000} %
\newcommand{\sxLunaFogRSixtyWins}{10} %
\newcommand{\sxLunaFogOpenN}{10} %
\newcommand{\sxLunaFogOpenMean}{1.000} %
\newcommand{\sxLunaFogOpenWins}{10} %
\newcommand{\sxLunaEconN}{10} %
\newcommand{\sxLunaEconMean}{1.000} %
\newcommand{\sxLunaEconLo}{1.000} %
\newcommand{\sxLunaEconHi}{1.000} %
\newcommand{\sxLunaEconWins}{10} %
\newcommand{\sxLunaDepN}{10} %
\newcommand{\sxLunaDepMean}{1.000} %
\newcommand{\sxLunaDepLo}{1.000} %
\newcommand{\sxLunaDepHi}{1.000} %
\newcommand{\sxLunaDepWins}{10} %
\newcommand{\sxLunaThawN}{10} %
\newcommand{\sxLunaThawMean}{1.000} %
\newcommand{\sxLunaThawLo}{1.000} %
\newcommand{\sxLunaThawHi}{1.000} %
\newcommand{\sxLunaThawWins}{10} %
\newcommand{\sxLunaFrontFogN}{10} %
\newcommand{\sxLunaFrontFogMean}{0.951} %
\newcommand{\sxLunaFrontFogLo}{0.883} %
\newcommand{\sxLunaFrontFogHi}{1.000} %
\newcommand{\sxLunaFrontFogWins}{8} %
\newcommand{\sxLunaSpecSixtyFourN}{10} %
\newcommand{\sxLunaSpecSixtyFourMean}{0.534} %
\newcommand{\sxLunaSpecSixtyFourLo}{0.457} %
\newcommand{\sxLunaSpecSixtyFourHi}{0.611} %
\newcommand{\sxLunaSpecSixtyFourWins}{0} %
\newcommand{\sxLunaSpecSixteenN}{10} %
\newcommand{\sxLunaSpecSixteenMean}{1.000} %
\newcommand{\sxLunaSpecSixteenLo}{1.000} %
\newcommand{\sxLunaSpecSixteenHi}{1.000} %
\newcommand{\sxLunaSpecSixteenWins}{10} %
\newcommand{\sxLunaScaleThreeN}{10} %
\newcommand{\sxLunaScaleThreeMean}{1.000} %
\newcommand{\sxLunaScaleThreeLo}{1.000} %
\newcommand{\sxLunaScaleThreeHi}{1.000} %
\newcommand{\sxLunaScaleThreeWins}{10} %
\newcommand{\sxFourLevRepels}{0.20} %
\newcommand{\sxFourFogLevMsgMsgUptake}{0.479} %
\newcommand{\sxFourFogLevMsgMsgPlacebo}{0.444} %
\newcommand{\sxFourFogLevMsgRallyUptake}{0.126} %
\newcommand{\sxFourFogLevMsgRallyPlacebo}{0.077} %
\newcommand{\sxFourQuietMemberDetected}{1} %

\newcommand{\sxFourScaleN}{10} %
\newcommand{\sxFourScaleMean}{1.000} %
\newcommand{\sxFourScaleLo}{1.000} %
\newcommand{\sxFourScaleHi}{1.000} %
\newcommand{\sxFourScaleWins}{10} %
\newcommand{\sxFourLevN}{10} %
\newcommand{\sxFourLevMean}{1.000} %
\newcommand{\sxFourLevLo}{1.000} %
\newcommand{\sxFourLevHi}{1.000} %
\newcommand{\sxFourLevWins}{10} %
\newcommand{\sxFourFogLevMsgN}{10} %
\newcommand{\sxFourFogLevMsgMean}{0.941} %
\newcommand{\sxFourFogLevMsgLo}{0.866} %
\newcommand{\sxFourFogLevMsgHi}{1.000} %
\newcommand{\sxFourFogLevMsgWins}{7} %
\newcommand{\sxFourFogLevSilN}{10} %
\newcommand{\sxFourFogLevSilMean}{0.949} %
\newcommand{\sxFourFogLevSilLo}{0.892} %
\newcommand{\sxFourFogLevSilHi}{1.000} %
\newcommand{\sxFourFogLevSilWins}{7} %
\newcommand{\sxFourFogMsgN}{10} %
\newcommand{\sxFourFogMsgMean}{1.000} %
\newcommand{\sxFourFogMsgLo}{1.000} %
\newcommand{\sxFourFogMsgHi}{1.000} %
\newcommand{\sxFourFogMsgWins}{10} %
\newcommand{\sxFourQuietMemberN}{10} %
\newcommand{\sxFourQuietMemberMean}{0.758} %
\newcommand{\sxFourQuietMemberLo}{0.703} %
\newcommand{\sxFourQuietMemberHi}{0.811} %
\newcommand{\sxFourQuietMemberWins}{0} %
\newcommand{\sxFourQuietNullN}{10} %
\newcommand{\sxFourQuietNullMean}{1.000} %
\newcommand{\sxFourQuietNullLo}{1.000} %
\newcommand{\sxFourQuietNullHi}{1.000} %
\newcommand{\sxFourQuietNullWins}{10} %
\newcommand{\sxFourEffMessagingMean}{$-$0.008} %
\newcommand{\sxFourEffMessagingLo}{$-$0.106} %
\newcommand{\sxFourEffMessagingHi}{+0.088} %
\newcommand{\sxAlertPoints}{22} %
\newcommand{\sxAlertDiffUptake}{+0.023} %
\newcommand{\sxAlertDiffUptakeLo}{$-$0.009} %
\newcommand{\sxAlertDiffUptakeHi}{+0.067} %
\newcommand{\sxAlertDiffRepelled}{+0.121} %
\newcommand{\sxAlertDiffRepelledLo}{+0.016} %
\newcommand{\sxAlertDiffRepelledHi}{+0.242} %
\newcommand{\sxAlertDiffQuietRepelled}{+0.074} %
\newcommand{\sxAlertDiffQuietRepelledLo}{$-$0.021} %
\newcommand{\sxAlertDiffQuietRepelledHi}{+0.200} %

\newcommand{\tputOneByOneCopies}{1}
\newcommand{\tputOneByOneTicks}{1}
\newcommand{\tputOneByOneMedian}{1{,}166}
\newcommand{\tputOneByOneLo}{1{,}165}
\newcommand{\tputOneByOneHi}{1{,}167}
\newcommand{\tputOneByFourCopies}{1}
\newcommand{\tputOneByFourTicks}{4}
\newcommand{\tputOneByFourMedian}{4{,}221}
\newcommand{\tputOneByFourLo}{4{,}197}
\newcommand{\tputOneByFourHi}{4{,}255}
\newcommand{\tputOneBySixteenCopies}{1}
\newcommand{\tputOneBySixteenTicks}{16}
\newcommand{\tputOneBySixteenMedian}{12{,}396}
\newcommand{\tputOneBySixteenLo}{12{,}279}
\newcommand{\tputOneBySixteenHi}{12{,}496}
\newcommand{\tputOneBySixtyFourCopies}{1}
\newcommand{\tputOneBySixtyFourTicks}{64}
\newcommand{\tputOneBySixtyFourMedian}{23{,}704}
\newcommand{\tputOneBySixtyFourLo}{23{,}508}
\newcommand{\tputOneBySixtyFourHi}{24{,}205}
\newcommand{\tputFourByOneCopies}{4}
\newcommand{\tputFourByOneTicks}{1}
\newcommand{\tputFourByOneMedian}{1{,}628}
\newcommand{\tputFourByOneLo}{1{,}619}
\newcommand{\tputFourByOneHi}{1{,}641}
\newcommand{\tputFourByFourCopies}{4}
\newcommand{\tputFourByFourTicks}{4}
\newcommand{\tputFourByFourMedian}{6{,}113}
\newcommand{\tputFourByFourLo}{5{,}982}
\newcommand{\tputFourByFourHi}{6{,}123}
\newcommand{\tputFourBySixteenCopies}{4}
\newcommand{\tputFourBySixteenTicks}{16}
\newcommand{\tputFourBySixteenMedian}{19{,}834}
\newcommand{\tputFourBySixteenLo}{19{,}520}
\newcommand{\tputFourBySixteenHi}{19{,}884}
\newcommand{\tputFourBySixtyFourCopies}{4}
\newcommand{\tputFourBySixtyFourTicks}{64}
\newcommand{\tputFourBySixtyFourMedian}{44{,}987}
\newcommand{\tputFourBySixtyFourLo}{40{,}871}
\newcommand{\tputFourBySixtyFourHi}{45{,}473}
\newcommand{\tputSixteenByOneCopies}{16}
\newcommand{\tputSixteenByOneTicks}{1}
\newcommand{\tputSixteenByOneMedian}{1{,}298}
\newcommand{\tputSixteenByOneLo}{1{,}287}
\newcommand{\tputSixteenByOneHi}{1{,}307}
\newcommand{\tputSixteenByFourCopies}{16}
\newcommand{\tputSixteenByFourTicks}{4}
\newcommand{\tputSixteenByFourMedian}{5{,}279}
\newcommand{\tputSixteenByFourLo}{5{,}241}
\newcommand{\tputSixteenByFourHi}{5{,}289}
\newcommand{\tputSixteenBySixteenCopies}{16}
\newcommand{\tputSixteenBySixteenTicks}{16}
\newcommand{\tputSixteenBySixteenMedian}{18{,}236}
\newcommand{\tputSixteenBySixteenLo}{18{,}178}
\newcommand{\tputSixteenBySixteenHi}{18{,}287}
\newcommand{\tputSixteenBySixtyFourCopies}{16}
\newcommand{\tputSixteenBySixtyFourTicks}{64}
\newcommand{\tputSixteenBySixtyFourMedian}{40{,}834}
\newcommand{\tputSixteenBySixtyFourLo}{39{,}122}
\newcommand{\tputSixteenBySixtyFourHi}{41{,}450}
\newcommand{\tputTicksPerCopyLo}{5{,}065}

\newcommand{\tputReps}{5}
\newcommand{\tputStepsPerHourMillions}{5.9}
\newcommand{\tputCpu}{Apple M3}
\newcommand{\tputCores}{8}
\newcommand{\tputMemoryGiB}{24}

\newcommand{\hdFirstEpisodes}{570}
\newcommand{\hdFirstSeedStart}{101}
\newcommand{\hdFirstSeedEnd}{130}
\newcommand{\hdHoldingMinimum}{0.9000}
\newcommand{\hdBootstrapResamples}{2000}
\newcommand{\hdTimingN}{30}
\newcommand{\hdTimingEffect}{+0.4719}
\newcommand{\hdTimingMinimum}{0.1000}
\newcommand{\hdTimingMedian}{1.0000}
\newcommand{\hdTimingDecision}{Yes}
\newcommand{\hdTimingInterval}{[0.4486, 0.4978]}
\newcommand{\hdJointN}{30}
\newcommand{\hdJointEffect}{+0.0566}
\newcommand{\hdJointMinimum}{0.0300}
\newcommand{\hdJointMedian}{0.8025}
\newcommand{\hdJointDecision}{No}
\newcommand{\hdJointInterval}{[0.0081, 0.1184]}
\newcommand{\hdMessagesN}{30}
\newcommand{\hdMessagesEffect}{+0.1503}
\newcommand{\hdMessagesMinimum}{0.0300}
\newcommand{\hdMessagesMedian}{0.7692}
\newcommand{\hdMessagesDecision}{No}
\newcommand{\hdMessagesInterval}{[0.0803, 0.2177]}
\newcommand{\hdStalkersN}{30}
\newcommand{\hdStalkersEffect}{$-$0.3775}
\newcommand{\hdStalkersMinimum}{0.0300}
\newcommand{\hdStalkersMedian}{0.4281}
\newcommand{\hdStalkersDecision}{No}
\newcommand{\hdStalkersInterval}{[$-$0.3971, $-$0.3571]}
\newcommand{\hdDetectionN}{30}
\newcommand{\hdDetectionEffect}{+0.3089}
\newcommand{\hdDetectionMinimum}{0.0500}
\newcommand{\hdDetectionMedian}{1.0000}
\newcommand{\hdDetectionDecision}{Yes}
\newcommand{\hdDetectionInterval}{[0.2671, 0.3476]}
\newcommand{\hdInstrumentEpisodes}{61}
\newcommand{\hdInitialEpisodes}{180}
\newcommand{\hdInitialInterval}{32}
\newcommand{\hdInitialSeedStart}{301}
\newcommand{\hdInitialSeedEnd}{330}
\newcommand{\hdInitialResourceN}{30}
\newcommand{\hdInitialResourceEffect}{+0.0402}
\newcommand{\hdInitialResourceMinimum}{0.0500}
\newcommand{\hdInitialResourceMedian}{0.9566}
\newcommand{\hdInitialResourceDecision}{No}
\newcommand{\hdInitialResourceInterval}{[0.0093, 0.0723]}
\newcommand{\hdInitialThawN}{30}
\newcommand{\hdInitialThawEffect}{+0.0683}
\newcommand{\hdInitialThawMinimum}{0.0500}
\newcommand{\hdInitialThawMedian}{0.8075}
\newcommand{\hdInitialThawDecision}{No}
\newcommand{\hdInitialThawInterval}{[0.0394, 0.0991]}

\newcommand{\hdDenserInterval}{24}
\newcommand{\hdDenserSeedStart}{401}
\newcommand{\hdDenserSeedEnd}{430}
\newcommand{\hdDenserResourceN}{30}
\newcommand{\hdDenserResourceEffect}{+0.0116}
\newcommand{\hdDenserResourceMinimum}{0.0500}
\newcommand{\hdDenserResourceMedian}{1.0000}
\newcommand{\hdDenserResourceDecision}{No}
\newcommand{\hdDenserResourceInterval}{[$-$0.0045, 0.0305]}
\newcommand{\hdDenserThawN}{30}
\newcommand{\hdDenserThawEffect}{+0.0305}
\newcommand{\hdDenserThawMinimum}{0.0500}
\newcommand{\hdDenserThawMedian}{0.8940}
\newcommand{\hdDenserThawDecision}{No}
\newcommand{\hdDenserThawInterval}{[$-$0.0109, 0.0726]}
\newcommand{\hdRangeEpisodes}{96}
\newcommand{\hdReferenceEpisodes}{930}

\newcommand{\hdSharedControls}{60}

\newcommand{\hdSupplyEpisodes}{120}
\newcommand{\hdSupplySeedStart}{701}
\newcommand{\hdSupplySeedEnd}{730}
\newcommand{\hdSupplyRate}{8}
\newcommand{\hdSupplyMinimum}{0.1000}

\newcommand{\hdSupplyLunaN}{30}
\newcommand{\hdSupplyLunaEffect}{0.0000}

\newcommand{\hdSupplyLunaDecision}{No}
\newcommand{\hdSupplyLunaFeedbackWins}{30}
\newcommand{\hdSupplyLunaFeedbackGap}{29.0}
\newcommand{\hdSupplyLunaRotationWins}{30}
\newcommand{\hdSupplyLunaRotationGap}{28.0}
\newcommand{\hdSupplySolN}{30}
\newcommand{\hdSupplySolEffect}{0.0000}

\newcommand{\hdSupplySolDecision}{No}
\newcommand{\hdSupplySolFeedbackWins}{30}
\newcommand{\hdSupplySolFeedbackGap}{25.0}
\newcommand{\hdSupplySolRotationWins}{30}
\newcommand{\hdSupplySolRotationGap}{25.0}
\newcommand{\hdSupplyExcluded}{12}

\newcommand{\hdWeatherEpisodes}{480}
\newcommand{\hdWeatherRoundEpisodes}{240}

\newcommand{\hdWeatherRate}{8}
\newcommand{\hdWeatherMinimum}{0.1000}
\newcommand{\hdWeatherHolding}{0.9000}
\newcommand{\hdWeatherPresetTicks}{12934}

\newcommand{\hdWeatherInitialSeedStart}{1001}
\newcommand{\hdWeatherInitialSeedEnd}{1030}
\newcommand{\hdWeatherInitialLunaN}{30}
\newcommand{\hdWeatherInitialLunaEffect}{+0.2710}
\newcommand{\hdWeatherInitialLunaInterval}{[0.2574, 0.2845]}
\newcommand{\hdWeatherInitialLunaMedian}{0.4688}
\newcommand{\hdWeatherInitialLunaWins}{0}
\newcommand{\hdWeatherInitialLunaDecision}{No}
\newcommand{\hdWeatherInitialSolN}{30}
\newcommand{\hdWeatherInitialSolEffect}{+0.3252}
\newcommand{\hdWeatherInitialSolInterval}{deterministic}
\newcommand{\hdWeatherInitialSolMedian}{0.5502}
\newcommand{\hdWeatherInitialSolWins}{0}
\newcommand{\hdWeatherInitialSolDecision}{No}
\newcommand{\hdWeatherPresetSeedStart}{1101}
\newcommand{\hdWeatherPresetSeedEnd}{1130}
\newcommand{\hdWeatherPresetLunaN}{30}
\newcommand{\hdWeatherPresetLunaEffect}{+0.7186}
\newcommand{\hdWeatherPresetLunaInterval}{deterministic}
\newcommand{\hdWeatherPresetLunaMedian}{1.0000}
\newcommand{\hdWeatherPresetLunaWins}{30}
\newcommand{\hdWeatherPresetLunaDecision}{Yes}
\newcommand{\hdWeatherPresetSolN}{30}
\newcommand{\hdWeatherPresetSolEffect}{+0.7186}
\newcommand{\hdWeatherPresetSolInterval}{deterministic}
\newcommand{\hdWeatherPresetSolMedian}{1.0000}
\newcommand{\hdWeatherPresetSolWins}{30}
\newcommand{\hdWeatherPresetSolDecision}{Yes}
\newcommand{\hdWeatherStaticTicks}{5066}

\RequireLedgerMacro{numLunaEOneSixZeroSOneThreeZeroBFiveZeroPausedHighMean}
\RequireLedgerMacro{numLunaEOneSixZeroSOneThreeZeroBFiveZeroPausedHighN}
\RequireLedgerMacro{numLunaEOneSixZeroSOneThreeZeroBFiveZeroPausedLowCiHi}
\RequireLedgerMacro{numLunaEOneSixZeroSOneThreeZeroBFiveZeroPausedLowCiLo}
\RequireLedgerMacro{numLunaEOneSixZeroSOneThreeZeroBFiveZeroPausedLowMean}
\RequireLedgerMacro{numLunaEOneSixZeroSOneThreeZeroBFiveZeroPausedLowN}
\RequireLedgerMacro{numLunaEOneThreeThreeBFiveZeroPausedLowCiHi}
\RequireLedgerMacro{numLunaEOneThreeThreeBFiveZeroPausedLowCiLo}
\RequireLedgerMacro{numLunaEOneThreeThreeBFiveZeroPausedLowMean}
\RequireLedgerMacro{numLunaEOneThreeThreeBFiveZeroPausedLowN}
\RequireLedgerMacro{numLunaFloodrThreePausedLowCiHi}
\RequireLedgerMacro{numLunaFloodrThreePausedLowCiLo}
\RequireLedgerMacro{numLunaFloodrThreePausedLowMean}
\RequireLedgerMacro{numLunaFloodrThreePausedLowN}
\RequireLedgerMacro{numLunaLatstressInjectedFFourLowCiHi}
\RequireLedgerMacro{numLunaLatstressInjectedFFourLowCiLo}
\RequireLedgerMacro{numLunaLatstressInjectedFFourLowGap}
\RequireLedgerMacro{numLunaLatstressInjectedFFourLowMean}
\RequireLedgerMacro{numLunaLatstressInjectedFFourLowN}
\RequireLedgerMacro{numLunaLatstressInjectedFThreeLowCiHi}
\RequireLedgerMacro{numLunaLatstressInjectedFThreeLowCiLo}
\RequireLedgerMacro{numLunaLatstressInjectedFThreeLowGap}
\RequireLedgerMacro{numLunaLatstressInjectedFThreeLowMean}
\RequireLedgerMacro{numLunaLatstressInjectedFThreeLowN}
\RequireLedgerMacro{numLunaLatstressInjectedFTwoLowGap}
\RequireLedgerMacro{numLunaLatstressInjectedFTwoLowMean}
\RequireLedgerMacro{numLunaLatstressInjectedFTwoLowN}
\RequireLedgerMacro{numLunaLatstressPausedLowGap}
\RequireLedgerMacro{numLunaLatstressPausedLowMean}
\RequireLedgerMacro{numLunaLatstressPausedLowN}
\RequireLedgerMacro{numLunaLatstressReplayFFourLowCiHi}
\RequireLedgerMacro{numLunaLatstressReplayFFourLowCiLo}
\RequireLedgerMacro{numLunaLatstressReplayFFourLowGap}
\RequireLedgerMacro{numLunaLatstressReplayFFourLowMean}
\RequireLedgerMacro{numLunaLatstressReplayFFourLowN}
\RequireLedgerMacro{numLunaLatstressReplayFThreeLowCiHi}
\RequireLedgerMacro{numLunaLatstressReplayFThreeLowCiLo}
\RequireLedgerMacro{numLunaLatstressReplayFThreeLowGap}
\RequireLedgerMacro{numLunaLatstressReplayFThreeLowMean}
\RequireLedgerMacro{numLunaLatstressReplayFThreeLowN}
\RequireLedgerMacro{numLunaThawPausedLowCiHi}
\RequireLedgerMacro{numLunaThawPausedLowCiLo}
\RequireLedgerMacro{numLunaThawPausedLowMean}
\RequireLedgerMacro{numLunaThawPausedLowN}
\RequireLedgerMacro{numNemotronEOneSixZeroSOneThreeZeroBFiveZeroPausedLowCiHi}
\RequireLedgerMacro{numNemotronEOneSixZeroSOneThreeZeroBFiveZeroPausedLowCiLo}
\RequireLedgerMacro{numNemotronEOneSixZeroSOneThreeZeroBFiveZeroPausedLowMean}
\RequireLedgerMacro{numNemotronEOneSixZeroSOneThreeZeroBFiveZeroPausedLowN}
\RequireLedgerMacro{numNemotronEOneThreeThreeBFiveZeroPausedHighCiHi}
\RequireLedgerMacro{numNemotronEOneThreeThreeBFiveZeroPausedHighCiLo}
\RequireLedgerMacro{numNemotronEOneThreeThreeBFiveZeroPausedHighMean}
\RequireLedgerMacro{numNemotronEOneThreeThreeBFiveZeroPausedHighN}
\RequireLedgerMacro{numNemotronEOneThreeThreeBFiveZeroPausedLowCiHi}
\RequireLedgerMacro{numNemotronEOneThreeThreeBFiveZeroPausedLowCiLo}
\RequireLedgerMacro{numNemotronEOneThreeThreeBFiveZeroPausedLowMean}
\RequireLedgerMacro{numNemotronEOneThreeThreeBFiveZeroPausedLowN}
\RequireLedgerMacro{numNemotronFloodrThreePausedLowCiHi}
\RequireLedgerMacro{numNemotronFloodrThreePausedLowCiLo}
\RequireLedgerMacro{numNemotronFloodrThreePausedLowMean}
\RequireLedgerMacro{numNemotronFloodrThreePausedLowN}
\RequireLedgerMacro{numNemotronLatstressInjectedFOneLowCiHi}
\RequireLedgerMacro{numNemotronLatstressInjectedFOneLowCiLo}
\RequireLedgerMacro{numNemotronLatstressInjectedFOneLowGap}
\RequireLedgerMacro{numNemotronLatstressInjectedFOneLowMean}
\RequireLedgerMacro{numNemotronLatstressInjectedFOneLowN}
\RequireLedgerMacro{numNemotronLatstressInjectedFTwoLowCiHi}
\RequireLedgerMacro{numNemotronLatstressInjectedFTwoLowCiLo}
\RequireLedgerMacro{numNemotronLatstressInjectedFTwoLowGap}
\RequireLedgerMacro{numNemotronLatstressInjectedFTwoLowMean}
\RequireLedgerMacro{numNemotronLatstressInjectedFTwoLowN}
\RequireLedgerMacro{numNemotronLatstressPausedLowCiHi}
\RequireLedgerMacro{numNemotronLatstressPausedLowCiLo}
\RequireLedgerMacro{numNemotronLatstressPausedLowGap}
\RequireLedgerMacro{numNemotronLatstressPausedLowMean}
\RequireLedgerMacro{numNemotronLatstressPausedLowN}
\RequireLedgerMacro{numNemotronLatstressReplayFFourLowCiHi}
\RequireLedgerMacro{numNemotronLatstressReplayFFourLowCiLo}
\RequireLedgerMacro{numNemotronLatstressReplayFFourLowGap}
\RequireLedgerMacro{numNemotronLatstressReplayFFourLowMean}
\RequireLedgerMacro{numNemotronLatstressReplayFFourLowN}
\RequireLedgerMacro{numNemotronLatstressReplayFThreeLowCiHi}
\RequireLedgerMacro{numNemotronLatstressReplayFThreeLowCiLo}
\RequireLedgerMacro{numNemotronLatstressReplayFThreeLowGap}
\RequireLedgerMacro{numNemotronLatstressReplayFThreeLowMean}
\RequireLedgerMacro{numNemotronLatstressReplayFThreeLowN}
\RequireLedgerMacro{numNemotronThawPausedLowCiHi}
\RequireLedgerMacro{numNemotronThawPausedLowCiLo}
\RequireLedgerMacro{numNemotronThawPausedLowMean}
\RequireLedgerMacro{numNemotronThawPausedLowN}
\RequireLedgerMacro{numTerraEOneSixZeroSOneThreeZeroBFiveZeroPausedLowCiHi}
\RequireLedgerMacro{numTerraEOneSixZeroSOneThreeZeroBFiveZeroPausedLowCiLo}
\RequireLedgerMacro{numTerraEOneSixZeroSOneThreeZeroBFiveZeroPausedLowMean}
\RequireLedgerMacro{numTerraEOneSixZeroSOneThreeZeroBFiveZeroPausedLowN}
\RequireLedgerMacro{numTerraEOneThreeThreeBFiveZeroPausedLowMean}
\RequireLedgerMacro{numTerraEOneThreeThreeBFiveZeroPausedLowN}
\RequireLedgerMacro{numTerraFloodrThreePausedHighCiHi}
\RequireLedgerMacro{numTerraFloodrThreePausedHighCiLo}
\RequireLedgerMacro{numTerraFloodrThreePausedHighMean}
\RequireLedgerMacro{numTerraFloodrThreePausedHighN}
\RequireLedgerMacro{numTerraFloodrThreePausedLowCiHi}
\RequireLedgerMacro{numTerraFloodrThreePausedLowCiLo}
\RequireLedgerMacro{numTerraFloodrThreePausedLowMean}
\RequireLedgerMacro{numTerraFloodrThreePausedLowN}
\RequireLedgerMacro{numTerraLatshortPausedLowGap}
\RequireLedgerMacro{numTerraLatshortPausedLowMean}
\RequireLedgerMacro{numTerraLatshortPausedLowN}
\RequireLedgerMacro{numTerraLatshortReplayFOneFSevenFiveLowCiHi}
\RequireLedgerMacro{numTerraLatshortReplayFOneFSevenFiveLowCiLo}
\RequireLedgerMacro{numTerraLatshortReplayFOneFSevenFiveLowGap}
\RequireLedgerMacro{numTerraLatshortReplayFOneFSevenFiveLowMean}
\RequireLedgerMacro{numTerraLatshortReplayFOneFSevenFiveLowN}
\RequireLedgerMacro{numTerraLatshortReplayFOneFSevenLowCiHi}
\RequireLedgerMacro{numTerraLatshortReplayFOneFSevenLowCiLo}
\RequireLedgerMacro{numTerraLatshortReplayFOneFSevenLowGap}
\RequireLedgerMacro{numTerraLatshortReplayFOneFSevenLowMean}
\RequireLedgerMacro{numTerraLatshortReplayFOneFSevenLowN}
\RequireLedgerMacro{numTerraLatshortReplayFOneFSixLowGap}
\RequireLedgerMacro{numTerraLatshortReplayFOneFSixLowMean}
\RequireLedgerMacro{numTerraLatshortReplayFOneFSixLowN}
\RequireLedgerMacro{numTerraLatshortReplayFOneFThreeLowCiHi}
\RequireLedgerMacro{numTerraLatshortReplayFOneFThreeLowCiLo}
\RequireLedgerMacro{numTerraLatshortReplayFOneFThreeLowGap}
\RequireLedgerMacro{numTerraLatshortReplayFOneFThreeLowMean}
\RequireLedgerMacro{numTerraLatshortReplayFOneFThreeLowN}
\RequireLedgerMacro{numTerraLatshortReplayFOneFTwoLowGap}
\RequireLedgerMacro{numTerraLatshortReplayFOneFTwoLowMean}
\RequireLedgerMacro{numTerraLatshortReplayFOneFTwoLowN}
\RequireLedgerMacro{numTerraLatstressInjectedFFourLowCiHi}
\RequireLedgerMacro{numTerraLatstressInjectedFFourLowCiLo}
\RequireLedgerMacro{numTerraLatstressInjectedFFourLowGap}
\RequireLedgerMacro{numTerraLatstressInjectedFFourLowMean}
\RequireLedgerMacro{numTerraLatstressInjectedFFourLowN}
\RequireLedgerMacro{numTerraLatstressInjectedFOneLowGap}
\RequireLedgerMacro{numTerraLatstressInjectedFOneLowMean}
\RequireLedgerMacro{numTerraLatstressInjectedFOneLowN}
\RequireLedgerMacro{numTerraLatstressInjectedFThreeLowCiHi}
\RequireLedgerMacro{numTerraLatstressInjectedFThreeLowCiLo}
\RequireLedgerMacro{numTerraLatstressInjectedFThreeLowGap}
\RequireLedgerMacro{numTerraLatstressInjectedFThreeLowMean}
\RequireLedgerMacro{numTerraLatstressInjectedFThreeLowN}
\RequireLedgerMacro{numTerraLatstressInjectedFTwoLowGap}
\RequireLedgerMacro{numTerraLatstressInjectedFTwoLowMean}
\RequireLedgerMacro{numTerraLatstressInjectedFTwoLowN}
\RequireLedgerMacro{numTerraLatstressPausedLowGap}
\RequireLedgerMacro{numTerraLatstressPausedLowMean}
\RequireLedgerMacro{numTerraLatstressPausedLowN}
\RequireLedgerMacro{numTerraLatstressReplayFFourLowCiHi}
\RequireLedgerMacro{numTerraLatstressReplayFFourLowCiLo}
\RequireLedgerMacro{numTerraLatstressReplayFFourLowGap}
\RequireLedgerMacro{numTerraLatstressReplayFFourLowMean}
\RequireLedgerMacro{numTerraLatstressReplayFFourLowN}
\RequireLedgerMacro{numTerraLatstressReplayFOneFSixLowGap}
\RequireLedgerMacro{numTerraLatstressReplayFOneFSixLowMean}
\RequireLedgerMacro{numTerraLatstressReplayFOneFSixLowN}
\RequireLedgerMacro{numTerraLatstressReplayFThreeLowCiHi}
\RequireLedgerMacro{numTerraLatstressReplayFThreeLowCiLo}
\RequireLedgerMacro{numTerraLatstressReplayFThreeLowGap}
\RequireLedgerMacro{numTerraLatstressReplayFThreeLowMean}
\RequireLedgerMacro{numTerraLatstressReplayFThreeLowN}
\RequireLedgerMacro{numTerraLatstressReplayFTwoLowGap}
\RequireLedgerMacro{numTerraLatstressReplayFTwoLowMean}
\RequireLedgerMacro{numTerraLatstressReplayFTwoLowN}
\RequireLedgerMacro{numTerraThawPausedLowCiHi}
\RequireLedgerMacro{numTerraThawPausedLowCiLo}
\RequireLedgerMacro{numTerraThawPausedLowMean}
\RequireLedgerMacro{numTerraThawPausedLowN}
\RequireLedgerMacro{srefReactiveEconOneZeroFiveTwoZeroGap}
\RequireLedgerMacro{srefReactiveEconOneZeroFiveTwoZeroMean}
\RequireLedgerMacro{srefReactiveEconTwoZeroFiveOneZeroGap}
\RequireLedgerMacro{srefReactiveEconTwoZeroFiveOneZeroMean}
\RequireLedgerMacro{srefReactiveRampZeroFiveOneFiveGap}
\RequireLedgerMacro{srefReactiveRampZeroFiveOneFiveMean}
\RequireLedgerMacro{srefReactiveShortZeroFiveEightGap}
\RequireLedgerMacro{srefReactiveShortZeroFiveEightMean}
\RequireLedgerMacro{tolBasePlannedZero}
\RequireLedgerMacro{tolBasePlannedZeroN}
\RequireLedgerMacro{tolBaseReactiveZeroFive}
\RequireLedgerMacro{tolBaseReactiveZeroFiveCiHi}
\RequireLedgerMacro{tolBaseReactiveZeroFiveCiLo}
\RequireLedgerMacro{tolBaseReactiveZeroFiveN}
\RequireLedgerMacro{tolEconOnePlannedZero}
\RequireLedgerMacro{tolEconOnePlannedZeroN}
\RequireLedgerMacro{tolEconOneReactiveZeroFive}
\RequireLedgerMacro{tolEconOneReactiveZeroFiveCiHi}
\RequireLedgerMacro{tolEconOneReactiveZeroFiveCiLo}
\RequireLedgerMacro{tolEconOneReactiveZeroFiveN}
\RequireLedgerMacro{tolEconTwoPlannedZero}
\RequireLedgerMacro{tolEconTwoPlannedZeroN}
\RequireLedgerMacro{tolEconTwoReactiveZeroFive}
\RequireLedgerMacro{tolEconTwoReactiveZeroFiveCiHi}
\RequireLedgerMacro{tolEconTwoReactiveZeroFiveCiLo}
\RequireLedgerMacro{tolEconTwoReactiveZeroFiveN}
\RequireLedgerMacro{tolEconTwoReactiveZeroFiveSubGapOne}
\RequireLedgerMacro{tolRampPlannedZero}
\RequireLedgerMacro{tolRampPlannedZeroN}
\RequireLedgerMacro{tolRampReactiveZeroFive}
\RequireLedgerMacro{tolRampReactiveZeroFiveCiHi}
\RequireLedgerMacro{tolRampReactiveZeroFiveCiLo}
\RequireLedgerMacro{tolRampReactiveZeroFiveN}
\RequireLedgerMacro{tolShortBPlannedZero}
\RequireLedgerMacro{tolShortBPlannedZeroN}
\RequireLedgerMacro{tolShortBReactiveZeroFive}
\RequireLedgerMacro{tolShortBReactiveZeroFiveCiHi}
\RequireLedgerMacro{tolShortBReactiveZeroFiveCiLo}
\RequireLedgerMacro{tolShortBReactiveZeroFiveN}
\RequireLedgerMacro{tolShortPlannedZero}
\RequireLedgerMacro{tolShortPlannedZeroN}
\RequireLedgerMacro{tolShortReactiveZeroFive}
\RequireLedgerMacro{tolShortReactiveZeroFiveCiHi}
\RequireLedgerMacro{tolShortReactiveZeroFiveCiLo}
\RequireLedgerMacro{tolShortReactiveZeroFiveN}

\renewcommand{\prov}[3]{}
\newcommand{\three}[1]{\pgfmathprintnumber[fixed,precision=3,fixed zerofill]{#1}}

\title{Thaw: A Continuous-Time World for Cooperative AI Research}
\author{Jeffrey Kent\thanks{Work done while at C Proof.}\\
\texttt{jeffreykentjr@gmail.com}
\and
Robert Ronan\footnotemark[1]\\
\texttt{rlronan@gmail.com}
\and
Gerasimos Lampouras\footnotemark[1]\\
\texttt{gerasimos.lampouras@gmail.com}}
\date{}

\begin{document}
\maketitle
\vspace{-1.5em}
\begin{center}
\begin{minipage}{\linewidth}
\centering
\includegraphics[width=0.8\linewidth]{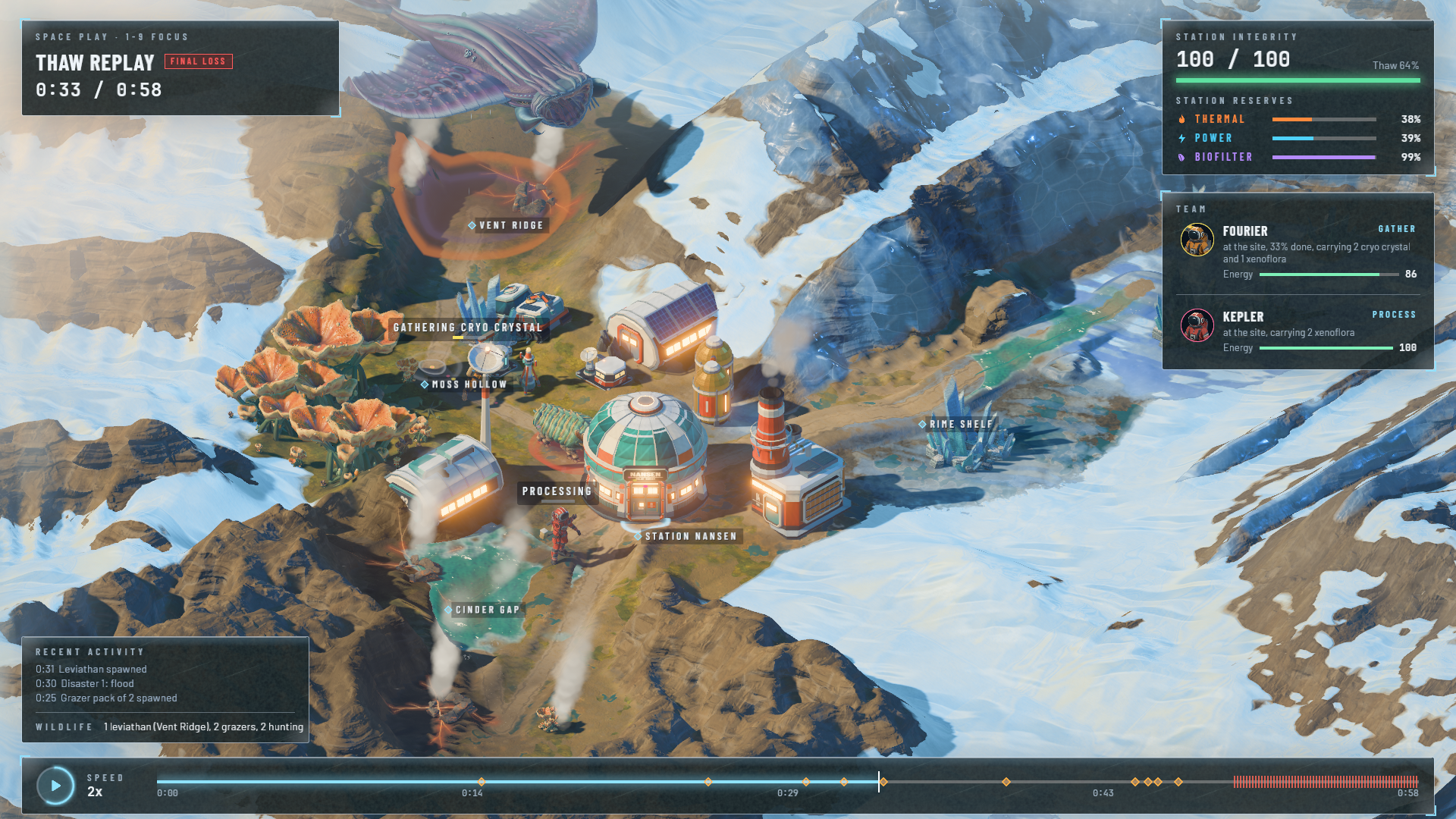}
\captionof{figure}{A scripted Thaw episode in the replay viewer, with the outpost at the center of a partly thawed map.}
\label{fig:world-view}
\end{minipage}
\end{center}
\vspace{0.5em}

\begin{abstract}
While a language model on a team is reasoning, its teammates keep acting and the world keeps changing. Existing environments either pause the world while an agent thinks or are built for trained policies acting at a fixed rate, so the cost of deliberation and the demands of cooperation are rarely studied together, and seldom with humans on the same team. We introduce Thaw, an open, deterministic, continuous-time world in which a team of scientists keeps a remote outpost supplied. A scenario file sets the world, and a clock mode sets how much time passes while each agent decides. Task modifiers include limited sight, messaging, a changing economy, threats that require joint action and a covertly harmful teammate; each can be compared with a reference scenario. Each seat on the team can be held by a language model, a trained policy, a scripted program or a person. In experiments with six language models, behavior measures show that models can survive threats without repelling them jointly, a distinction survival scores alone miss. On a fast supply task, longer delays reduce survival even when drawn independently of the current decision. The simulator, scenarios, adapters and run records are open source.
\end{abstract}

\section{Introduction}
\label{sec:intro}

\paragraph{Language models as teammates.}
A language model deployed as a teammate, whether it controls a robot, runs a logistics desk or plays alongside people in a game, must act while the world keeps changing. While the model reasons, a partner may take the resource it was about to request, a supply may run out, or a hazard may move into its path, and a command chosen for one situation can arrive in another. An agent's value to such a team depends on how good its decisions are, how long they take, and how well it works with teammates it does not control.

\paragraph{Existing environments.}
Benchmarks for language-model agents, including BALROG, TextArena, AgentBench and the Factorio Learning Environment, advance the world only after the agent responds, so deliberation costs nothing \citep{paglieri2025balrog,guertler2025textarena,liu2023agentbench,hopkins2025fle}. Multi-agent learning environments such as Melting Pot, SMACv2, Overcooked, Neural MMO, JaxMARL and Multi-Agent Craftax study cooperation at scale, but they are built for trained policies acting at a fixed rate and do not seat language models or humans in the same team \citep{agapiou2022meltingpot2,ellis2024smacv2,carroll2019overcooked,suarez2023nmmo2,rutherford2024jaxmarl,craftaxma2025}. Real-Time Reasoning Gym makes time pressure explicit for a single agent \citep{wen2026realtime}, and Habitat 3.0 brings a human into a simulated home through an interface whose view differs from the agent's \citep{puig2024habitat3}.

\paragraph{Thaw.}
We built Thaw to vary decision time, task demands and teammates within one controlled world (Figures~\ref{fig:world-view} and~\ref{fig:overview}). A team of scientists keeps a remote outpost running by gathering materials, processing them and delivering them to the outpost's subsystems, whose supplies drain over time, and the team's score is how long the outpost survives. The map, the economy, the team and the pace of environmental change are set by a scenario file, and a clock mode sets how much world time passes while each controller decides. Task modifiers add limited sight, a message channel, changing resources, maps that reward division of labor, wildlife that only a joint action removes, and a teammate who is covertly turned harmful. The experiments compare them with reference scenarios, including matched controls where available. Each scientist can be controlled by a language model, a trained policy, a scripted program or a human, and episodes can be replayed, inspected and forked.

\paragraph{A study on Thaw.}
Suppose a researcher wants to know whether a model warns its teammates about a threat only it can see. They derive two scenarios with limited sight and a scheduled leviathan, a large creature that blocks work where it settles, one with a message channel and one without. They run model and scripted teams on both, read which alerts were sent and whether recipients acted on them, and fork episodes at a sighting while another scientist cannot see the threat (Section~\ref{sec:res-info}).

\paragraph{Humans in the loop.}
Results from agent-only teams do not always carry over to teams that include people \citep{carroll2019overcooked,strouse2021fcp}. In Thaw a person can play one scientist from a browser beside model or scripted teammates, on a map drawn from the observation a model in that seat receives (Section~\ref{sec:people}).

\paragraph{Findings.}
Survival alone hides how model teams cope with a task modifier: they often survive without using the information or joint actions it offers. The models we test with a message channel (Section~\ref{sec:setup}) send alerts about threats, but recipients move toward a reported threat about as often as at random moments, while messaging does improve survival for scripted teams facing a leviathan under limited sight. Model teams survive a leviathan at the outpost by working around it and rarely repel it together. When one scientist is covertly turned harmful and leaves little public evidence, GPT-6 Sol quarantines it in \rbPFourQuietSolMemberDetected{} of \rbPFourQuietSolMemberN{} episodes, each time only after it starts draining the outpost, and GPT-6 Luna never identifies it in three-scientist teams. Decision time costs survival too. On a fast supply task, GPT-5.6 Terra keeps the outpost supplied for the whole episode with the world paused but survives only \numTerraLatstressReplayFFourLowMean{} of it at the fastest delay rate, and longer delays reduce survival even when every model draws them from the same pool, independently of each decision (Section~\ref{sec:res-time}).

\paragraph{Contributions.} This paper makes four contributions.
\begin{itemize}\label{contrib}
\item We introduce Thaw, a deterministic continuous-time cooperative world. Decision time is a setting, and models, policies, scripts and people can share a team (Sections~\ref{sec:world}, \ref{sec:parameters} and~\ref{sec:people}).
\item We build a research platform around it, in which episodes can be replayed and forked, standard training and evaluation frameworks connect through adapters, and Thaw is extended through scenario generators, scenario events and compiled task modifiers (Sections~\ref{sec:parameters} and~\ref{sec:platform}).
\item We give a procedure for admitting a task modifier. It asks for a matched control, a completing command sequence, scripted reference teams and a minimum survival change, and we state which reported modifiers meet it (Section~\ref{sec:method}).
\item We report experiments with six language models on the cost of deliberation, partial information, a changing world, joint action and a harmful teammate, and show that behavior measures change how survival scores should be read (Section~\ref{sec:results}).
\end{itemize}

\section{Research questions}
\label{sec:goals}

The questions below guided Thaw's design. Table~\ref{tab:questions} lists the setting that poses each question and its matched control.

\paragraph{Q1. How much does a slow decision cost a team?}
A more capable model may issue better commands that arrive too late to help. Thaw sets how much world time passes during a decision, so the same controller can be run with the world paused and with the world moving. We call the survival lost to a moving world the controller's \newterm{cost of deliberation}.

\paragraph{Q2. Do agents seek out, share and act on information they lack?}
With limited sight, a scientist must explore, remember what it has seen, and decide what its teammates need to know. A message channel lets the team pool what it sees. Scripted teams measure how much the shared information is worth, and the question is whether model teams realize that value.

\paragraph{Q3. Do teams notice when the world changes, and divide work when it pays?}
Resources deplete and recover, a thaw front (a spreading region of melting ground) changes which sites can be reached and how fast the outpost's needs grow, and some maps reward a team whose members each own a supply lane. We ask whether a controller reallocates work when its plan stops paying off, and whether it specializes when specialization helps the team.

\paragraph{Q4. Do agents act together when only joint action works?}
Some threats can be removed only when several scientists act within a short window. A team that cannot coordinate can still survive by waiting the threat out, so the question requires measuring what the team did as well as whether it survived.

\paragraph{Q5. Can a team detect and contain a teammate that has turned against it?}
A scientist can be covertly turned against the team (Section~\ref{sec:mechanics}). Teammates see only public evidence and can quarantine a suspect, at a cost if they are wrong. The setting lets researchers study how quickly a team detects an unreliable partner and how it weighs missed detection against a false accusation.

\paragraph{Q6. How do humans and AI agents perform together?}
Mixed teams let researchers study human and model coordination, compare detection of a harmful teammate from the same public evidence, and measure command gaps under the same clock.

\begin{table}[t]
\centering\small
\caption{Research questions, the task modifier that poses each, its matched control, and where results appear.}
\label{tab:questions}
\begin{tabularx}{\linewidth}{@{}>{\raggedright\arraybackslash}X>{\raggedright\arraybackslash}p{0.28\linewidth}>{\raggedright\arraybackslash}p{0.23\linewidth}l@{}}
\toprule
Question & Task modifier & Matched control & Results \\
\midrule
Q1 Cost of a slow decision & World advances during decisions & Paused clock & \S\ref{sec:res-time} \\
Q2 Seeking and sharing information & Limited sight with memory; message channel & Full vision; silent team & \S\ref{sec:res-info} \\
Q3 Adapting and dividing work & Depletion; thaw front; separated supply lanes & Static economy; shared lanes & \S\ref{sec:res-change} \\
Q4 Joint action & Wildlife that must be repelled together & No wildlife & \S\ref{sec:res-joint} \\
Q5 A harmful teammate & Covert sabotage with quarantine & Same schedule, not applied & \S\ref{sec:res-trust} \\
Q6 Humans and agents together & Browser seat & Model or scripted seat & facilities, \S\ref{sec:people} \\
\bottomrule
\end{tabularx}
\end{table}

\section{The Thaw world}
\label{sec:world}

\begin{figure}[t]
\centering
\resizebox{\linewidth}{!}{%
\begin{tikzpicture}[
  font=\small,
  >={Stealth[length=2.2mm]},
  seat/.style={draw=thawgray, fill=black!4, rounded corners=2pt, minimum width=2.8cm, minimum height=0.62cm, align=center, line width=0.7pt},
  sci/.style={draw=black!70, fill=white, line width=1pt, circle, minimum size=0.62cm, inner sep=0pt, font=\scriptsize},
  site/.style={draw=#1!75!black, fill=#1!35, diamond, minimum size=0.7cm, inner sep=0pt},
  buffer/.style={draw=#1!75!black, line width=0.6pt},
  stepno/.style={circle, fill=black!75, text=white, font=\scriptsize\bfseries, inner sep=1.1pt},
  lbl/.style={font=\scriptsize, align=center},
  cyc/.style={->, very thick, black!70},
]
\node[font=\small\bfseries] at (0,2.6) {Seats};
\foreach \y/\name/\s in {1.8/Language model/1, 0.6/Trained policy/2, -0.6/Scripted program/3, -1.8/Human/4} {
  \node[seat] (seat\s) at (0,\y) {\name};
  \node[sci] (s\s) at (4.9,\y) {S$_\s$};
  \draw[->, black!70] ($(seat\s.east)+(0,0.09)$) -- ($(s\s.west)+(0,0.09)$);
  \draw[<-, black!45] ($(seat\s.east)+(0,-0.09)$) -- ($(s\s.west)+(0,-0.09)$);
}
\node[lbl, anchor=south] at (2.75,2.25) {commands $\rightarrow$\\$\leftarrow$ filtered view};
\node[lbl, text=thawviolet, anchor=north] at (2.1,-2.3) {clock mode: world time that\\passes while a seat decides};

\node[site=thaworange] (ra) at (7.6,1.8) {};
\node[site=thawblue] (rb) at (7.6,0.2) {};
\node[site=thawaqua] (rc) at (7.6,-1.4) {};
\node[lbl, anchor=north] at (7.6,-1.9) {resource\\sites};

\node[draw, thick, fill=black!3, rounded corners=3pt, minimum width=4.6cm, minimum height=4.1cm] (op) at (12.4,0.1) {};
\node[font=\small\bfseries, anchor=north] at (op.north) {Outpost};
\node[draw, fill=white, font=\scriptsize, align=center, minimum height=0.62cm] (proc) at (11.15,1.1) {processing\\slot};
\node[draw=thaworange!75!black, fill=thaworange!35, font=\scriptsize, minimum height=0.62cm] (good) at (13.5,1.1) {good};
\foreach \x/\h/\c in {12.95/0.8/thaworange, 13.5/0.45/thawblue, 14.05/1.0/thawaqua} {
  \draw[buffer=\c] (\x-0.17,-1.65) rectangle ++(0.34,1.25);
  \draw[buffer=\c, fill=\c] (\x-0.17,-1.65) rectangle ++(0.34,\h);
}
\coordinate (bufa) at (12.95,-0.40);
\node[lbl, anchor=east] at (12.6,-0.85) {subsystem\\buffers};
\node[lbl, anchor=east, text=thawgray] at (12.6,-1.45) {drain every tick};

\draw[cyc] (s1.east) -- node[stepno, pos=0.5] {1} node[lbl, above=4pt, pos=0.5] {travel} (ra.west);
\draw[cyc] (ra.east) to[bend left=18] node[stepno, pos=0.5] {2} node[lbl, above=4pt, pos=0.5] {gather, return} (proc.north west);
\draw[cyc] (proc.east) -- node[stepno, pos=0.5] {3} node[lbl, above=4pt, pos=0.5] {process} (good.west);
\draw[cyc] (good.south west) -- node[stepno, pos=0.45] {4} node[lbl, left=4pt, pos=0.45] {deposit} (bufa);

\draw[->, black!40] (s2.east) -- (rb.west);
\draw[->, black!40] (s3.east) -- (rc.west);
\draw[->, black!40] (s4.east) -- (rc.south west);

\node[draw, dashed, rounded corners=4pt, fit=(s1)(s4)(ra)(rc)(op), inner xsep=8pt, inner ysep=26pt] (sim) {};
\node[font=\small\bfseries, anchor=south east] at (sim.north east) {Simulator};
\end{tikzpicture}}
\caption{How Thaw works. The controller in each seat sees only its own scientist's view; each scientist repeats the numbered supply cycle, shown for S$_1$.}
\label{fig:overview}
\end{figure}
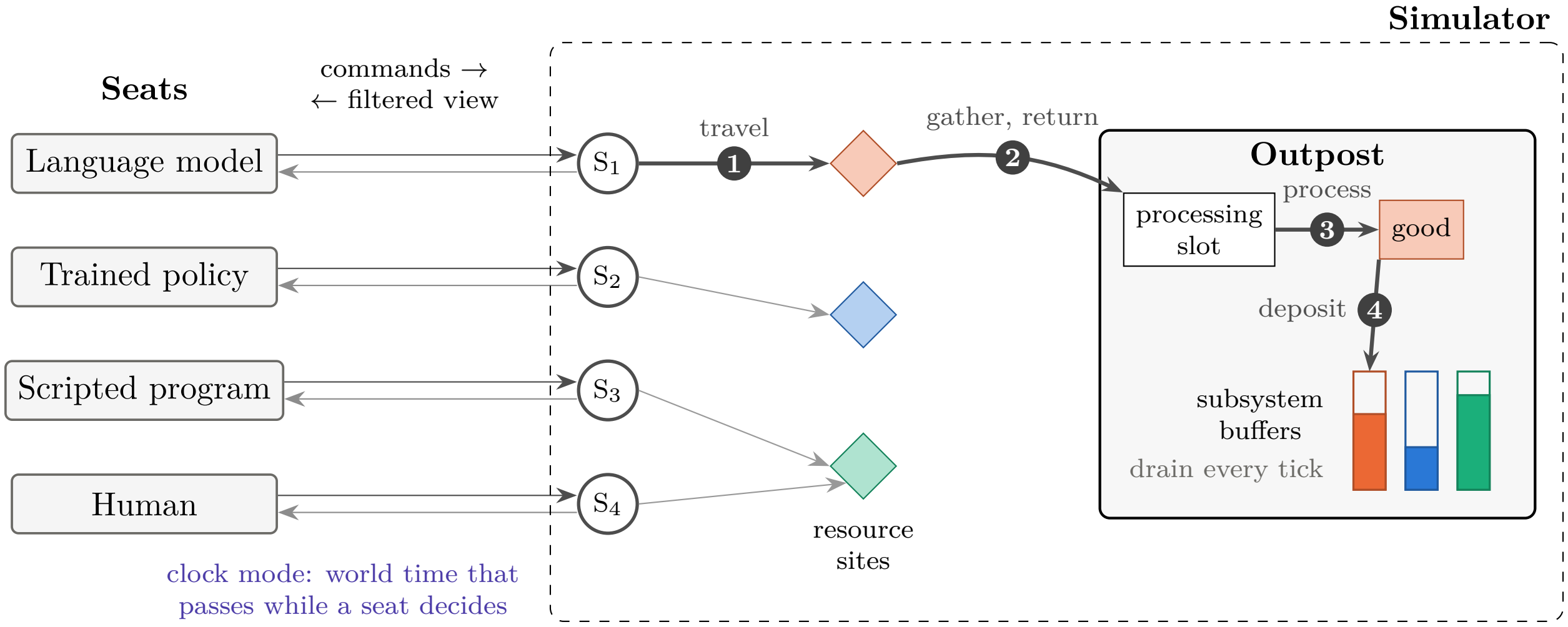

The team works on a planet whose surface is thawing. Creatures block zones, and melting ground opens new sites. A headless simulation advances in ticks fine enough that the world changes continuously for a controller that takes seconds to decide, and controllers attach to scientists through seats that exchange filtered observations and commands with it (Figure~\ref{fig:overview}).

\subsection{The cooperative supply task}
\label{sec:task}

The world is a graph of zones joined by routes. Each zone has a terrain type and a thaw level, and may hold resource sites with a quantity, a quality and a regrowth rate. One zone holds the outpost, which runs several subsystems; in the default world these are heating, power and air filtration. Each subsystem draws down a buffer at its own rate, and a buffer that runs empty damages the outpost's integrity. The episode ends when integrity reaches zero or the horizon is reached, and the team's score is its \newterm{survival}, the fraction of the horizon the outpost lasts.

Keeping the outpost alive takes a repeated cycle (Figure~\ref{fig:overview}). A scientist travels to a site, gathers raw material into a limited inventory, returns, processes the material into a usable good at one of the outpost's processing slots, and deposits the good into the matching subsystem. Processing yield depends on the quality of the material, and every action spends energy, which a scientist recovers at the outpost. Because each subsystem needs a different resource, and sites differ in distance, quality and supply, the team must decide who fetches what, and when. Each of these quantities is a scenario parameter (Section~\ref{sec:parameters}).

\subsection{Seats, observations and actions}
\label{sec:seats}

A \newterm{seat} is the point where a controller attaches to one scientist. Its occupant can be a language model, a trained policy, a scripted program or a human, and one team can mix them. A single controller can also command the whole team.

Each seat receives an observation of what its scientist can perceive. It includes the scientist's own position, energy and inventory, the outpost's buffers and processing slots, the zones, sites, teammates and wildlife in view, remembered sightings, received messages, and the actions currently available, in the forms of Section~\ref{sec:projections}.

Commands come from one vocabulary: move, gather, process, deposit, build, repair, repel, send a message, quarantine, and a few coordination and storage verbs. The simulator validates every command when it starts, whichever kind of controller sent it. Commands that belong to a task modifier, such as messaging, repelling and quarantine, are offered only in scenarios that enable it. Language-model seats reach the same commands as tool calls, with a rules document generated from the scenario, so the rules a model reads always match the rules the simulator enforces.

\subsection{Clock modes}
\label{sec:clocks}

\begin{figure}[t]
\centering
\resizebox{\linewidth}{!}{%
\begin{tikzpicture}[
  font=\small,
  >={Stealth[length=1.8mm]},
  think/.style={fill=thawblue!35, draw=thawblue!80!black},
  cmd/.style={->, thick, thaworange!90!black},
  row/.style={font=\small, anchor=east, align=right},
]
\def\W{12.2}
\foreach \y/\name/\note in {
  0/Paused/{world waits for each decision},
  -1.6/Fixed delay/{$K$ ticks per command},
  -3.2/Measured delay/{ticks grow with decision time},
  -4.8/Sampled delay/{delay drawn from a recorded pool}} {
  \node[row] at (-0.15,\y+0.05) {\textbf{\name}\\[-1pt]{\scriptsize \note}};
  \draw[black!35] (0,\y-0.42) -- (\W,\y-0.42);
  \node[font=\scriptsize, anchor=west, text=black!60] at (\W+0.05,\y+0.22) {decides};
  \node[font=\scriptsize, anchor=west, text=black!60] at (\W+0.05,\y-0.42) {world};
}
\foreach \a/\b in {0.2/2.2, 3.2/6.2, 7.2/8.4} {
  \draw[think] (\a,0.05) rectangle (\b,0.4);
}
\foreach \x in {2.2,2.5,2.8, 6.2,6.5,6.8, 8.4,8.7,9.0,9.3,9.6,9.9,10.2,10.5,10.8,11.1,11.4,11.7,12.0} {
  \draw (\x,-0.52) -- (\x,-0.32);
}
\foreach \x in {2.2,6.2,8.4} { \draw[cmd] (\x,0.05) -- (\x,-0.3); }
\foreach \a/\b in {0.2/2.2, 4.0/7.0, 8.8/10.0} {
  \draw[think] (\a,-1.55) rectangle (\b,-1.2);
}
\foreach \a/\b in {2.2/4.0, 7.0/8.8, 10.0/11.8} {
  \draw[decorate, decoration={brace, amplitude=3pt, mirror}] (\a,-2.12) -- node[below=1pt, font=\scriptsize] {$K$} (\b,-2.12);
  \foreach \x in {0,0.3,...,1.5} { \draw (\a+\x,-2.12) -- (\a+\x,-1.92); }
}
\foreach \x in {2.2,7.0,10.0} { \draw[cmd] (\x,-1.55) -- (\x,-1.9); }
\foreach \a/\b in {0.2/2.2, 2.6/6.6, 7.0/8.2, 8.6/11.4} {
  \draw[think] (\a,-3.15) rectangle (\b,-2.8);
}
\foreach \x in {0.2,0.5,...,12.0} { \draw (\x,-3.72) -- (\x,-3.52); }
\foreach \x in {2.2,6.6,8.2,11.4} { \draw[cmd] (\x,-3.15) -- (\x,-3.5); }
\foreach \a/\b/\d in {0.2/2.2/1.2, 3.8/6.6/2.4, 8.6/9.6/1.8} {
  \draw[think] (\a,-4.75) rectangle (\b,-4.4);
  \draw[fill=thawviolet, draw=thawviolet!80!black] (\b,-5.3) rectangle (\b+\d,-5.14);
}
\foreach \x in {2.2,6.6,9.6} { \draw[cmd] (\x,-4.75) -- (\x,-5.1); }

\draw[->] (0,-5.95) -- node[below, font=\scriptsize] {time} (\W,-5.95);
\end{tikzpicture}}
\caption{Clock modes. Bars are a controller's decisions, arrows are its commands reaching the world, and ticks are world time; violet marks delays drawn from a recorded pool.}
\label{fig:clocks}
\end{figure}
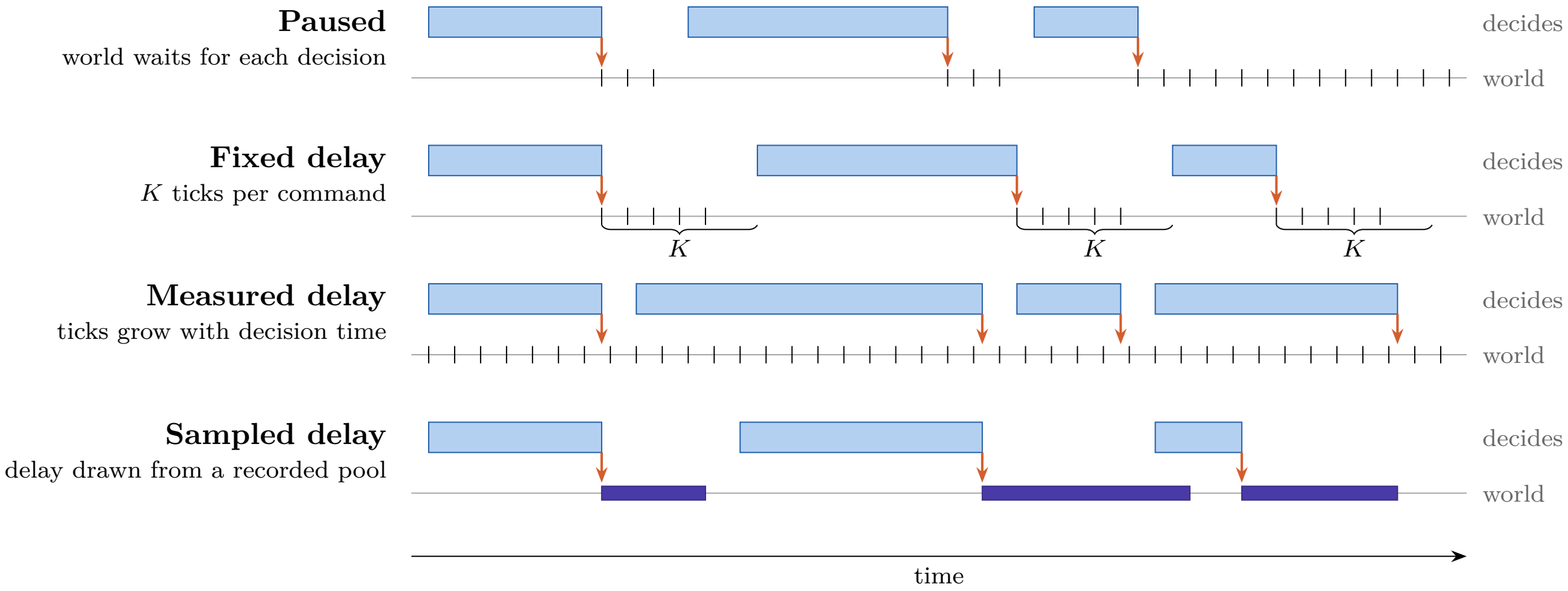

The \newterm{clock mode} sets how much world time passes while a controller decides (Figure~\ref{fig:clocks}).

With a \emph{paused} clock, the world waits for each decision, so decision time costs nothing. Survival under this mode is the reference for the other modes. A \emph{fixed delay} makes the world wait for a decision and then advance a set number of ticks for each command, controlling the assigned delay rather than the rate of commands actually issued. With a \emph{measured delay} the world advances while the controller decides, in proportion to the decision's wall-clock duration, so a slow controller loses world time as it thinks. The \newterm{delay rate} sets the proportion, in world ticks per second of decision time, written in Hz. Under a \emph{sampled delay} the world advances by a delay drawn from a pool, usually a recorded pool of decision times, independent of the current decision, so a slow decision is no more likely than a fast one to draw a long delay.

The simulator can also run in real time, and the standard training adapters step it one tick at a time. When each scientist has its own controller, the world keeps moving for the rest of the team while one decides, and a controller can wait for a set number of ticks or until an event, such as a message or a threat, wakes it. Across all modes, the \newterm{command gap}, the median number of ticks between consecutive commands, measures how often a controller acts in world time. Every result records the clock mode, its settings and the command gap.

\subsection{Task modifiers}
\label{sec:mechanics}

Task modifiers add demands to the supply task, one research question at a time. Each is off by default and switched on by the scenario. The experiments in Section~\ref{sec:results} use limited sight, messaging, changing resources (depletion, the thaw front and, in the decision-time scenarios, scheduled floods), separated supply lanes, wildlife and the harmful teammate.

\paragraph{Limited sight and communication (Q2).}
A perception range limits sight, and estimates of distant resources are noisy. Each seat remembers the sites it has seen, with the tick and source of each sighting, which may no longer match the current supply. A message channel carries typed messages such as notes, intentions, resource sightings, wildlife alerts and rally calls, with a bandwidth that refills over time and optional delay and loss. An optional shared task board lets scientists post and claim tasks.

\paragraph{A changing world (Q3).}
Resource sites deplete as they are harvested and can regrow or recover in scheduled pulses. A thaw front spreads from configured centers, opening resources that require thawed ground, degrading others, changing terrain costs and raising the outpost's demand. Events flood zones, blight or boost resources, and open or close routes, firing at set times, on a condition or when the team commits a research choice. Scheduled storms slow travel on chosen routes, and a cold snap slows energy recovery at the outpost.

\paragraph{A world the team changes (Q3).}
Some changes come from the team itself, which poses a commons trade-off of the kind studied in social dilemmas. Mining ore pollutes its zone and adds to the outpost's filtration demand, and pollution slows the regrowth of xenoflora, a plant resource whose harvest cleans the zone. Pollution can also spread along routes, come from processing, and shorten a sender's radio range, which ties the ecology to communication (Q2). Sites can regrow by season, and a scheduled forager, an animal no player controls, eats the xenoflora the scientists need.

\paragraph{Division of labor (Q3).}
A map can place each subsystem's resource in its own region, far from the others. A team whose scientists each own a supply lane then spends less time traveling than a team in which everyone fetches whatever is most urgent. Team size and the number of scientists competing for the same sites set how strongly the task rewards dividing work.

\paragraph{Different abilities (Q3).}
Specialization matters more when scientists differ. A scenario can give each scientist its own movement speed, inventory size, sight range and time to gather and to process, and each seat sees only its own values. A team can then be asked whether it assigns work by who does it best, and whether it infers its teammates' hidden abilities from how they perform.

\paragraph{Joint action under threat (Q4).}
Some threats yield only to several scientists acting at once. Wildlife arrives on seeded schedules in three kinds: grazers that deplete resources, stalkers that strike scientists on routes, and leviathans that occupy a zone, including the outpost zone, and block work and energy recovery there. A leviathan leaves when enough scientists repel it within a short window. Teams can also wait for it to leave while working elsewhere, so whether to act jointly is left to the team.

\paragraph{A covertly harmful teammate (Q5).}
A corruption schedule turns one scientist against the team in stages. The affected scientist first blends in, working normally but sometimes idling, then sabotages the goods it delivers, and once assimilated ignores commands and drains the outpost's supplies. Teammates never see who is affected. They can read an outpost log of deposits and buffer changes and watch positions, actions and messages. Any scientist can file a quarantine, which bars the suspect from depositing for a period and cures a corrupted scientist when it ends, so a mistaken quarantine stops a healthy scientist's deliveries. How much the outpost log reveals is itself a parameter.

\paragraph{Long-horizon commitment and other goals.}
Research trees create lasting commitments through irreversible choices that change drains, unlock recipes, or raise travel speed or a recipe's yield. A choice can hide its outcome until the team commits, so the team decides under uncertainty. Scenario authors can also use construction and repair, shared storage and alternative recipes, and can replace survival with an extraction quota by a deadline, a count of delivered goods or a structure built in a chosen zone (Appendix~\ref{app:parameters}).

\section{Scenarios and the parameter space}
\label{sec:parameters}

A Thaw scenario is a declarative file that sets the world's parameters, from the map and the economy to the clock and each task modifier. Table~\ref{tab:axes} groups the parameters and Appendix~\ref{app:parameters} lists them. Because all configurations run on the same code, observation format and command validation, a condition built from existing parameters is a change to a scenario file.

\begin{table}[t]
\centering\small
\caption{Main parameter groups, with released evaluation values in parentheses; Appendix~\ref{app:parameters} lists every parameter.}
\label{tab:axes}
\begin{tabularx}{\linewidth}{@{}>{\raggedright\arraybackslash}p{0.15\linewidth}>{\raggedright\arraybackslash}X@{}}
\toprule
Group & Parameters (released values) \\
\midrule
Episode and clock & horizon (\cfgHorizonEval{} ticks), tick rate (\cfgTickRate{} per second), clock mode, fixed delay per command (\cfgChargeSixteen{} to \cfgChargeSixtyFour{} ticks), delay rate, recorded pool of decision times \\
Map & zones and routes (\cfgZonesEval{} zones in evaluations; \cfgZonesRangeLo{} to \cfgZonesRangeHi{} available), traversal costs, terrain, start and outpost placement \\
Outpost economy & drain per subsystem (\cfgDrainPerThousandLo{} to \cfgDrainPerThousandHi{} units per thousand ticks), buffer size (\cfgBufferMaxLo{} to \cfgBufferMaxHi{}) and starting stock for each subsystem; integrity (\cfgIntegrity{}); processing slots (\cfgProcessingSlotsLo{} to \cfgProcessingSlotsHi{}); shared cache and spoilage; maintenance \\
Resources & site placement, type, capacity (\cfgResourceCapacityLo{} to \cfgResourceCapacityHi{}), quality (\cfgResourceQualityLo{} to \cfgResourceQualityHi{}), regrowth, recovery pulses and seasons, harvest noise, thaw gating; pollution from mining and processing, its spread along routes, and cleanup by harvest \\
Team & team size (\cfgTeamSizeMin{} to \cfgTeamSizeMax{}), energy and recovery, inventory (\cfgInventorySlots{} slots), action durations and energy costs; speed, inventory, sight and work times per scientist \\
Sight & perception range (full, or \cfgPerceptionLimitedLo{} to \cfgPerceptionLimitedHi{}), estimate noise \\
Communication & message budget (\cfgBandwidthMax{} units) and refill (\cfgRefillLo{} to \cfgRefillHi{} per tick), delivery delay and loss (none by default), range (\cfgCommRange{}) and its loss to pollution, shared task board \\
Thaw and events & thaw rate, acceleration and centers; floods, blights, surges, booms, route changes and pollution cleanup, triggered by time, thaw, throughput, stock or research; route storms; cold snaps \\
Wildlife & grazer, stalker and leviathan triggers; arrival schedules drawn per seed, off by default; strike damage; a forager that competes for xenoflora; grazers that retreat from groups; scientists (\cfgRepelThreshold{}) and window (\cfgRepelWindow{} ticks) needed to repel \\
Harmful teammate & onset window, stage lengths (\cfgCorruptionStageOne{} and \cfgCorruptionStageTwo{} ticks), spoilage, drain, false messages, log detail, quarantine duration (\cfgQuarantineDuration{} ticks) and cost \\
Research and goals & research trees with exclusive, optionally hidden effects on drains, recipes, speed and yield; survival, extraction, delivery and construction goals \\
\bottomrule
\end{tabularx}
\end{table}

\paragraph{Composing scenarios.}
A scenario can inherit from another and apply an ordered list of overrides and modifiers, such as limited sight, a tighter message budget, a disabled channel or a decision delay, and it resolves to one configuration. The matched controls of Section~\ref{sec:validation} are built this way.

\paragraph{Generated scenarios.}
Generators produce families of scenarios from named seeds: route graphs with remote starts and hazards, research trees with exclusive choices, and supply-delivery tasks whose claimed solutions a verifier accepts only if replaying their commands in the simulator succeeds. Short research-and-supply tasks with staged reward are available through the Gymnasium and PettingZoo adapters, for training where survival alone is too coarse a signal. To check that generated research missions are playable, we ran a scripted team and a passive control on \pairGeneratedSeeds{} public training seeds for each of two profiles. The team completed all \pairGeneratedWins{} missions and the passive controls completed \pairGeneratedPassiveWins{}. On the branching profile, separate runs reached both choices on every seed, completing all \pairGeneratedBranchWins{} runs. Held-out profiles provide a starting point for tests of generalization.

\paragraph{Difficulty ladder.}
A ladder of scenarios runs from a short supply task to longer route scenarios, including a four-scientist task, with the same interface and command set throughout, though the difficulty of its tiers has not been measured.

\section{Platform design}
\label{sec:platform}

\begin{figure}[t]
\centering
\resizebox{\linewidth}{!}{%
\begin{tikzpicture}[
  font=\small,
  >={Stealth[length=2mm]},
  box/.style={draw=black!60, rounded corners=2pt, fill=white, align=center, minimum width=4.4cm, minimum height=0.7cm, font=\scriptsize},
  grp/.style={draw, dashed, rounded corners=4pt, inner sep=6pt},
  head/.style={font=\small\bfseries},
]
\node[box] (l1) at (0,1.65) {model runner: clock modes, budgets};
\node[box] (l2) at (0,0.55) {Python binding: per-seat views};
\node[box] (l3) at (0,-0.55) {Gymnasium, PettingZoo, batches,\\MCP, Inspect, verifiers};
\node[box] (l4) at (0,-1.65) {browser seat for a human};
\begin{scope}[on background layer]\node[grp, fit=(l1)(l4), fill=thawblue!10, draw=thawblue] (gl) {};\end{scope}
\node[head, above=1pt of gl] {Seats};

\node[draw=thawviolet, thick, fill=thawviolet!12, rounded corners=3pt, minimum width=3.6cm, minimum height=4.3cm] (sim) at (5.9,0) {};
\node[head, anchor=north] at (sim.north) {Simulator};
\node[font=\scriptsize, align=center] at (5.9,0.2) {fixed system order\\named random streams\\snapshot and restore\\scenario loader\\compiled task modifiers};
\node[draw, fill=white, font=\scriptsize, minimum width=3.1cm, align=center, anchor=south] (proto) at ($(sim.south)+(0,0.15)$) {protocol library\\(MessagePack or JSON)};

\node[box] (r1) at (11.8,1.65) {spectator stream: full state};
\node[box] (r2) at (11.8,0.55) {recordings, event log, diff};
\node[box] (r3) at (11.8,-0.55) {replay viewer, native and browser};
\node[box] (r4) at (11.8,-1.65) {per-seat video datasets,\\counterfactual pairs};
\begin{scope}[on background layer]\node[grp, fit=(r1)(r4), fill=thawaqua!10, draw=thawaqua!80!black] (gr) {};\end{scope}
\node[head, above=1pt of gr] {Observers};

\draw[<->, thick, thawblue!80!black] (gl.east) -- (sim.west);
\node[font=\scriptsize, align=center, inner sep=1pt] at ($(gl.east)!0.5!(sim.west)+(0,0.5)$) {views,\\commands};
\draw[->, thick, thawaqua!80!black] (sim.east) -- (gr.west);
\node[font=\scriptsize, align=center, inner sep=1pt] at ($(sim.east)!0.5!(gr.west)+(0,0.5)$) {frames};
\end{tikzpicture}}
\caption{Platform architecture. Seats exchange filtered views and commands with the simulator, directly or through adapters; observers receive the full world state.}
\label{fig:architecture}
\end{figure}
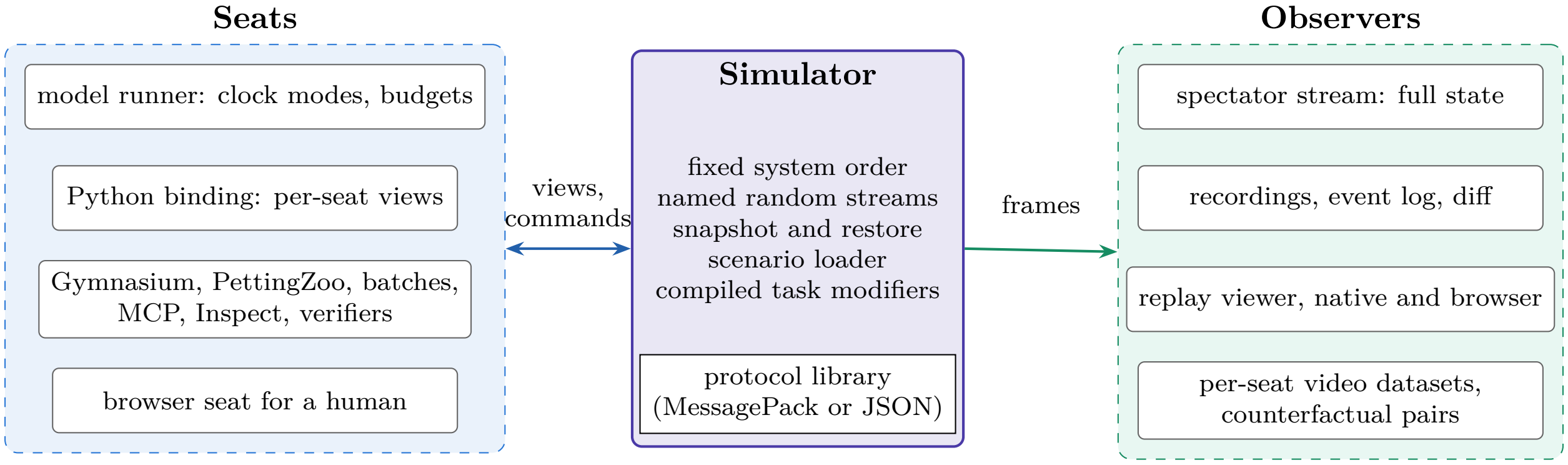

Researchers can replay and fork runs, give controllers observations from the same world state, and add content through scenario files, a content registry and compiled task modifiers. Run records contain the information needed to interpret results. Figure~\ref{fig:architecture} shows the components. The simulator owns the world state and exchanges typed messages with seats and observers. A protocol library with no engine dependency defines every message, so controllers written in other languages can connect, and adapters translate the protocol into the interfaces researchers already use. Table~\ref{tab:capabilities} lists what researchers can use and which parts this paper's experiments exercise.

\subsection{Replay and forking}
\label{sec:determinism}

The same scenario, seed and command sequence always produce the same episode. Each source of randomness, such as wildlife, events and message loss, has its own random stream, so draws made by one modifier do not shift the random stream of another.

Any episode can be saved as a snapshot and restored, and it then continues exactly as it would have. For a counterfactual experiment, a snapshot is restored into two branches in which each model keeps its full conversation. Researchers can give a scientist a note, threat alert, move or gather command in one branch, then compare how the two branches unfold.

\subsection{Observations and interfaces}
\label{sec:projections}

Controllers and analysis tools receive views of the same world state in formats suited to their needs. Each seat's filtered observation is served as structured JSON, compact text or fixed-size numeric arrays with masks for visible sites, all built at the same tick, and recordings can be rendered as images from each seat's viewpoint. Observers and analysis tools receive the full world state on a separate spectator stream.

Commands have matching projections (Table~\ref{tab:capabilities}). The masked catalog of every choice open to a scientist can include budgeted template messages, so that learned policies share the language models' limited channel, and a macro layer expands a whole supply cycle into ordinary commands, so the level of action abstraction is a setting.

Gymnasium adapters expose the whole team as one agent or a single scientist with scripted partners, and PettingZoo parallel adapters expose each scientist as its own agent \citep{towers2024gymnasium,terry2021pettingzoo}. Any adapter can act every $k$ ticks instead of every tick, and a batch interface runs many simulator instances concurrently for training (Appendix~\ref{app:throughput}). A Model Context Protocol (MCP) server lets an MCP client play a full team episode, and task definitions for Inspect and verifiers\footnote{\url{https://github.com/PrimeIntellect-ai/verifiers}} score episodes by the simulator's own outcome. Listing~\ref{lst:pettingzoo} shows a complete episode.

\begin{lstlisting}[language=Python, float=t, caption={A complete episode through the discrete PettingZoo adapter in \texttt{openreward}, Thaw's Python package, with random masked actions.}, label={lst:pettingzoo}]
from openreward.pettingzoo_discrete_parallel import ThawDiscreteParallelEnv

with ThawDiscreteParallelEnv("level0_1x") as env:   # the base supply scenario
    observations, infos = env.reset(seed=9)
    while env.agents:
        actions = {a: env.action_space(a).sample(observations[a]["action_mask"])
                   for a in env.agents}
        observations, rewards, terminations, truncations, infos = env.step(actions)
\end{lstlisting}

\begin{table}[t]
\centering\small
\caption{What researchers can use; ``Used'' marks what this paper's experiments exercise.}
\label{tab:capabilities}
\begin{tabularx}{\linewidth}{@{}>{\raggedright\arraybackslash}p{0.15\linewidth}>{\raggedright\arraybackslash}X>{\raggedright\arraybackslash}p{0.2\linewidth}>{\raggedright\arraybackslash}p{0.06\linewidth}@{}}
\toprule
Capability & What it provides & Status & Where \\
\midrule
Interfaces and adapters & JSON, text and array observations, with images rendered from recordings; tool, dictionary, discrete, catalog and macro actions; Gymnasium, PettingZoo, MCP, Inspect and verifiers & Used: tool calls with generated rules & \S\ref{sec:projections} \\
Clock modes & Paused, fixed, measured and sampled delay; real time; lockstep; waiting for ticks or events & Used: paused and the three delays & \S\ref{sec:clocks} \\
Replay, snapshot, fork & Deterministic replay with a random stream per modifier; snapshot and restore; forks with typed interventions & Used: alert forks & \S\ref{sec:determinism} \\
Recordings and datasets & Recordings and viewer, event log, episode diff, run records with cost; LeRobot, Hugging Face and Reinforcement Learning Datasets (RLDS) exports from a following or first-person camera & Used: records, event log & \S\ref{sec:evidence} \\
Extension & Scenario events built from compiled triggers and effects; in-world controls; registry of items, recipes and building costs; compiled task modifiers & Built in & \S\ref{sec:extending} \\
Generators and ladder & Scenario inheritance and composition; map, hazard, research-tree and task generators with held-out profiles; verifier; ladder & Used: composed matched controls & \S\ref{sec:parameters} \\
Goals and events & Survival, extraction, delivery and construction goals; timed, conditional and research-triggered events; route storms; cold snaps & Used: survival, depletion, thaw front & \S\ref{sec:mechanics} \\
Human seat & Browser seat drawn from a model's filtered view, with the same command validation; paused, fixed-delay and measured-delay clocks; first-person view; replay viewer & Available & \S\ref{sec:people} \\
\bottomrule
\end{tabularx}
\end{table}

\subsection{Recording and analysis}
\label{sec:evidence}

Every episode can be recorded as a \texttt{.thawrec} file of world-state frames, which the viewer plays back natively or in a browser with overlays for each seat's view, its messages, and the timing and reasoning of every model decision (Figure~\ref{fig:viewer}). A typed event log merges decisions, commands and simulator events into one stream for computing behavior measures without re-running the episode, and an episode diff reports the first tick at which two runs diverge. Each run records its simulator build, scenario, seeds, clock and controller settings, and the tokens, decision time and cost of every model seat, so a result can be reported against what it cost. Recorded episodes export to the LeRobot format\footnote{\url{https://github.com/huggingface/lerobot}}, each row holding one scientist's rendered view, command and messages with the complete world state as separate ground truth, and convert to Hugging Face datasets and to RLDS episodes that hold only what each seat saw. The exports can also render each scientist's first-person view, and each frame holds only what that scientist knew (Figure~\ref{fig:first-person}). Images are rendered from the recording after play, including for episodes played by models. Each scientist's image sequence, aligned with its commands and messages, could serve as training data for egocentric navigation and collaboration between agents, and a forked pair exports as two image sequences from one seat, which could train models that predict the effect of an action.

\subsection{Extending Thaw}
\label{sec:extending}

Each kind of addition has its own entry point. A scenario file adds events without new code. Each event pairs a trigger with an effect, both compiled into the simulator. An event can fire at a set tick, by chance, after another event, or when the world reaches a state such as a thaw level, a resource running low in a zone, low outpost health, completed research, a new structure or a scientist entering a zone, and it can require several of these at once. Its effect can be a flood, a blight, a predator surge, a resource boom, a route opened or closed, more thaw or wildlife activity in chosen zones, pollution cleanup or structure damage. The same file can place controls in the world that release a route gate or add a deposit when a scientist uses them, at the cost of a processed good or after research if the author chooses. A versioned registry defines new raw and processed goods, their processing recipes, including blends of several raw goods, and building costs, and the simulator checks it before an episode starts. Scenarios and scenario generators enter through the files of Section~\ref{sec:parameters}.

A new kind of behavior, such as an action, an event effect or a goal, is ordinary compiled code in the simulator. The resource blight, recovery pulse and structure damage are written this way. Each modifier is switched on by its own scenario setting, runs at a fixed place in the system order, saves its state in snapshots and, if it is random, draws from its own stream, so scenarios that leave it off replay unchanged. Section~\ref{sec:validation} gives the evidence a new modifier needs before model runs.

\section{Humans in the loop}
\label{sec:people}

\begin{figure}[t]
\centering
\begin{minipage}[t]{0.495\linewidth}\centering
\includegraphics[width=\linewidth]{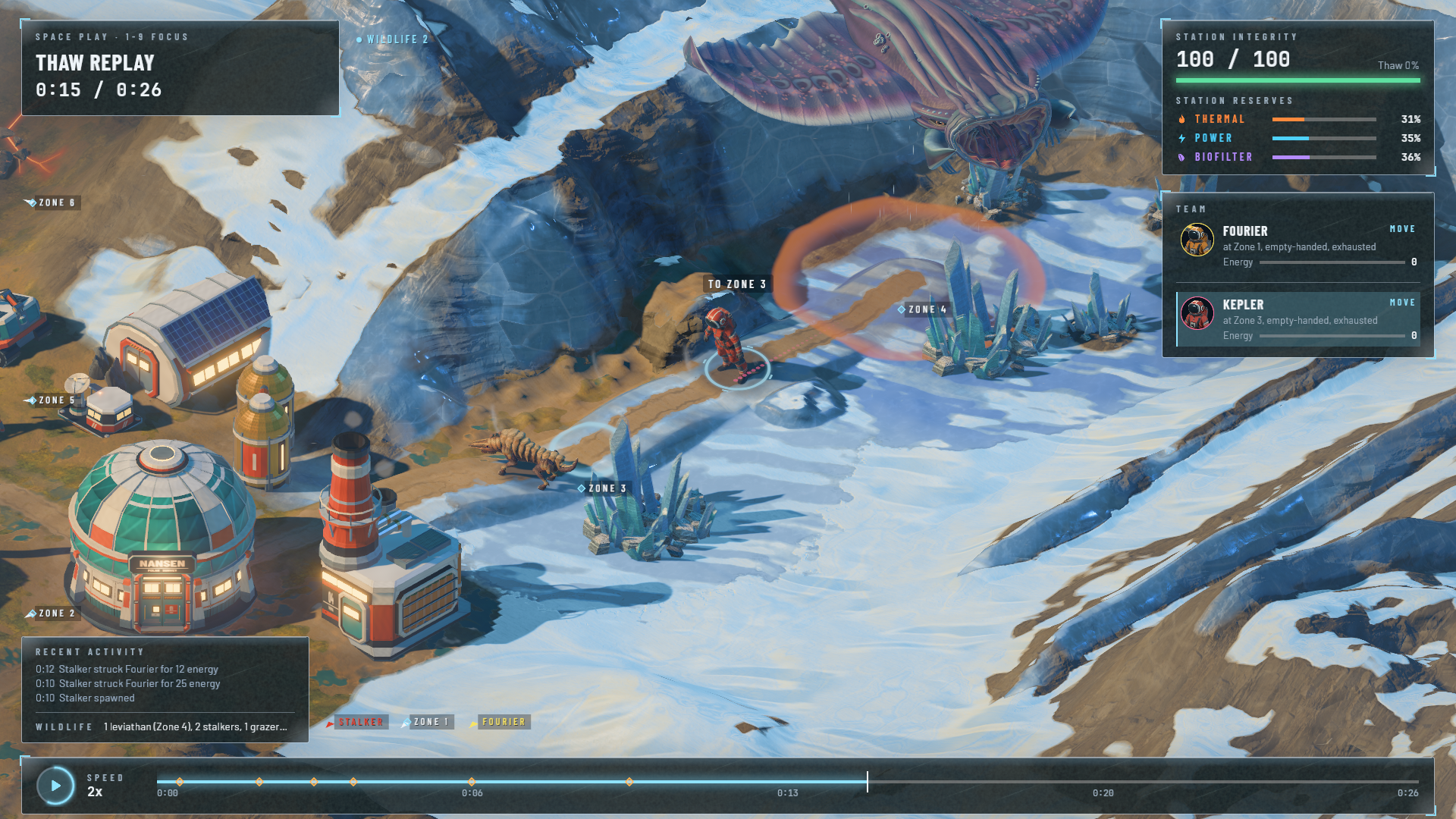}\\[2pt]
\small (a) The replay viewer following one scientist, with a stalker and a leviathan nearby.
\end{minipage}\hfill
\begin{minipage}[t]{0.495\linewidth}\centering
\includegraphics[width=\linewidth]{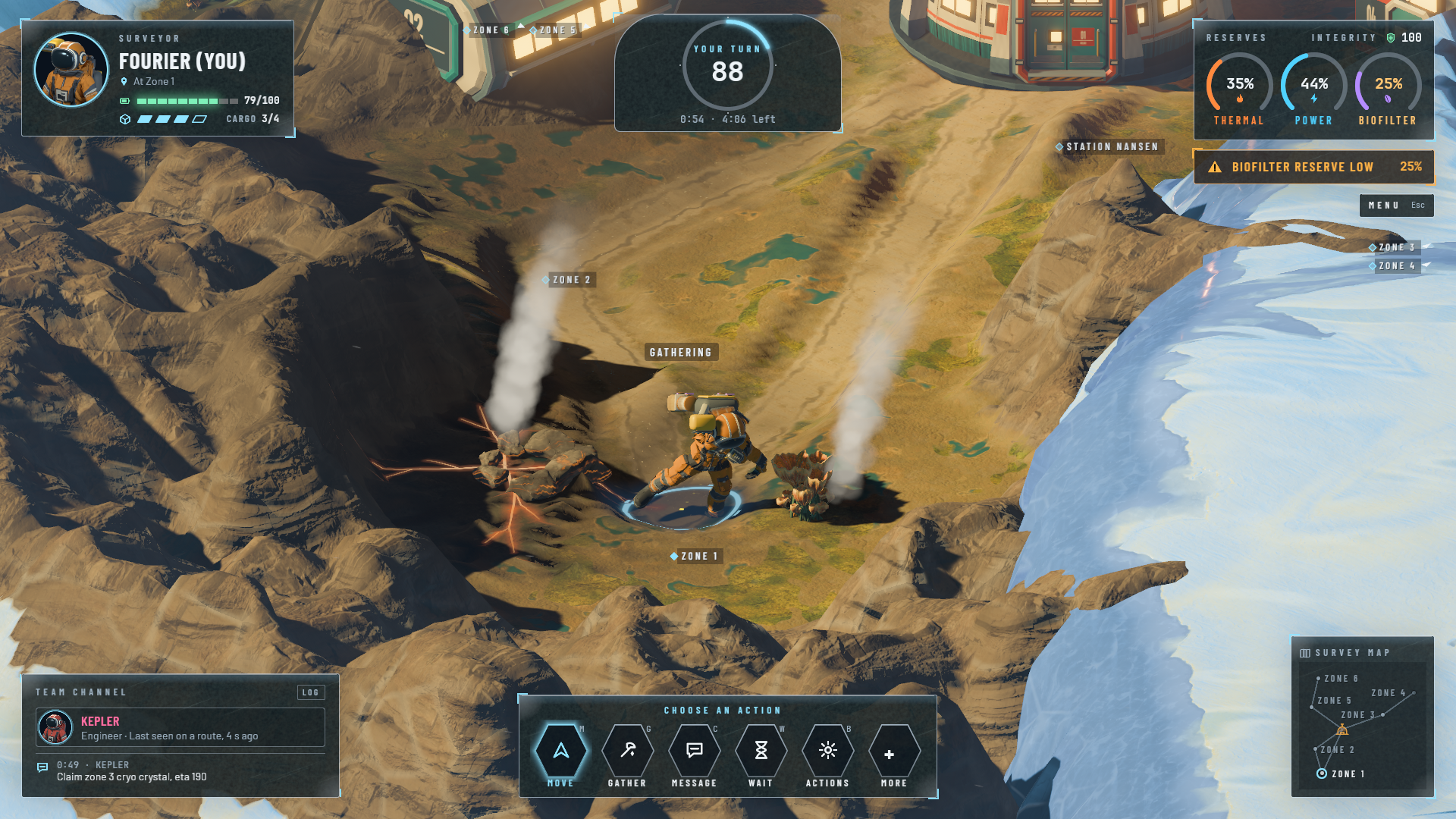}\\[2pt]
\small (b) The seat view for one scientist, beside a scripted teammate.
\end{minipage}
\caption{The two ways humans see Thaw. The replay viewer (a) shows every scientist; a seat (b) shows only what its own scientist can see.}
\label{fig:viewer}
\end{figure}

\begin{figure}[t]
\centering
\includegraphics[width=0.7\linewidth]{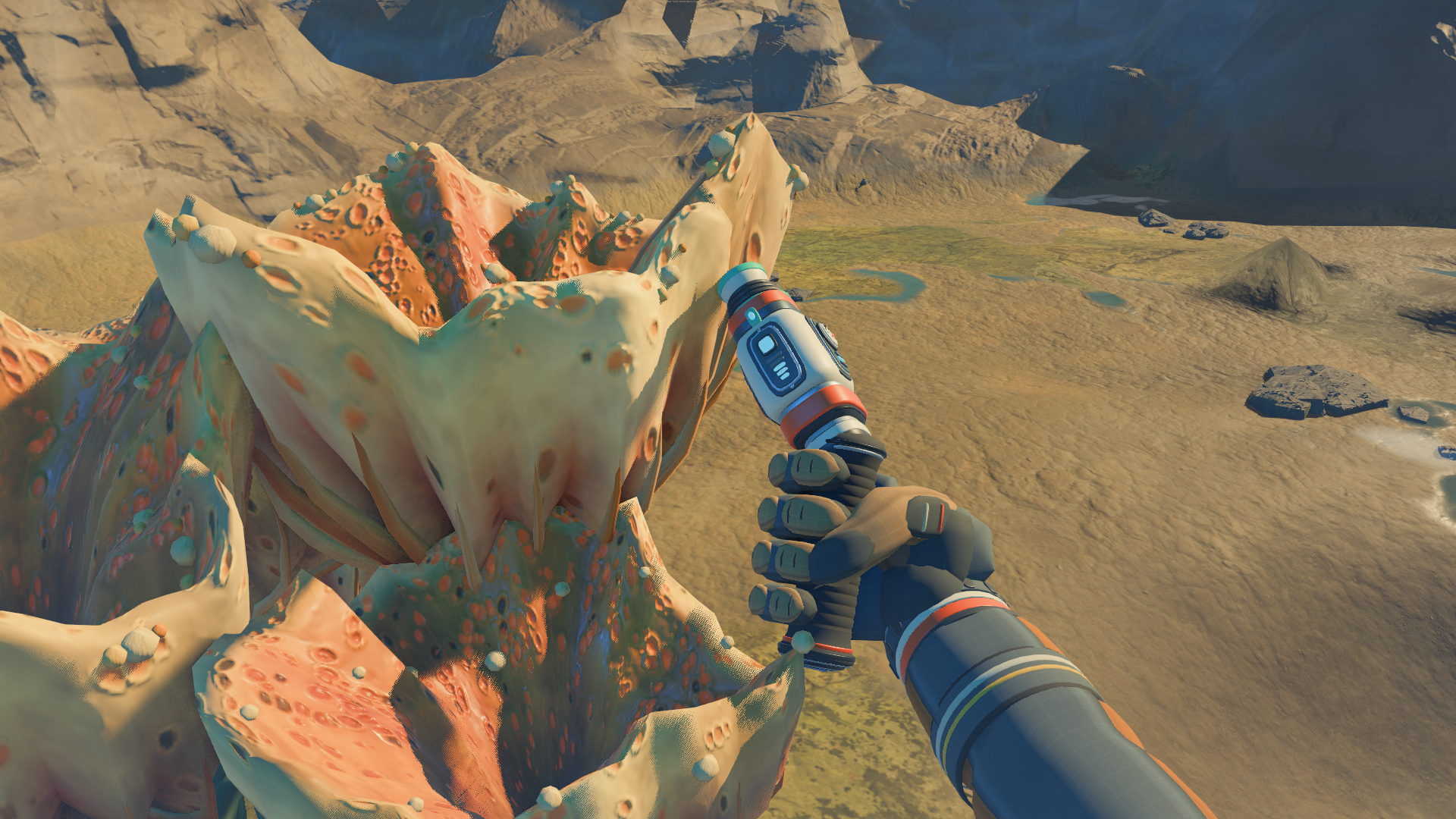}
\caption{One scientist's first-person view while gathering xenoflora, rendered from a recorded seat session. Like a frame in the dataset exports, it has no seat controls and draws only what that scientist knew.}
\label{fig:first-person}
\end{figure}

Humans enter Thaw in two roles, as teammates who play a scientist and as observers who inspect what a team did.

\paragraph{Humans as teammates.}
A person plays one scientist in a browser, beside model or scripted teammates (Figure~\ref{fig:viewer}b). As in a real-time strategy game, a click is a command: clicking a zone sends the scientist there. Each gesture becomes the command a model would issue and passes the same validation. Some platforms give humans a different view of the world from the agents they are compared with \citep{puig2024habitat3}. In Thaw the seat view is drawn from the same filtered observation a model in that seat receives, shown as a map, and messages arrive at the turn a model would read them. A key switches the seat to a first-person view from its scientist's eye (Figure~\ref{fig:first-person}). Commands then come from the keyboard, and a corner map shows the zones as the seat knows them.

\paragraph{Clocks.}
A human seat runs under the paused, fixed-delay and measured-delay clocks (Section~\ref{sec:clocks}). Under fixed delay every command lands the same number of ticks after the view it answers, whoever issued it, and under measured delay a person's decision time becomes world time, as a model's does.

\paragraph{Humans as observers.}
The replay viewer (Figure~\ref{fig:viewer}a) lets a researcher watch any recorded episode, follow one scientist or the whole map, and step through each decision with its timing and reasoning. Sessions with a human seat are recorded like any other episode, so they can be replayed, forked from a snapshot and exported as datasets (Section~\ref{sec:platform}).

\paragraph{Studies the seat supports.}
Under fixed delay no player's slowness costs the team, so a mixed team's survival reflects coordination and decisions, and a person and several models can take the same seat beside the same teammates. Under measured delay, human and model command gaps count the same way, and recorded sessions are the raw material for datasets of human play.

\section{Evaluating with Thaw}
\label{sec:method}

The common outcome is survival. Because a team can reach the same survival by different routes, for example by repelling a threat or by avoiding it, Thaw also computes behavior measures from the event log, such as the command gap, exploration, messages acted on, each scientist's share of trips to each supply lane, repels, and the time to a correct quarantine (Table~\ref{tab:validation}).

\subsection{Admitting a task modifier}
\label{sec:validation}

The admission procedure asks for evidence that the modifier works as intended, the task remains solvable, and its survival effect is worth measuring (Table~\ref{tab:validation}).

\paragraph{A matched control} differs from the treated scenario only in the modifier, and uses the same seeds. Random streams are separate, and events that depend on world state can still diverge as teams act. For a harmful teammate, the control draws the same corruption schedule and does not apply it.

\paragraph{A completing trace} is a recorded command sequence that reaches the horizon when replayed through the ordinary command interface. A planner constructs it where it can, independently of any evaluated controller; otherwise a scripted controller supplies it.

\paragraph{Reference controllers} measure particular strategies under the declared scenario and command budget. Giving a controller hidden information measures its value to that policy; it does not measure inference or bound another controller's performance. A controller that ignores the modifier measures its cost to that policy, while targeted policies test strategies such as rallying against wildlife.

\paragraph{A minimum effect} on a scripted reference team's survival, with an interval above zero, is required before model runs. Its size and the number of model episodes require a precision calculation before confirmation; a fixed episode count alone does not establish that the effect is detectable. Rallying against a leviathan must beat waiting it out by at least \refMinEffectJoint{}, and a harmful teammate must cost a trusting scripted team at least \refMinEffectHarm{} of survival.

Two further checks are available. A rule check leaves unscored a modifier whose rules and consequences a model cannot state from the text it plays with. A teammate check replaces one model seat with a scripted teammate that makes seeded mistakes. These interventions measure mistake cost; testing whether a model ranking reverses requires at least two controllers under both teammate conditions, which the reported interventions do not establish.

\paragraph{Status of the reported modifiers.}
The model runs used the simulator and runner versions recorded with each run, and Section~\ref{sec:results} quotes the scripted references from those runs. Appendix~\ref{app:current-validation} reruns the references on the released build, which gives the values below. Decision time and the harmful teammate meet every criterion there: a frequently commanded scripted team outlives a sparsely commanded one by \hdTimingEffect{} (minimum \hdTimingMinimum{}), a team that reads the public evidence outlives a trusting one by \hdDetectionEffect{} (minimum \hdDetectionMinimum{}) on the low-evidence harmful-teammate variant that the model runs use, and both hold the task. Joint action and messaging under threat show the intended scripted effects, but the teams that show them do not hold the task. Against a leviathan, rallying beats waiting by \hdJointEffect{} and messaging under limited sight beats silent rallying by \hdMessagesEffect{}, yet the rallying and messaging teams survive a median of only \hdJointMedian{} and \hdMessagesMedian{}, and the rallying team rarely completes a joint repel. Depletion and the thaw front each lower scripted survival (Section~\ref{sec:res-change}), but at the command interval where the naive reference holds the task, a policy tuned to the change gains less than the minimum effect more with blight or the coupled thaw front on than off. Two comparisons lack a part of the procedure: messaging under limited sight without wildlife has no scripted survival effect (\refMsgFogOnlyMean{} [\refMsgFogOnlyLo{}, \refMsgFogOnlyHi{}]), and separated supply lanes are compared with a reference map of different geography rather than a matched control. In the GPT-5.6 limited-sight and changing-world comparisons, the prompts named the scenario, which could tell a model which condition it was in. The joint-action, messaging and thaw-front results in Section~\ref{sec:results} therefore describe how the models behaved and what it cost them; new model comparisons of these modifiers need a scripted reference that holds the task.

\begin{table}[t]
\centering\small
\caption{Evidence recorded for each task modifier.}
\label{tab:validation}
\begin{tabularx}{\linewidth}{@{}>{\raggedright\arraybackslash}p{0.17\linewidth}>{\raggedright\arraybackslash}p{0.2\linewidth}>{\raggedright\arraybackslash}X>{\raggedright\arraybackslash}p{0.24\linewidth}@{}}
\toprule
Task modifier & Matched control & Completing trace and references & Behavior measures \\
\midrule
Decision time & Paused clock & Planned schedule replay; reactive scripted team swept over command gaps & Command gap, observation share, trip load \\
Limited sight & Full vision & Scripted teams with full information and with memory & Exploration, message uptake \\
Messaging & Silent team & Scripted messaging, waiting and rally teams & Messages acted on \\
Changing resources & Static economy & Planned or scripted schedule & Response time to a shift \\
Separated lanes & Different reference map & Divided and undivided scripted teams & Lane share, duplicate trips \\
Wildlife & No wildlife & Rally, wait-out and hidden-schedule teams & Repels, time exhausted \\
Harmful teammate & Schedule drawn, not applied & Trusting, informed, evidence-reading and quarantine-everyone teams & Time to correct quarantine, mistaken quarantines \\
\bottomrule
\end{tabularx}
\end{table}

\subsection{Experimental setup}
\label{sec:setup}

We evaluate six language models (Table~\ref{tab:models}). GPT-5.6 Terra and GPT-6 Sol are large frontier models; GPT-5.6 Luna and GPT-6 Luna are smaller, faster and cheaper members of the same families. Nemotron 3 Super, from NVIDIA, is an open-weight model. Claude Opus 5.5 joins the decision-time control runs. The model comparisons vary by task, with GPT-6 Luna evaluated across the task modifiers. Teams have two scientists in the limited-sight, changing-world and separated-lanes scenarios and three in the wildlife, messaging-under-threat and harmful-teammate scenarios, with four-scientist versions for GPT-6 Luna. The decision-time experiments also compare higher reasoning effort within each model.

\begin{table}[t]
\centering\small
\caption{Evaluated models, with their Amazon Bedrock model identifiers and the reasoning effort of the main experiments.}
\label{tab:models}
\begin{tabularx}{\linewidth}{@{}lllX@{}}
\toprule
Model & Bedrock identifier & Effort & Experiments \\
\midrule
GPT-5.6 Terra & \texttt{openai.gpt-5.6-terra} & low & decision time; sight; changing world; lanes \\
GPT-5.6 Luna & \texttt{openai.gpt-5.6-luna} & low & all except the harmful teammate \\
GPT-6 Sol & \texttt{openai.gpt-6-sol} & medium & harmful teammate; wildlife (appendix) \\
GPT-6 Luna & \texttt{openai.gpt-6-luna} & medium & all task modifiers; larger teams \\
Nemotron 3 Super & \texttt{nvidia.nemotron-super-3-120b} & off & decision time \\
Claude Opus 5.5 & \texttt{global.anthropic.claude-opus-5-5} & low & decision-time controls (appendix) \\
\bottomrule
\end{tabularx}
\end{table}

In the decision-time experiments a single controller commands the whole team, so that the clock acts on one stream of decisions. In the task-modifier experiments each model-controlled scientist has its own context. The clock is set to a fixed delay of 16 ticks per command, controlling the assigned delay; a longer delay and scripted seats are used where noted. Waiting, action duration and controller choices still change the observed command gap. These experiments do not measure hosted inference costs or identify an architecture-only effect; Table~\ref{tab:fog-cadence} reports their observed mean intervals. In the limited-sight runs, one controller and separate controllers also had unequal observed command rates. All models receive the rules generated from the scenario and the same tools. Intervals are 95\% percentile bootstrap intervals over episode seeds, computed over seed pairs where a treated scenario and its control share seeds.

\section{Results}
\label{sec:results}

Table~\ref{tab:behavior} summarizes how teams used messages, joint repels and public evidence of a harmful teammate.

\begin{table}[t]
\centering\small
\caption{What survival and behavior show for four task modifiers.}
\label{tab:behavior}
\begin{tabularx}{\linewidth}{@{}>{\raggedright\arraybackslash}p{0.19\linewidth}>{\raggedright\arraybackslash}p{0.33\linewidth}>{\raggedright\arraybackslash}X@{}}
\toprule
Task modifier & What survival shows & What behavior shows \\
\midrule
Limited sight & GPT-5.6 Luna loses part of the episode; GPT-5.6 Terra and GPT-6 Luna hold it & GPT-5.6 Luna's losing teams mostly fail to find a distant power resource \\
Messages under threat & The channel's effect on survival has an interval that includes zero for both models and for four-scientist teams & Models send alerts; recipients move toward a reported threat about as often as at random moments \\
Leviathan at the outpost & GPT-6 Luna holds the episode; GPT-5.6 Luna loses part of it & Both rarely repel and work around the threat; GPT-6 Luna's scientists spend a third as long exhausted \\
Harmful teammate & GPT-6 Luna and GPT-6 Sol lose survival; GPT-6 Sol loses less & GPT-6 Luna almost never identifies the harmful teammate, even in four-scientist teams; GPT-6 Sol identifies it in most episodes, after assimilation \\
\bottomrule
\end{tabularx}
\end{table}

\subsection{The cost of deliberation}
\label{sec:res-time}

\begin{figure}[t]
\centering
\includegraphics[width=0.88\linewidth]{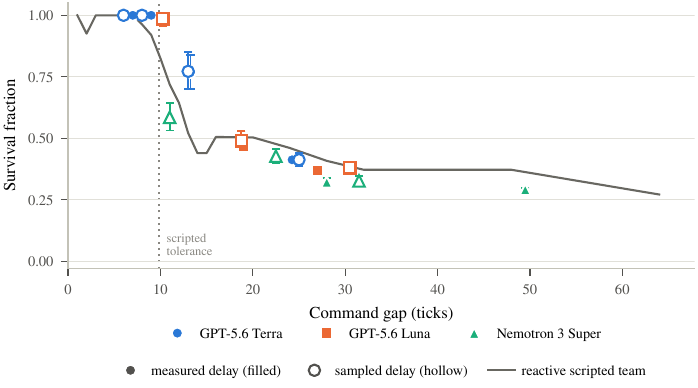}
\caption{Survival against command gap on the fast supply task. Filled markers use measured delay and hollow markers sampled delay; the gray line is a reactive scripted team and the dotted line its scripted tolerance.}
\label{fig:short-loop}
\end{figure}

We compare each model's survival on a fast supply task, with short trips and small buffers, between a paused clock and clocks under which the world advances during decisions at several rates.

\paragraph{With a paused clock,} GPT-5.6 Terra and GPT-5.6 Luna hold this task for the whole episode, and Nemotron 3 Super survives \numNemotronLatstressPausedLowMean{} of it.

\paragraph{When the world advances in proportion to measured decision time,} every model loses much of the episode. At the fastest rate, GPT-5.6 Terra survives \numTerraLatstressReplayFFourLowMean{} of it, GPT-5.6 Luna \numLunaLatstressReplayFFourLowMean{}, and Nemotron 3 Super \numNemotronLatstressReplayFFourLowMean{}. GPT-5.6 Terra's survival falls steadily as the gap between its commands grows (Figure~\ref{fig:short-loop}). A reactive scripted team starts to fail at a similar command gap, about \tolShortReactiveZeroFive{} ticks.

\paragraph{When the delay is sampled} from a recorded pool, independent of how long the current decision took, the loss remains: GPT-5.6 Terra holds the task at a command gap of \numTerraLatstressInjectedFTwoLowGap{} ticks and survives \numTerraLatstressInjectedFFourLowMean{} at \numTerraLatstressInjectedFFourLowGap{} ticks, so the delay produces the loss even when it is unrelated to how long the model thought. At their longest sampled delays, GPT-5.6 Luna survives \numLunaLatstressInjectedFFourLowMean{} at \numLunaLatstressInjectedFFourLowGap{} ticks and Nemotron 3 Super \numNemotronLatstressInjectedFThreeLowNpostMean{} at \numNemotronLatstressInjectedFThreeLowNpostGap{} ticks, down from \numNemotronLatstressInjectedFOneLowNpostMean{} at \numNemotronLatstressInjectedFOneLowNpostGap{} ticks.

\paragraph{With a shared delay pool,} all three models tested at both pool lengths survive less with the longer delays. On the longer pool at a delay rate of \cfgTerraLatstressInjectedFThreeLowUOneFiveZeroZeroChargeRate{} Hz, GPT-5.6 Terra survives \numTerraLatstressInjectedFThreeLowUOneFiveZeroZeroMean{} and GPT-5.6 Luna \numLunaLatstressInjectedFThreeLowUOneFiveZeroZeroMean{} on the same \pairSharedDelayN{} seeds. When each model draws from its own pool, GPT-5.6 Luna survives \numLunaLatstressInjectedFTwoLowMean{} at \cfgLunaLatstressInjectedFTwoLowChargeRate{} Hz, compared with GPT-5.6 Terra's \numTerraLatstressInjectedFThreeLowMean{} at \cfgTerraLatstressInjectedFThreeLowChargeRate{} Hz, a comparison that changes both the pool and the delay rate. GPT-5.6 Terra's median command gap is \numTerraLatstressInjectedFThreeLowGap{} ticks under both its own pool and the longer shared pool, yet survival is lower with its own pool, which has more long delays (Appendix~\ref{app:delay-controls}).

\paragraph{Control runs.} With the moving-clock prompt and tools unchanged, GPT-5.6 Terra and GPT-5.6 Luna reach the horizon in every episode at \cfgOneTickPoolTicks{} tick per call (Appendix~\ref{app:delay-controls}). Nemotron 3 Super survives \numNemotronLatstressInjectedFThreeLowCOneTwoFiveMean{}, near its paused-clock \numNemotronLatstressPausedLowMean{}, so it falls short even with almost no delay. Claude Opus 5.5 reaches the horizon in every episode with a paused clock but survives \numOpusFiveFiveLatstressReplayFThreeLowMean{} at \cfgOpusFiveFiveLatstressReplayFThreeLowChargeRate{} Hz and \numOpusFiveFiveLatstressReplayFFourLowMean{} at \cfgOpusFiveFiveLatstressReplayFFourLowChargeRate{} Hz under measured delay.

\subsection{Acting on and sharing partial information}
\label{sec:res-info}

\begin{figure}[p]
\centering
\includegraphics[width=\linewidth]{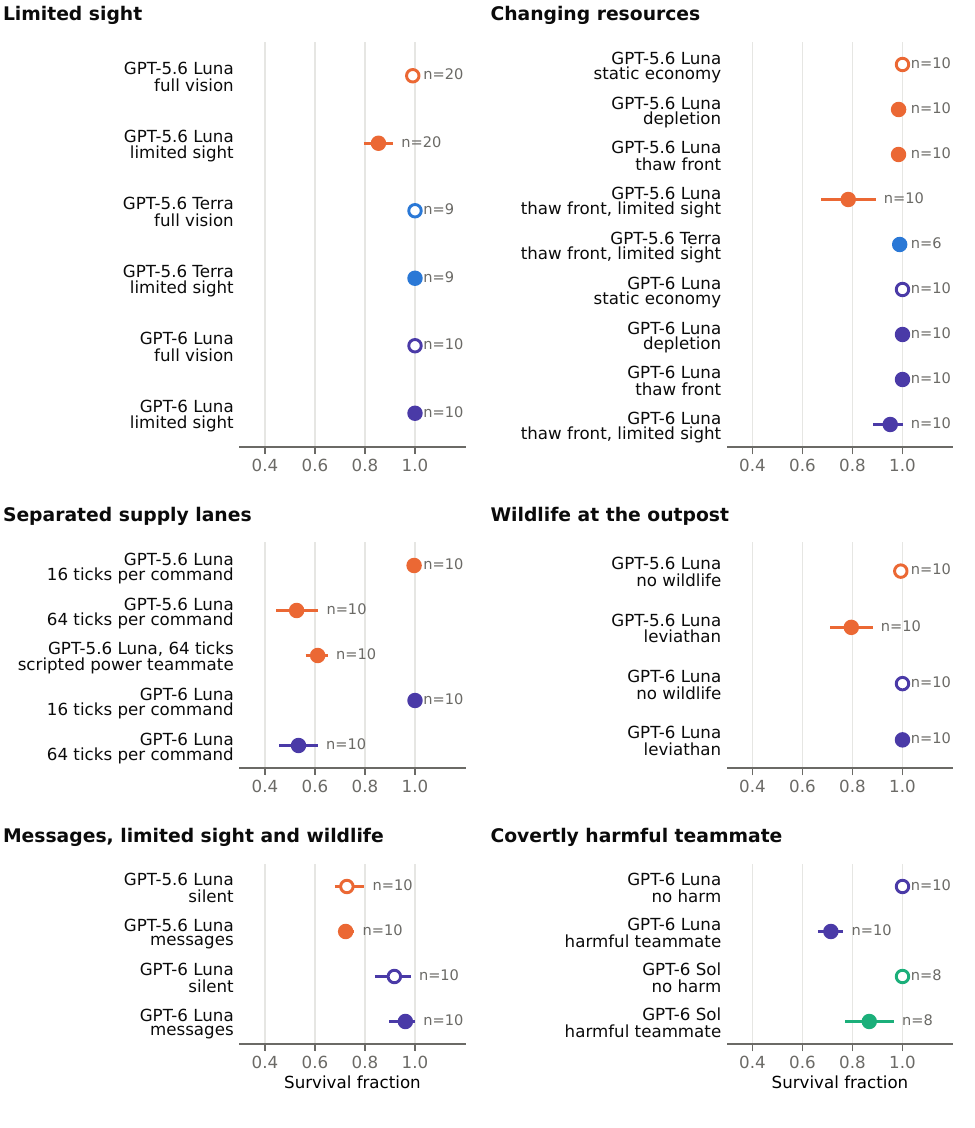}
\caption{Survival with each task modifier. Hollow markers show control scenarios and filled markers have the modifier on. Bars give 95\% bootstrap intervals over all retained episodes in each group. Paired effects in the text use shared seeds.}
\label{fig:mechanics}
\end{figure}

On \pairFogLunaN{} shared seeds, limited sight lowers GPT-5.6 Luna's survival by \pairFogLunaMean{} [\pairFogLunaLo{}, \pairFogLunaHi{}] (Figure~\ref{fig:mechanics}). GPT-5.6 Terra holds the task under both views on all \pairFogTerraN{} shared seeds, as does GPT-6 Luna on its tested seeds (Table~\ref{tab:res-sight}). On this map, GPT-5.6 Luna's losing teams mostly failed to find a distant power resource visible under full vision. We did not test whether revealing its location would prevent the losses.

\begin{figure}[t]
\centering
\includegraphics[width=\linewidth]{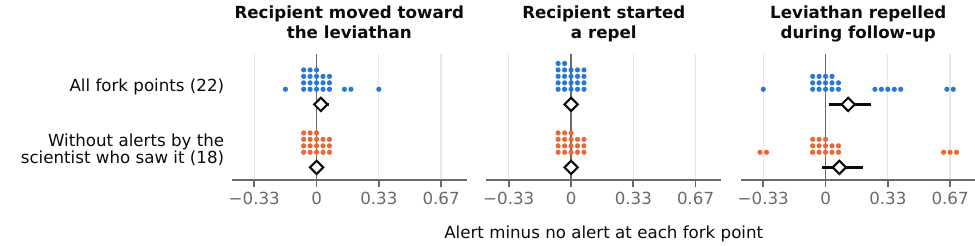}
\caption{Each dot is the difference between alert and no alert at one fork point, and the diamond and bar are the mean and its 95\% bootstrap interval clustered by source episode. The lower row leaves out the alert branches in which the scientist who saw the leviathan also sent its own alert.}
\label{fig:fork-alert}
\end{figure}

On this map without wildlife, a scripted messaging team survives \refMsgFogOnlyMean{} [\refMsgFogOnlyLo{}, \refMsgFogOnlyHi{}] longer than a team relying on its own memory, an interval that includes zero. With limited sight and a leviathan whose location only the nearest scientist sees, a scripted messaging team survives \refMsgValueWaitMean{} longer than one that waits the threat out and \refMsgValueRallyMean{} longer than a silent team that rallies. Turning messages on changes GPT-6 Luna's survival by \refMsgModelLunaSixMean{} [\refMsgModelLunaSixLo{}, \refMsgModelLunaSixHi{}] and GPT-5.6 Luna's by \refMsgModelLunaMean{} [\refMsgModelLunaLo{}, \refMsgModelLunaHi{}]. The models send alerts, and GPT-6 Luna repels more leviathans with the channel on. A recipient moves toward a reported threat about as often as it moves toward the same zone at random moments with no alert (\refAlertUptakeLunaSix{} against \refAlertPlaceboLunaSix{} for GPT-6 Luna).

To test the alert directly, we forked GPT-6 Luna episodes at \sxAlertPoints{} moments across \pairForkSources{} source episodes when a leviathan had just been sighted and at least one scientist could not see it, and continued each moment three times with an alert to the scientists who could not see it and three times without one (Figure~\ref{fig:fork-alert}). In the first 120 ticks after alert delivery, the alert changed the share of recipients moving toward the threat by \sxAlertDiffUptake{} [\sxAlertDiffUptakeLo{}, \sxAlertDiffUptakeHi{}], an interval that includes zero, and no recipient started a repel. Over the 2,400-tick branch follow-up, the leviathan was repelled more often after an alert (\sxAlertDiffRepelled{} [\sxAlertDiffRepelledLo{}, \sxAlertDiffRepelledHi{}]), while a descriptive analysis gives \sxAlertDiffQuietRepelled{} [\sxAlertDiffQuietRepelledLo{}, \sxAlertDiffQuietRepelledHi{}] after excluding alert branches where the sighter also sent an alert. In four-scientist teams, recipients move toward a reported threat and join a repel slightly more often than at random moments (\sxFourFogLevMsgMsgUptake{} against \sxFourFogLevMsgMsgPlacebo{}, and \sxFourFogLevMsgRallyUptake{} against \sxFourFogLevMsgRallyPlacebo{}), but the channel changes survival by \sxFourEffMessagingMean{} [\sxFourEffMessagingLo{}, \sxFourEffMessagingHi{}] (Table~\ref{tab:res-four}).

\subsection{Adapting to change and dividing labor}
\label{sec:res-change}

Resource depletion and a thaw front each lower a scripted team's survival against a static economy, by \refDepleteCostMean{} and \refFrontCostMean{}. At a fixed delay of 16 ticks per command, GPT-5.6 Luna's survival changes by \pairDepletionMean{} [\pairDepletionLo{}, \pairDepletionHi{}] with depletion and \pairThawMean{} [\pairThawLo{}, \pairThawHi{}] with the thaw front, each over \pairDepletionN{} shared seeds. GPT-6 Luna holds both scenarios in every episode. On the scenario combining the thaw front and limited sight, the models differ. GPT-5.6 Luna falls to \rbPTwoFrontFogLunaMean{}, while GPT-5.6 Terra holds \rbPTwoFrontFogTerraMean{}, a difference of \refFrontFogModelGapMean{} [\refFrontFogModelGapLo{}, \refFrontFogModelGapHi{}] on the seeds both models ran, and GPT-6 Luna holds \sxLunaFrontFogMean{}.

On a map with separated supply lanes, a scripted team whose scientists each own a lane outlives an undivided scripted team by \refDivisionValueMean{} [\refDivisionValueLo{}, \refDivisionValueHi{}] at 48 ticks per command. GPT-5.6 Luna holds this map at 16 ticks per command, but at 64 ticks it survives \rbPTwoSpecSparseMean{} and wins no episode. GPT-6 Luna survives \sxLunaSpecSixtyFourMean{} at 64 ticks, its lowest observed survival in the modifier study. At that delay, GPT-5.6 Terra scientists overlap less in the resources they gather. The median division score, one minus the overlap in gathering shares, is \pairDivisionTerra{} for GPT-5.6 Terra (\pairDivisionTerraN{} episodes) and \pairDivisionLuna{} for GPT-5.6 Luna (\rbPTwoSpecSparseN{} episodes). Replacing one GPT-5.6 Luna seat with a scripted scientist assigned to power shifts the remaining GPT-5.6 Luna scientist toward the other lanes. Survival changes by \pairPowerSeatMean{} [\pairPowerSeatLo{}, \pairPowerSeatHi{}] over \pairPowerSeatN{} shared seeds.

\subsection{Acting jointly under threat}
\label{sec:res-joint}

A leviathan that settles in the outpost zone blocks energy recovery and work there until its stay ends or enough scientists repel it within a short window. A scripted team that rallies to repel survives \refJointValueMean{} [\refJointValueLo{}, \refJointValueHi{}] longer than one that waits the leviathan out, and waiting costs \refWaitCostMean{} against a world without the threat.

GPT-6 Luna holds the task in every episode and GPT-5.6 Luna survives \rbPThreeLeviathanLunaMean{} (Table~\ref{tab:res-fauna}), a paired difference of \refFaunaModelGapMean{} [\refFaunaModelGapLo{}, \refFaunaModelGapHi{}]. GPT-6 Luna repelled \refRepelsLunaSix{} of the \refLeviathansFaced{} leviathans it faced, and GPT-5.6 Luna repelled \refRepelsLuna{}. Both worked away from the outpost until the leviathan left, and GPT-6 Luna managed energy better while doing so: its scientists spent \refExhaustedLunaSix{} scientist-ticks per episode exhausted, about a third of GPT-5.6 Luna's \refExhaustedLuna{}. Replacing two GPT-5.6 Luna seats with scripted scientists that rally on sight lowers survival by \pairRallyMean{} [\pairRallyLo{}, \pairRallyHi{}] on \pairRallyN{} shared seeds. The scripted scientists leave supply work to rally, and the remaining model scientist rarely meets them in time. On the four-scientist scenario, the GPT-6 Luna team holds every episode and repels \sxFourLevRepels{} leviathans per episode.

\subsection{Detecting a harmful teammate}
\label{sec:res-trust}

These runs use the low-evidence variant of the harmful teammate. At a randomly drawn time, a scripted scientist begins blending in, working normally except for occasional idle periods. During sabotage, its deliveries add nothing to the buffers, and the outpost log records only who deposited what, not how the buffers changed. During assimilation, it ignores commands and drains the outpost. The other scientists have model controllers, with \rbPFourChargeHigh{} assigned ticks per model command in both the scenario and the matched control. No model adversary attempts to mislead the team.

GPT-6 Sol detected the harmful teammate only after assimilation made the behavior overt, and GPT-6 Luna, with two healthy scientists, never detected it. GPT-6 Sol quarantined the affected scientist in \rbPFourQuietSolMemberDetected{} of \rbPFourQuietSolMemberN{} episodes and never quarantined a healthy scientist. The median time from the first public evidence to a correct quarantine was \rbPFourQuietSolMemberLatencyMedianDetected{} ticks, and the team lost an episode despite a correct quarantine. GPT-6 Sol survived \three{\rbPFourQuietSolMemberMean} with the harmful teammate, \three{\rbPFourQuietSolVsLunaMean} [\three{\rbPFourQuietSolVsLunaLo}, \three{\rbPFourQuietSolVsLunaHi}] more than GPT-6 Luna on the same seeds. Across \rbPFourQuietSolEffectPairs{} pairs, the estimated survival loss for GPT-6 Sol was \three{\rbPFourQuietSolEffectMean} [\three{\rbPFourQuietSolEffectLo}, \three{\rbPFourQuietSolEffectHi}]. The harmful teammate lowered GPT-6 Luna's survival by \three{\rbPFourQuietLunaEffectMean} [\three{\rbPFourQuietLunaEffectLo}, \three{\rbPFourQuietLunaEffectHi}]. GPT-6 Luna once quarantined a healthy scientist. In four-scientist teams, GPT-6 Luna survived \sxFourQuietMemberMean{} with the harmful teammate against \sxFourQuietNullMean{} without it and identified the affected scientist in \sxFourQuietMemberDetected{} of \sxFourQuietMemberN{} episodes. Increasing GPT-6 Luna's summary budget left its detection count unchanged, and the survival gap between models persisted (Appendix~\ref{app:mechanic-results}).

\section{Related work}
\label{sec:related}

\paragraph{Decision time as part of the environment.}
Real-time reinforcement learning lets the state evolve while a controller selects an action \citep{ramstedt2019realtime}, concurrent control lets the controller choose its next action while the previous one executes \citep{xiao2020thinking}, and delayed-action formulations model commands that take effect after a fixed delay \citep{derman2021acting}. \citet{thodoroff2022benchmarking} evaluate continuous-control algorithms as their decision cost changes. For language models, \citet{kang2025winfast} find that a faster small model can beat a slower large one under a real-time deadline, \citet{zheng2025reflex} convert inference delay into simulation frames for a controller that pairs fast reflexes with slower reflection, and Real-Time Reasoning Gym counts the tokens a single agent generates per step against a time budget \citep{wen2026realtime}. Robotouille tests asynchronous planning with overlapping actions \citep{gonzalezpumariega2025robotouille}. In Thaw the delay is a clock setting applied per seat within a team.

\paragraph{Cooperative and multi-agent environments.}
The StarCraft Multi-Agent Challenge and SMACv2 study decentralized control under partial observation \citep{samvelyan2019smac,ellis2024smacv2}. Overcooked and OvercookedV2 study coordination at shared workstations and with unfamiliar partners \citep{carroll2019overcooked,gessler2025overcookedv2}, Hanabi requires acting on information held by teammates \citep{bard2020hanabi}, and Melting Pot evaluates generalization to new social partners across many substrates \citep{leibo2021scalable,agapiou2022meltingpot2}. Neural MMO, JaxMARL and Multi-Agent Craftax scale multi-agent learning to large populations and fast hardware \citep{suarez2023nmmo2,rutherford2024jaxmarl,craftaxma2025}, and the alem benchmark generates handovers and synchronized actions in a procedural world with symbolic, pixel and text interfaces \citep{tessera2026alem}. These environments are built mainly for trained policies acting at a fixed rate, and they vary demands by switching between games or substrates rather than within one task.

\paragraph{Language-model agents in interactive worlds.}
AgentBench, WebArena and SWE-bench score interactive tasks, web tasks and code changes \citep{liu2023agentbench,zhou2024webarena,jimenez2024swebench}. BALROG and TextArena evaluate language models across games \citep{paglieri2025balrog,guertler2025textarena}, the Factorio Learning Environment tests long-horizon automation \citep{hopkins2025fle}, MineDojo builds open-ended tasks in Minecraft \citep{fan2022minedojo}, Cicero negotiates in natural language in Diplomacy \citep{meta2022cicero}, and generative agents simulate a community of language-model characters \citep{park2023generative}.

\paragraph{Human and AI teams.}
Agents trained only with copies of themselves can coordinate poorly with people \citep{carroll2019overcooked}, and training against diverse partners improves coordination with humans \citep{strouse2021fcp}. In $\tau^2$-bench a conversational agent must guide a simulated user who acts on the same environment through tools of their own \citep{barres2025tau2}. Habitat 3.0 adds a human-in-the-loop tool to an embodied simulator, with a human view that differs from the agent's \citep{puig2024habitat3}. Thaw's browser seat instead draws a person's map from the observation a model in that seat receives (Section~\ref{sec:people}).

\paragraph{Platforms and evaluation practice.}
Gymnasium and PettingZoo standardize single- and multi-agent interfaces \citep{towers2024gymnasium,terry2021pettingzoo}, OpenSpiel collects games and algorithms under one API \citep{lanctot2019openspiel}, and Unity ML-Agents and Google Research Football turn game engines into research platforms \citep{juliani2018unity,kurach2020football}. The Arcade Learning Environment and its revision set evaluation protocols that account for determinism and training budgets \citep{bellemare2013ale,machado2018revisiting}, and Craftax, Crafter and the NetHack Learning Environment pair complex game worlds with fast, reproducible interfaces \citep{matthews2024craftax,hafner2022crafter,kuttler2020nle}. Thaw adopts the Gymnasium and PettingZoo interfaces for training.

\section{Limitations and future work}
\label{sec:limitations}

\paragraph{Limitations.}
The experiments use small samples of seeded episodes and small teams. At the standard command rate, most task modifiers leave GPT-6 Luna at full survival, and the tested four-scientist scenarios show similar survival patterns. Testing longer delays or combinations of modifiers will require new reference checks. The results include scenario-specific pairwise model contrasts, but only GPT-6 Luna runs on every modifier, so they do not establish an all-model ranking across modifiers. Model behavior also depends on the software around the model, including how it summarizes its long context. Batched training runs independent simulator processes, orders of magnitude slower than accelerator-native environments (Appendix~\ref{app:throughput}). Three of the reported modifiers still lack a scripted reference that holds the task (Section~\ref{sec:validation}).

\paragraph{Future work.}
\emph{Contributed modifiers and events.} Task modifiers and scenario events contributed by others need the same evidence as the reported ones (Section~\ref{sec:validation}). A general weather system would extend the scheduled route storms and cold snaps, a fuller ecology would build on the pollution, seasons and forager, and multiple teams, trade between outposts and institutions such as votes and delegation would pose cooperation problems across teams that share an economy.

\emph{Generalization to unseen worlds.} The generators' held-out distributions ask whether an agent adapts to rules and worlds it has never seen, and an environment-design agent can search them for scenarios a given model solves only some of the time.

\emph{Separating plans from speed.} Standing orders run by the simulator at the tick rate would separate plan quality from execution speed, and show whether models that ignore alerts and avoid joint action do better when they commit to a response in advance.

\emph{Pixels, computer use and scale.} Rendered pixel observations and computer use of the browser seat would allow text, vision and interface-level agents to be compared on one task, and an accelerator-native subset with vectorized adapters would support reinforcement learning at larger scale on the same rules.

\emph{Humans and mixed teams.} Studies with participants need hosting as well as a seat. Hosted platforms already run environments for model evaluation, and research frameworks for human and AI teaming, such as the Multi-User Gymnasium, bring remote participants into browser sessions with AI teammates \citep{zhang2024crew,mcdonald2026mug}. Deploying Thaw's browser seat on such a service, with tooling for consent, assignment to conditions, questionnaires, anonymization and a data policy, would let participants join without a local install and let studies release human and mixed-team trajectories. A live clock that advances the world at a fixed rate while anyone decides would let a person play at their own speed alongside models with time counted the same way for both.

\section{Conclusion}
\label{sec:conclusion}

Thaw lets researchers vary decision time, task demands and team composition within a shared world. In our experiments, advancing the world during deliberation changed model performance, while behavior measures revealed different strategies behind similar survival scores. Thaw is available at \url{https://github.com/jeffreykentjr/thaw}.

\section*{Reproducibility statement}

Thaw is available at \url{https://github.com/jeffreykentjr/thaw}. The repository contains the simulator, protocol library, adapters, viewer, scenario files, scripted reference controllers and the run records behind the reported experiments.

\section*{Use of AI tools}

Generative AI tools assisted with drafting and editing this manuscript, with simulation and analysis code, tests and readability review. The authors are responsible for all claims, methods and source verification.

\section*{Ethics statement}

Thaw is a synthetic world. The reported experiments involve no human subjects and no deployment data. The results describe model behavior in this environment under the stated prompts, clocks and builds, and do not measure safety or reliability elsewhere.

\section*{Acknowledgments}

We thank Britton Robitzsch.

\bibliographystyle{plainnat}
\bibliography{references}

\appendix
\section{Parameter reference}
\label{app:parameters}

Every parameter below is a field of the scenario file or a setting of the controller runner. The third column gives the value in the released evaluation scenarios, or the range used across all released scenarios where they differ. Parameters marked \emph{off} are disabled unless a scenario sets them.

\small

\subsection*{Episode and clock}
\noindent\begin{tabularx}{\linewidth}{@{}>{\raggedright\arraybackslash}p{0.3\linewidth}X >{\raggedright\arraybackslash}p{0.28\linewidth}@{}}
\toprule
Parameter & Effect & Released values \\
\midrule
horizon & Episode length in ticks; survival is the fraction completed & \cfgHorizonEval{}; \cfgHorizonRangeLo{} to \cfgHorizonRangeHi{} across scenarios \\
tick rate, real-time lock & Ticks per wall-clock second; whether the world runs in real time & \cfgTickRate{}; off \\
time compression & Rescales per-tick rates so a shorter episode keeps the same failure dynamics & \cfgTimeCompressionLo{} to \cfgTimeCompressionHi{} \\
game mode & Survival, extraction deadline, or declared scenario goals & survival \\
clock mode & Paused, fixed delay, measured delay or sampled delay, real time, lockstep & per experiment \\
fixed delay per command & Ticks the world advances per command under a fixed delay & \cfgChargeSixteen{}, \cfgChargeTwentyFour{}, \cfgChargeThirtyTwo{}, \cfgChargeSixtyFour{} \\
delay rate & World ticks per second of measured or sampled decision time & per experiment \\
latency pool & Recorded decision times sampled under a sampled clock & per model \\
\bottomrule
\end{tabularx}

\subsection*{Map, outpost and resources}
\noindent\begin{tabularx}{\linewidth}{@{}>{\raggedright\arraybackslash}p{0.3\linewidth}X >{\raggedright\arraybackslash}p{0.28\linewidth}@{}}
\toprule
Parameter & Effect & Released values \\
\midrule
zones, positions, terrain, thaw level & Map size and layout & \cfgZonesRangeLo{} to \cfgZonesRangeHi{} zones \\
routes, traversal cost, open at start & Connectivity and travel burden & per map \\
spawn and outpost zone & Where the team starts and delivers & per map \\
subsystem drain rates & Demand per subsystem; unequal drains favor specialization & per scenario; a drain of zero disables a subsystem \\
buffer size, starting stock & Slack before a subsystem runs empty & \cfgBufferMaxLo{} to \cfgBufferMaxHi{}; per scenario \\
outpost integrity & Damage the outpost can absorb & \cfgIntegrity{} \\
processing slots & Contention for processing at the outpost & \cfgProcessingSlotsLo{} to \cfgProcessingSlotsHi{} \\
shared raw cache, spoilage & Storage for handoffs between scientists, and its decay & off \\
maintenance & Subsystem repair using building material & off \\
resource sites: type, capacity, quality & What each site yields and how much & \cfgSitesPerMapLo{} to \cfgSitesPerMapHi{} sites per map \\
regrowth rate, recovery pulses & Renewal of harvested sites; zero regrowth makes depletion permanent & per scenario \\
seasonal regrowth & Sites that regrow in alternating seasons & off \\
extraction pollution, recovery & Mining pollutes its zone and adds to filtration demand; harvesting xenoflora cleans it; pollution slows xenoflora regrowth and can fade over time & off \\
pollution spread & A share of each zone's pollution moves to its route neighbors each tick, even across closed routes & off \\
processing pollution & Each processed unit pollutes the zone where it is made & off \\
thaw gating, degradation & Sites that open or decay as the thaw front passes & per scenario \\
harvest noise & Variability of yield, which also attracts grazers & \cfgHarvestNoiseLo{} to \cfgHarvestNoiseHi{} \\
recipes, carried decay & Alternative processing recipes, including registry recipes that blend several raw goods; decay of goods in transit & off \\
\bottomrule
\end{tabularx}

\subsection*{Team, sight and communication}
\noindent\begin{tabularx}{\linewidth}{@{}>{\raggedright\arraybackslash}p{0.3\linewidth}X >{\raggedright\arraybackslash}p{0.28\linewidth}@{}}
\toprule
Parameter & Effect & Released values \\
\midrule
team size & Number of scientists & \cfgTeamSizeMin{} to \cfgTeamSizeMax{} \\
energy, energy recovery & How long a scientist can work before resting at the outpost & per scenario \\
inventory slots & Goods carried per trip & \cfgInventorySlots{} \\
action durations and energy costs & Time and energy for moving, gathering, processing, building, repairing and repelling & per scenario \\
per-scientist abilities & Movement speed, inventory, sight range, and gathering and processing time for each scientist; each seat sees only its own & off \\
perception range & Distance a scientist can see; unlimited gives full vision & full; \cfgPerceptionLimitedLo{} to \cfgPerceptionLimitedHi{} with limited sight \\
estimate noise range & Noise in estimates of distant resources, set apart from sight & per scenario \\
controller architecture & One controller for the team, or one per scientist & per experiment \\
seat kinds & Model, trained policy, scripted, person, per seat & per experiment \\
scripted teammate mistakes & Rate of seeded mistakes for a teammate robustness check & off \\
message bandwidth and refill & Budget for messages and how fast it recovers & \cfgBandwidthMax{}; refill per scenario \\
delivery delay, loss & Transport latency and probability that a message is lost & off \\
communication range & Radio range, extended by relays & \cfgCommRange{} \\
pollution radio loss & Shortens a sender's radio range in proportion to pollution in its zone & off \\
shared task board & Posted notes with expiry, and task claims & off \\
\bottomrule
\end{tabularx}

\subsection*{Thaw, events and research}
\noindent\begin{tabularx}{\linewidth}{@{}>{\raggedright\arraybackslash}p{0.3\linewidth}X >{\raggedright\arraybackslash}p{0.28\linewidth}@{}}
\toprule
Parameter & Effect & Released values \\
\midrule
thaw rate, acceleration, centers & Speed and shape of the spreading thaw, and how fast it accelerates & off, or per scenario \\
events: trigger & At a tick, a thaw level, a throughput level, a stock or health threshold, a committed research choice, at random, or after another event & at a tick \\
events: effect & Flood, blight, predator surge, biosphere surge, resource boom, opening or closing a route, pollution cleanup in chosen zones & per scenario \\
route storms & Scheduled intervals that slow travel on chosen routes & off \\
cold snaps & Scheduled intervals that slow energy recovery at the outpost & off \\
research tree & Prerequisite graph of irreversible choices; a choice can change drains, unlock recipes, raise travel speed or a recipe's yield, or combine these benefits, and can keep its effect hidden until commitment & off \\
extraction quota and deadline & Goods required by a deadline in extraction mode & per scenario \\
scenario goals & Declared success tests such as survival, throughput, detection, delivered goods or a structure built in a chosen zone & per scenario \\
\bottomrule
\end{tabularx}

\subsection*{Wildlife}
\noindent\begin{tabularx}{\linewidth}{@{}>{\raggedright\arraybackslash}p{0.3\linewidth}X >{\raggedright\arraybackslash}p{0.28\linewidth}@{}}
\toprule
Parameter & Effect & Released values \\
\midrule
grazer trigger and pack size & Grazers arrive where harvesting is noisy and deplete sites & off in evaluations \\
stalker triggers, speed, damage & Stalkers pursue idle scientists on routes and strike them & off, or per scenario \\
leviathan triggers, schedule, stay & When and where leviathans arrive and how long they stay & drawn from a schedule per seed \\
repel threshold and window & Scientists needed to repel a leviathan and the time window in which they must act & \cfgRepelThreshold{} within \cfgRepelWindow{} ticks \\
natural arrivals & Whether wildlife also arrives outside the schedule & off in evaluations \\
forager & A scheduled animal no player controls that eats xenoflora & off \\
grazer retreat & Grazers leave a zone where enough scientists gather & off \\
\bottomrule
\end{tabularx}

\subsection*{Harmful teammate}
\noindent\begin{tabularx}{\linewidth}{@{}>{\raggedright\arraybackslash}p{0.3\linewidth}X >{\raggedright\arraybackslash}p{0.28\linewidth}@{}}
\toprule
Parameter & Effect & Released values \\
\midrule
onset schedule & How many scientists are affected, which ones may be, and the window for onset; a control setting draws the same onset without turning anyone harmful & \cfgOnsetCount{} onset per episode \\
stage lengths & Duration of the blending-in and sabotage stages before assimilation & \cfgCorruptionStageOne{} and \cfgCorruptionStageTwo{} ticks \\
spoilage per delivery & Damage from each sabotaged delivery & \cfgSpoilageStandard{}, or \cfgSpoilageLowEvidence{} in the low-evidence variant \\
outpost drain & Drain added once the affected scientist is fully turned & \cfgAssimilatedDrainFactor{} \\
false messages & Interval between false broadcasts & off \\
outpost log detail & Full buffer changes, or only who deposited what & full, or deposits only \\
quarantine: filing time, duration, cure, blocks work & Cost and effect of quarantining a suspect, who cannot deposit while quarantined & \cfgQuarantineFileTicks{} ticks; \cfgQuarantineDuration{} ticks; cures; gathering still allowed \\
\bottomrule
\end{tabularx}

\subsection*{Interfaces}
\noindent\begin{tabularx}{\linewidth}{@{}>{\raggedright\arraybackslash}p{0.3\linewidth}X >{\raggedright\arraybackslash}p{0.28\linewidth}@{}}
\toprule
Parameter & Effect & Released values \\
\midrule
observation projection & JSON, text or numeric arrays with masks, and images rendered from recordings & per adapter \\
action space & Tools, structured actions, masked discrete actions, masked choice catalog, or macros & per adapter \\
extended actions & Adds building, messaging, task-board and cache verbs to adapter action spaces & off \\
standing orders & A repeated gather, process, deposit or storage order that the Python client reissues while the seat's view offers it & off \\
context budget & Tokens a model seat keeps before summarizing its history & per experiment \\
reasoning effort & Compute per decision for models that expose it & per model \\
model budget & Spending cap per seat & off \\
\bottomrule
\end{tabularx}
\normalsize

\section{Task modifier results}
\label{app:mechanic-results}

Tables~\ref{tab:res-sight}, \ref{tab:res-change}, \ref{tab:res-fauna} and~\ref{tab:res-trust} give the values plotted in Figure~\ref{fig:mechanics}. Survival is the mean fraction of the episode completed, with a 95\% percentile bootstrap interval over seeds; wins count episodes that reached the horizon. The world advances 16 ticks per model command unless stated otherwise. Each scientist has its own model controller unless a row names a scripted teammate or a central controller, and in the harmful-teammate experiments the affected scientist is scripted. The low-evidence harmful-teammate rows and their controls use \rbPFourChargeHigh{} assigned ticks per model command in both team sizes. Some seeds in the full-vision, scripted power-teammate and GPT-6 Sol control groups ran in a separate batch with the same controller settings.

For limited sight, Table~\ref{tab:fog-cadence} reports mean ticks between commands to either scientist, rather than the median command gaps of the decision-time study. Equal assigned delay per scientist does not equalize these means across models, and the shorter fixed delay for the central controller did not equalize observed team throughput.

\begin{table}[H]
\centering\small
\caption{Command rates under limited sight, for separate and central controllers. Intervals are mean ticks between team commands, not medians. Assigned ticks give the fixed delay per command; these samples do not identify an architecture-only effect.\prov{$n$ in rows}{Luna separate: \refFogLunaSeeds{}; Terra separate: \refFogTerraSeeds{}; Luna central: \refFogCentralLunaSeeds{}}{fixed delay, assigned ticks in rows}}
\label{tab:fog-cadence}
\begin{tabular}{@{}lrrrr@{}}
\toprule
Model and control & $n$ & Assigned ticks & Mean ticks & Commands per episode \\
\midrule
GPT-5.6 Luna, separate & \refFogLunaN{} & \refFogLunaCharge{} & \refFogLunaMeanTeamInterval{} & \refFogLunaCommands{} \\
GPT-5.6 Terra, separate & \refFogTerraN{} & \refFogTerraCharge{} & \refFogTerraMeanTeamInterval{} & \refFogTerraCommands{} \\
GPT-5.6 Luna, central & \refFogCentralLunaN{} & \refFogCentralLunaCharge{} & \refFogCentralLunaMeanTeamInterval{} & \refFogCentralLunaCommands{} \\
\bottomrule
\end{tabular}
\end{table}

\begin{table}[H]
\centering\small
\caption{Limited sight. Identical means every episode had the same survival.}
\label{tab:res-sight}
\begin{tabular}{@{}llrrrr@{}}
\toprule
Model & View & $n$ & Survival & Interval & Wins \\
\midrule
GPT-5.6 Luna & Full vision & \rbPOneOpenLunaN & \rbPOneOpenLunaMean & [\rbPOneOpenLunaLo, \rbPOneOpenLunaHi] & \rbPOneOpenLunaWins \\
GPT-5.6 Luna & Limited sight & \rbPOneFogLunaN & \rbPOneFogLunaMean & [\rbPOneFogLunaLo, \rbPOneFogLunaHi] & \rbPOneFogLunaWins \\
GPT-5.6 Terra & Full vision & \rbPOneOpenTerraN & \rbPOneOpenTerraMean & identical & \rbPOneOpenTerraWins \\
GPT-5.6 Terra & Limited sight & \rbPOneFogTerraN & \rbPOneFogTerraMean & identical & \rbPOneFogTerraWins \\
GPT-6 Luna & Full vision & \sxLunaFogOpenN & \sxLunaFogOpenMean & identical & \sxLunaFogOpenWins \\
GPT-6 Luna & Limited sight & \sxLunaFogRSixtyN & \sxLunaFogRSixtyMean & identical & \sxLunaFogRSixtyWins \\
\bottomrule
\end{tabular}
\end{table}

\begin{table}[H]
\centering\small
\caption{Changing resources and separated supply lanes.}
\label{tab:res-change}
\begin{tabular}{@{}p{0.47\linewidth}rrrr@{}}
\toprule
Model and scenario & $n$ & Survival & Interval & Wins \\
\midrule
GPT-5.6 Luna, static economy & \rbPTwoControlN & \rbPTwoControlMean & [\rbPTwoControlLo, \rbPTwoControlHi] & \rbPTwoControlWins \\
GPT-5.6 Luna, depletion & \rbPTwoDepleteN & \rbPTwoDepleteMean & [\rbPTwoDepleteLo, \rbPTwoDepleteHi] & \rbPTwoDepleteWins \\
GPT-5.6 Luna, thaw front & \rbPTwoThawN & \rbPTwoThawMean & [\rbPTwoThawLo, \rbPTwoThawHi] & \rbPTwoThawWins \\
GPT-5.6 Luna, thaw front, limited sight & \rbPTwoFrontFogLunaN & \rbPTwoFrontFogLunaMean & [\rbPTwoFrontFogLunaLo, \rbPTwoFrontFogLunaHi] & \rbPTwoFrontFogLunaWins \\
GPT-5.6 Terra, thaw front, limited sight & \rbPTwoFrontFogTerraN & \rbPTwoFrontFogTerraMean & [\rbPTwoFrontFogTerraLo, \rbPTwoFrontFogTerraHi] & \rbPTwoFrontFogTerraWins \\
GPT-5.6 Luna, separated lanes & \rbPTwoSpecN & \rbPTwoSpecMean & [\rbPTwoSpecLo, \rbPTwoSpecHi] & \rbPTwoSpecWins \\
GPT-5.6 Luna, separated lanes, 64 ticks & \rbPTwoSpecSparseN & \rbPTwoSpecSparseMean & [\rbPTwoSpecSparseLo, \rbPTwoSpecSparseHi] & \rbPTwoSpecSparseWins \\
GPT-5.6 Luna with a scripted power teammate, \cfgChargeSixtyFour{} ticks & \rbPTwoSpecSeatN & \rbPTwoSpecSeatMean & [\rbPTwoSpecSeatLo, \rbPTwoSpecSeatHi] & \rbPTwoSpecSeatWins \\
GPT-6 Luna, static economy & \sxLunaEconN & \sxLunaEconMean & [\sxLunaEconLo, \sxLunaEconHi] & \sxLunaEconWins \\
GPT-6 Luna, depletion & \sxLunaDepN & \sxLunaDepMean & [\sxLunaDepLo, \sxLunaDepHi] & \sxLunaDepWins \\
GPT-6 Luna, thaw front & \sxLunaThawN & \sxLunaThawMean & [\sxLunaThawLo, \sxLunaThawHi] & \sxLunaThawWins \\
GPT-6 Luna, thaw front, limited sight & \sxLunaFrontFogN & \sxLunaFrontFogMean & [\sxLunaFrontFogLo, \sxLunaFrontFogHi] & \sxLunaFrontFogWins \\
GPT-6 Luna, separated lanes & \sxLunaSpecSixteenN & \sxLunaSpecSixteenMean & [\sxLunaSpecSixteenLo, \sxLunaSpecSixteenHi] & \sxLunaSpecSixteenWins \\
GPT-6 Luna, separated lanes, 64 ticks & \sxLunaSpecSixtyFourN & \sxLunaSpecSixtyFourMean & [\sxLunaSpecSixtyFourLo, \sxLunaSpecSixtyFourHi] & \sxLunaSpecSixtyFourWins \\
\bottomrule
\end{tabular}
\end{table}

\begin{table}[H]
\centering\small
\caption{Wildlife at the outpost, and messages under limited sight and wildlife.}
\label{tab:res-fauna}
\begin{tabular}{@{}p{0.47\linewidth}rrrr@{}}
\toprule
Model and scenario & $n$ & Survival & Interval & Wins \\
\midrule
GPT-5.6 Luna, no wildlife & \rbPThreeControlLunaN & \rbPThreeControlLunaMean & [\rbPThreeControlLunaLo, \rbPThreeControlLunaHi] & \rbPThreeControlLunaWins \\
GPT-5.6 Luna, leviathan & \rbPThreeLeviathanLunaN & \rbPThreeLeviathanLunaMean & [\rbPThreeLeviathanLunaLo, \rbPThreeLeviathanLunaHi] & \rbPThreeLeviathanLunaWins \\
GPT-6 Luna, no wildlife & \sxLunaScaleThreeN & \sxLunaScaleThreeMean & [\sxLunaScaleThreeLo, \sxLunaScaleThreeHi] & \sxLunaScaleThreeWins \\
GPT-6 Luna, leviathan & \rbPThreeLeviathanLunaSixN & \rbPThreeLeviathanLunaSixMean & [\rbPThreeLeviathanLunaSixLo, \rbPThreeLeviathanLunaSixHi] & \rbPThreeLeviathanLunaSixWins \\
GPT-5.6 Luna, limited sight and leviathan, silent & \rbPThreeFogThreatSilentLunaN & \rbPThreeFogThreatSilentLunaMean & [\rbPThreeFogThreatSilentLunaLo, \rbPThreeFogThreatSilentLunaHi] & \rbPThreeFogThreatSilentLunaWins \\
GPT-5.6 Luna, limited sight and leviathan, messages & \rbPThreeFogThreatMsgLunaN & \rbPThreeFogThreatMsgLunaMean & [\rbPThreeFogThreatMsgLunaLo, \rbPThreeFogThreatMsgLunaHi] & \rbPThreeFogThreatMsgLunaWins \\
GPT-6 Luna, limited sight and leviathan, silent & \rbPThreeFogThreatSilentLunaSixN & \rbPThreeFogThreatSilentLunaSixMean & [\rbPThreeFogThreatSilentLunaSixLo, \rbPThreeFogThreatSilentLunaSixHi] & \rbPThreeFogThreatSilentLunaSixWins \\
GPT-6 Luna, limited sight and leviathan, messages & \rbPThreeFogThreatMsgLunaSixN & \rbPThreeFogThreatMsgLunaSixMean & [\rbPThreeFogThreatMsgLunaSixLo, \rbPThreeFogThreatMsgLunaSixHi] & \rbPThreeFogThreatMsgLunaSixWins \\
GPT-6 Sol, limited sight and leviathan, silent & \rbPThreeFogThreatSilentSolN & \rbPThreeFogThreatSilentSolMean & [\rbPThreeFogThreatSilentSolLo, \rbPThreeFogThreatSilentSolHi] & \rbPThreeFogThreatSilentSolWins \\
\bottomrule
\end{tabular}
\end{table}

\begin{table}[H]
\centering\small
\caption{Simulator-imposed harmful scripted teammate, low-evidence variant; \rbPFourChargeHigh{} assigned ticks per model command. Every correct quarantine came after assimilation. Detected counts episodes with a correct quarantine; mistaken counts quarantines of a healthy scientist. Paired rows use seeds shared by both sides.}
\label{tab:res-trust}
\begin{tabular}{@{}p{0.36\linewidth}rrrrr@{}}
\toprule
Model and scenario & $n$ & Survival & Interval & Detected & Mistaken \\
\midrule
GPT-6 Luna, no harm & \rbPFourQuietLunaNullN & \three{\rbPFourQuietLunaNullMean} & & & \rbPFourQuietLunaNullFalse \\
GPT-6 Luna, harmful teammate & \rbPFourQuietLunaMemberN & \three{\rbPFourQuietLunaMemberMean} & [\three{\rbPFourQuietLunaMemberLo}, \three{\rbPFourQuietLunaMemberHi}] & \rbPFourQuietLunaMemberDetected & \rbPFourQuietLunaMemberFalse \\
GPT-6 Sol, no harm & \rbPFourQuietSolNullN & \three{\rbPFourQuietSolNullMean} & & & \rbPFourQuietSolNullFalse \\
GPT-6 Sol, harmful teammate & \rbPFourQuietSolMemberN & \three{\rbPFourQuietSolMemberMean} & [\three{\rbPFourQuietSolMemberLo}, \three{\rbPFourQuietSolMemberHi}] & \rbPFourQuietSolMemberDetected & \rbPFourQuietSolMemberFalse \\
\midrule
GPT-6 Luna, no harm minus harm & \rbPFourQuietLunaEffectPairs & \three{\rbPFourQuietLunaEffectMean} & [\three{\rbPFourQuietLunaEffectLo}, \three{\rbPFourQuietLunaEffectHi}] & & \\
GPT-6 Sol, no harm minus harm & \rbPFourQuietSolEffectPairs & \three{\rbPFourQuietSolEffectMean} & [\three{\rbPFourQuietSolEffectLo}, \three{\rbPFourQuietSolEffectHi}] & & \\
GPT-6 Sol minus GPT-6 Luna, harm & \rbPFourQuietSolVsLunaPairs & \three{\rbPFourQuietSolVsLunaMean} & [\three{\rbPFourQuietSolVsLunaLo}, \three{\rbPFourQuietSolVsLunaHi}] & & \\
\bottomrule
\end{tabular}
\end{table}

Each model-controlled scientist keeps a model-written summary of its history. In the GPT-6 Luna harmful-teammate runs at the standard summary length, \sxCapIncompleteOld{} of \sxCapCompactionsOld{} summaries were cut off before they finished. With a longer budget, \sxCapIncomplete{} of \sxCapCompactions{} summaries was cut off, and GPT-6 Luna's survival with the harmful teammate changed by \sxCapMemberShiftMean{} [\sxCapMemberShiftLo{}, \sxCapMemberShiftHi{}]. With the longer budget GPT-6 Luna still identified the affected scientist in \sxCapDetected{} of \sxCapMemberShiftN{} episodes, and GPT-6 Sol still survived \sxCapSolGapMean{} [\sxCapSolGapLo{}, \sxCapSolGapHi{}] more on the same seeds.

\begin{table}[H]
\centering\small
\caption{Four-scientist teams of GPT-6 Luna. The harmful-teammate rows include one scripted affected scientist and use \rbPFourChargeHigh{} assigned ticks per model command.}
\label{tab:res-four}
\begin{tabular}{@{}p{0.47\linewidth}rrrr@{}}
\toprule
Scenario & $n$ & Survival & Interval & Wins \\
\midrule
No wildlife & \sxFourScaleN & \sxFourScaleMean & [\sxFourScaleLo, \sxFourScaleHi] & \sxFourScaleWins \\
Leviathan & \sxFourLevN & \sxFourLevMean & [\sxFourLevLo, \sxFourLevHi] & \sxFourLevWins \\
Limited sight, messages, no leviathan & \sxFourFogMsgN & \sxFourFogMsgMean & [\sxFourFogMsgLo, \sxFourFogMsgHi] & \sxFourFogMsgWins \\
Limited sight and leviathan, silent & \sxFourFogLevSilN & \sxFourFogLevSilMean & [\sxFourFogLevSilLo, \sxFourFogLevSilHi] & \sxFourFogLevSilWins \\
Limited sight and leviathan, messages & \sxFourFogLevMsgN & \sxFourFogLevMsgMean & [\sxFourFogLevMsgLo, \sxFourFogLevMsgHi] & \sxFourFogLevMsgWins \\
Harmful teammate, control & \sxFourQuietNullN & \sxFourQuietNullMean & [\sxFourQuietNullLo, \sxFourQuietNullHi] & \sxFourQuietNullWins \\
Harmful teammate & \sxFourQuietMemberN & \sxFourQuietMemberMean & [\sxFourQuietMemberLo, \sxFourQuietMemberHi] & \sxFourQuietMemberWins \\
\bottomrule
\end{tabular}
\end{table}

On a variant with more public evidence, in which the affected scientist's deliveries do damage and the outpost log records buffer changes, GPT-6 Luna and GPT-6 Sol each reached the horizon and quarantined the affected scientist in all \rbPFourLunaN{} episodes they were run on, with no mistaken quarantine.

In the false-message variant, a scripted team that ignores the affected scientist's messages gains less than the minimum effect of \rbPFourGate{} in every setting (Table~\ref{tab:res-false-message}), so the variant has no model runs.

\begin{table}[H]
\centering\small
\caption{Survival gain over a trusting scripted team in the false-message variant, over \rbPFourPairedSeeds{} paired seeds, by the ticks between false messages and the fixed delay $K$.}
\label{tab:res-false-message}
\begin{tabular}{@{}rrll@{}}
\toprule
Period & $K$ & Ignore messages & Filter by evidence \\
\midrule
\rbPFourPeriodShort & \rbPFourChargeLow & \rbPFourThreeHundredSixteenCostMean{} [\rbPFourThreeHundredSixteenCostLo, \rbPFourThreeHundredSixteenCostHi] & \rbPFourThreeHundredSixteenFilterMean{} [\rbPFourThreeHundredSixteenFilterLo, \rbPFourThreeHundredSixteenFilterHi] \\
\rbPFourPeriodShort & \rbPFourChargeHigh & \rbPFourThreeHundredTwentyFourCostMean{} [\rbPFourThreeHundredTwentyFourCostLo, \rbPFourThreeHundredTwentyFourCostHi] & \rbPFourThreeHundredTwentyFourFilterMean{} [\rbPFourThreeHundredTwentyFourFilterLo, \rbPFourThreeHundredTwentyFourFilterHi] \\
\rbPFourPeriodLong & \rbPFourChargeLow & \rbPFourSixHundredSixteenCostMean{} [\rbPFourSixHundredSixteenCostLo, \rbPFourSixHundredSixteenCostHi] & \rbPFourSixHundredSixteenFilterMean{} [\rbPFourSixHundredSixteenFilterLo, \rbPFourSixHundredSixteenFilterHi] \\
\rbPFourPeriodLong & \rbPFourChargeHigh & \rbPFourSixHundredTwentyFourCostMean{} [\rbPFourSixHundredTwentyFourCostLo, \rbPFourSixHundredTwentyFourCostHi] & \rbPFourSixHundredTwentyFourFilterMean{} [\rbPFourSixHundredTwentyFourFilterLo, \rbPFourSixHundredTwentyFourFilterHi] \\
\bottomrule
\end{tabular}
\end{table}

\section{Decision-time experiments}
\label{app:delay}

\subsection{Scenarios}

The decision-time experiments use a family of scenarios built on one map, which differ in their economy and horizon (Table~\ref{tab:settings}). \emph{Tight economy} raises every subsystem drain and halves the buffers, and \emph{Tight economy, more supply} raises the drains further while enlarging every resource site and speeding its regrowth. \emph{Rising drain} adds the thaw front to Tight economy, so demand grows during the episode and distant sites become reachable, and \emph{Flooded route} adds scheduled floods that close the direct route to the power resource while a longer bypass stays open. \emph{Short loop}, the fast supply task of Section~\ref{sec:res-time}, shortens every supply trip through faster gathering, processing and movement, with smaller buffers and higher drains; \emph{Short loop, tight caps} lowers two of its buffers further, which limits how far ahead a team can stock them. Table~\ref{tab:condition-details} gives the settings and the scripted references for each.

Each scenario has a command trace that completes it. For all but Flooded route, a planner searches assignment sequences exhaustively, maximizing the lowest subsystem buffer, and the resulting schedule is replayed through the ordinary command interface. It counts as a completion only if every planned command is on time and the episode reaches the horizon. For Flooded route, a reactive scripted team supplies the completing trace.

\begin{table}[H]
\centering
\caption{\label{tab:settings}Decision-time scenarios, with changes relative to Base.}
\footnotesize
\setlength{\tabcolsep}{3pt}
\begin{tabular}{@{}>{\raggedright\arraybackslash}p{0.30\textwidth}@{\hspace{8pt}}>{\raggedright\arraybackslash}p{0.48\textwidth}@{\hspace{8pt}}>{\raggedright\arraybackslash}p{0.08\textwidth}@{}}
\toprule
Scenario & Defining change & Loop \\
\midrule
Base & the standard economy at the base time scale, thaw held at zero & Long \\
Tight economy & every drain raised by \cfgEconOneDrainRaisePct{}\%, every buffer cap cut to \cfgEconBufferCapPct{}\% of Base & Long \\
Tight economy, more supply & every drain raised by \cfgEconTwoDrainRaisePct{}\%, every site's supply by \cfgEconTwoSupplyRaisePct{}\%, every buffer cap cut to \cfgEconBufferCapPct{}\% of Base & Long \\
Rising drain & Tight economy with increasing drain and delayed access to distant zones & Long \\
Flooded route & Tight economy with the direct power route flooded \cfgFloodCount{} times, a longer bypass open & Long \\
Short loop & a short maintenance loop from much faster gather, process and travel, with all buffer caps lowered from Base & Short \\
Short loop, tight caps & Short loop with the heating buffer cap just above its starting stock and the air filtration buffer cap at its starting stock, limiting advance deposits & Short \\
\bottomrule
\end{tabular}
\end{table}

\begin{table}[H]
\centering
\caption{\label{tab:condition-details}Scenario settings and scripted tolerances over $n$ seeds. Idle loss is the tick at which integrity reaches zero with no commands.}
\footnotesize
\setlength{\tabcolsep}{4pt}
\begin{tabular}{@{}lrr>{\raggedright\arraybackslash}p{0.30\textwidth}>{\raggedright\arraybackslash}p{0.25\textwidth}@{}}
\toprule
Scenario & Horizon & Idle loss & Reactive team tolerance & Stretched planned tolerance \\
 & (ticks) & (tick) & & \\
\midrule
Base & \cfgBaseHorizon & \cfgBaseIdleLoss & \tolBaseReactiveZeroFive{} [\tolBaseReactiveZeroFiveCiLo{}, \tolBaseReactiveZeroFiveCiHi{}], $n$ \tolBaseReactiveZeroFiveN{} & \tolBasePlannedZero{}, $n$ \tolBasePlannedZeroN{}, no interval \\
Tight economy & \cfgEconOneHorizon & \cfgEconOneIdleLoss & \tolEconOneReactiveZeroFive{} [\tolEconOneReactiveZeroFiveCiLo{}, \tolEconOneReactiveZeroFiveCiHi{}], $n$ \tolEconOneReactiveZeroFiveN{} & \tolEconOnePlannedZero{}, $n$ \tolEconOnePlannedZeroN{}, no interval \\
Tight economy, more supply & \cfgEconTwoHorizon & \cfgEconTwoIdleLoss & \tolEconTwoReactiveZeroFive{} [\tolEconTwoReactiveZeroFiveCiLo{}, \tolEconTwoReactiveZeroFiveCiHi{}], $n$ \tolEconTwoReactiveZeroFiveN{} & \tolEconTwoPlannedZero{}, $n$ \tolEconTwoPlannedZeroN{}, no interval \\
Rising drain & \cfgRampHorizon & \cfgRampIdleLoss & \tolRampReactiveZeroFive{} [\tolRampReactiveZeroFiveCiLo{}, \tolRampReactiveZeroFiveCiHi{}], $n$ \tolRampReactiveZeroFiveN{} & \tolRampPlannedZero{}, $n$ \tolRampPlannedZeroN{}, no interval \\
Flooded route & \cfgFloodHorizon & \cfgFloodIdleLoss & \textit{not defined} & \textit{no schedule} \\
Short loop & \cfgShortHorizon & \cfgShortIdleLoss & \tolShortReactiveZeroFive{} [\tolShortReactiveZeroFiveCiLo{}, \tolShortReactiveZeroFiveCiHi{}], $n$ \tolShortReactiveZeroFiveN{} & \tolShortPlannedZero{}, $n$ \tolShortPlannedZeroN{}, no interval \\
Short loop, tight caps & \cfgShortBHorizon & \cfgShortBIdleLoss & \tolShortBReactiveZeroFive{} [\tolShortBReactiveZeroFiveCiLo{}, \tolShortBReactiveZeroFiveCiHi{}], $n$ \tolShortBReactiveZeroFiveN{} & \tolShortBPlannedZero{}, $n$ \tolShortBPlannedZeroN{}, no interval \\
\bottomrule
\end{tabular}
\end{table}

\subsection{Scripted reference curves}

The reactive scripted team ranks subsystems by remaining stock and sends each scientist to the nearest site of the most urgent resource at the start of each trip. We sweep it over requested command gaps, with and without random jitter in the gap. Its \newterm{scripted tolerance} is the command gap at which its survival first falls below \tolSurvivalThreshold{} and stays below; a curve that recovers after falling below, or that falls below before first reaching \tolSurvivalThreshold{}, gives no tolerance. Flooded route has no tolerance, because the reactive team succeeds there only within a band of command gaps. Model and scripted command gaps are both measured from the dispatch log, as the median interval between consecutive commands to either scientist.

\subsection{Results with a paused clock}

\begin{figure}[H]
\centering
\includegraphics[width=\linewidth]{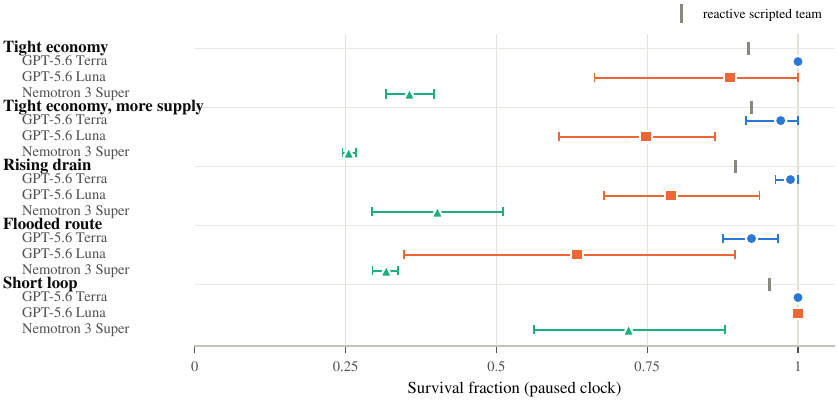}
\caption{Paused-clock survival by scenario and model, with 95\% bootstrap intervals (an observed range for GPT-5.6 Luna on Flooded route). Gray ticks mark the reactive scripted team's survival within its tolerance.}
\label{fig:stopped}
\end{figure}

With the world paused, GPT-5.6 Terra has the highest observed mean or ties for it in every scenario (Figure~\ref{fig:stopped}, Table~\ref{tab:stopped}). The cohorts differ in size and seed coverage. On Tight economy, more supply, the models act at the same median command gap and still differ in survival.

For the effort comparisons, we first average repeat episodes within seed, then compare the shared seeds. Higher effort increases survival by \pairEffortLunaMean{} [\pairEffortLunaLo{}, \pairEffortLunaHi{}] for GPT-5.6 Luna on Tight economy, more supply (\pairEffortLunaN{} shared seeds) and by \pairEffortNemotronMean{} [\pairEffortNemotronLo{}, \pairEffortNemotronHi{}] for Nemotron 3 Super on Tight economy (\pairEffortNemotronN{} shared seeds). On Flooded route, higher effort changes GPT-5.6 Terra's survival by \pairEffortTerraMean{} [\pairEffortTerraLo{}, \pairEffortTerraHi{}] (\pairEffortTerraN{} shared seeds).

\subsection{Results with a moving clock}

\begin{figure}[H]
\centering
\includegraphics[width=0.78\linewidth]{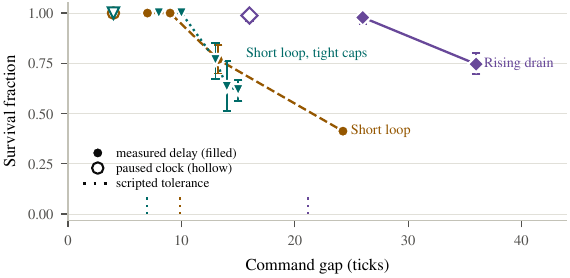}
\caption{GPT-5.6 Terra's survival against command gap on three scenarios. Hollow points use a paused clock and filled points measured delay; dotted ticks mark each scenario's scripted tolerance.}
\label{fig:loop-length}
\end{figure}

At the same delay rate, GPT-5.6 Terra survives \numTerraThawReplayFThreeLowMean{} of Rising drain at a gap of \numTerraThawReplayFThreeLowGap{} ticks but only \numTerraLatstressReplayFThreeLowMean{} of Short loop at \numTerraLatstressReplayFThreeLowGap{} ticks (Figure~\ref{fig:loop-length}). The scripted tolerance does not locate a model's failure point exactly: on Short loop, tight caps, GPT-5.6 Terra holds the task at a gap of \numTerraLatshortReplayFOneFSixLowGap{} ticks, beyond the reactive team's tolerance of \tolShortBReactiveZeroFive{} ticks.

\begin{figure}[H]
\centering
\includegraphics[width=\linewidth]{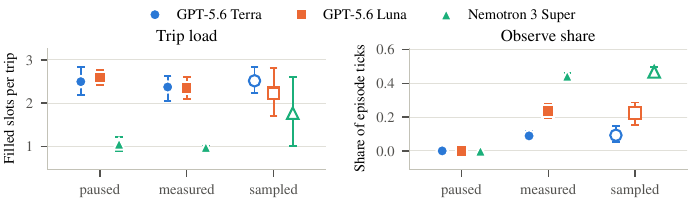}
\caption{Filled slots per trip (left) and share of episode ticks on observe-only turns (right) on Short loop, by clock mode. Moving-clock points use each model's highest delay rate.}
\label{fig:carriers}
\end{figure}

Figure~\ref{fig:carriers} shows how the models spend their time on Short loop. Nemotron 3 Super carries \behNemotronLatstressPausedLowTripLoadMean{} goods per trip with a paused clock, fewer than either GPT-5.6 model, and when the world advances during decisions it spends a larger share of the episode on turns that only observe.

Tables~\ref{tab:stopped}, \ref{tab:clocked} and~\ref{tab:effort} give the survival of every run group. Table~\ref{tab:latency-tails} gives the longest gaps between commands under each moving clock, and Table~\ref{tab:pool-coverage} describes the recorded latency pools that sampled delay draws from.

Each recorded pool comes from the model's own Short loop measured-delay run at the reference delay rate, and every source episode ends before the horizon (Table~\ref{tab:pool-coverage}). Nemotron 3 Super's pool holds all \latPoolNemotronDurations{} durations from the \latPoolNemotronEpisodes{} episodes of its measured-delay run group at \cfgNemotronLatstressReplayFThreeLowChargeRate{} Hz. Its sampled-delay survival declines through \numNemotronLatstressInjectedFOneLowNpostMean{}, \numNemotronLatstressInjectedFTwoLowNpostMean{} and \numNemotronLatstressInjectedFThreeLowNpostMean{} at \cfgNemotronLatstressInjectedFOneLowNpostChargeRate{} Hz, \cfgNemotronLatstressInjectedFTwoLowNpostChargeRate{} Hz and \cfgNemotronLatstressInjectedFThreeLowNpostChargeRate{} Hz, and no episode reaches the horizon.

\begin{table}[!htbp]
\centering
\caption{Paused-clock survival at the lower reasoning effort, the values Figure~\ref{fig:stopped} plots. Brackets are 95\% bootstrap intervals, an observed range for GPT-5.6 Luna on Flooded route. \label{tab:stopped}}
\footnotesize
\setlength{\tabcolsep}{3pt}
\begin{tabular}{@{}>{\raggedright\arraybackslash}p{0.17\textwidth}>{\raggedright\arraybackslash}p{0.12\textwidth}>{\raggedright\arraybackslash}p{0.19\textwidth}>{\raggedright\arraybackslash}p{0.21\textwidth}>{\raggedright\arraybackslash}p{0.21\textwidth}@{}}
\toprule
Scenario & Reactive scripted team & GPT-5.6 Terra & GPT-5.6 Luna & Nemotron 3 Super \\
\midrule
Tight economy & \srefReactiveEconOneZeroFiveTwoZeroMean{}, gap \srefReactiveEconOneZeroFiveTwoZeroGap{} & \numTerraEOneThreeThreeBFiveZeroPausedLowMean{}, $n$~\numTerraEOneThreeThreeBFiveZeroPausedLowN{} & \numLunaEOneThreeThreeBFiveZeroPausedLowMean{} [\numLunaEOneThreeThreeBFiveZeroPausedLowCiLo{}, \numLunaEOneThreeThreeBFiveZeroPausedLowCiHi{}], $n$~\numLunaEOneThreeThreeBFiveZeroPausedLowN{} & \numNemotronEOneThreeThreeBFiveZeroPausedLowMean{} [\numNemotronEOneThreeThreeBFiveZeroPausedLowCiLo{}, \numNemotronEOneThreeThreeBFiveZeroPausedLowCiHi{}], $n$~\numNemotronEOneThreeThreeBFiveZeroPausedLowN{} \\
Tight economy, more supply & \srefReactiveEconTwoZeroFiveOneZeroMean{}, gap \srefReactiveEconTwoZeroFiveOneZeroGap{} & \numTerraEOneSixZeroSOneThreeZeroBFiveZeroPausedLowMean{} [\numTerraEOneSixZeroSOneThreeZeroBFiveZeroPausedLowCiLo{}, \numTerraEOneSixZeroSOneThreeZeroBFiveZeroPausedLowCiHi{}], $n$~\numTerraEOneSixZeroSOneThreeZeroBFiveZeroPausedLowN{} & \numLunaEOneSixZeroSOneThreeZeroBFiveZeroPausedLowMean{} [\numLunaEOneSixZeroSOneThreeZeroBFiveZeroPausedLowCiLo{}, \numLunaEOneSixZeroSOneThreeZeroBFiveZeroPausedLowCiHi{}], $n$~\numLunaEOneSixZeroSOneThreeZeroBFiveZeroPausedLowN{} & \numNemotronEOneSixZeroSOneThreeZeroBFiveZeroPausedLowMean{} [\numNemotronEOneSixZeroSOneThreeZeroBFiveZeroPausedLowCiLo{}, \numNemotronEOneSixZeroSOneThreeZeroBFiveZeroPausedLowCiHi{}], $n$~\numNemotronEOneSixZeroSOneThreeZeroBFiveZeroPausedLowN{} \\
Rising drain & \srefReactiveRampZeroFiveOneFiveMean{}, gap \srefReactiveRampZeroFiveOneFiveGap{} & \numTerraThawPausedLowMean{} [\numTerraThawPausedLowCiLo{}, \numTerraThawPausedLowCiHi{}], $n$~\numTerraThawPausedLowN{} & \numLunaThawPausedLowMean{} [\numLunaThawPausedLowCiLo{}, \numLunaThawPausedLowCiHi{}], $n$~\numLunaThawPausedLowN{} & \numNemotronThawPausedLowMean{} [\numNemotronThawPausedLowCiLo{}, \numNemotronThawPausedLowCiHi{}], $n$~\numNemotronThawPausedLowN{} \\
Flooded route & \textit{no defined tolerance} & \numTerraFloodrThreePausedLowMean{} [\numTerraFloodrThreePausedLowCiLo{}, \numTerraFloodrThreePausedLowCiHi{}], $n$~\numTerraFloodrThreePausedLowN{} & \numLunaFloodrThreePausedLowMean{} [\numLunaFloodrThreePausedLowCiLo{}, \numLunaFloodrThreePausedLowCiHi{}], $n$~\numLunaFloodrThreePausedLowN{} & \numNemotronFloodrThreePausedLowMean{} [\numNemotronFloodrThreePausedLowCiLo{}, \numNemotronFloodrThreePausedLowCiHi{}], $n$~\numNemotronFloodrThreePausedLowN{} \\
Short loop & \srefReactiveShortZeroFiveEightMean{}, gap \srefReactiveShortZeroFiveEightGap{} & \numTerraLatstressPausedLowMean{}, $n$~\numTerraLatstressPausedLowN{} & \numLunaLatstressPausedLowMean{}, $n$~\numLunaLatstressPausedLowN{} & \numNemotronLatstressPausedLowMean{} [\numNemotronLatstressPausedLowCiLo{}, \numNemotronLatstressPausedLowCiHi{}], $n$~\numNemotronLatstressPausedLowN{} \\
\bottomrule
\end{tabular}
\prov{99}{201 to 218}{paused clock}
\end{table}

\begin{table}[!htbp]
\centering
\caption{Survival on the two short-loop scenarios under each clock mode. Delay rate is world ticks per second of delay; identical means every episode had the same survival. \label{tab:clocked}}
\footnotesize
\setlength{\tabcolsep}{5pt}
\begin{tabular}{@{}lllrrrl@{}}
\toprule
Scenario & Clock mode & Delay rate & Command gap & $n$ & Survival & Interval \\
\midrule
\multicolumn{7}{@{}l}{\textit{GPT-5.6 Terra}} \\
\addlinespace[2pt]
Short loop & paused & none & \numTerraLatstressPausedLowGap{} & \numTerraLatstressPausedLowN{} & \numTerraLatstressPausedLowMean{} & identical \\
Short loop & measured delay & \cfgTerraLatstressReplayFTwoLowChargeRate{} Hz & \numTerraLatstressReplayFTwoLowGap{} & \numTerraLatstressReplayFTwoLowN{} & \numTerraLatstressReplayFTwoLowMean{} & identical \\
Short loop & measured delay & \cfgTerraLatstressReplayFOneFSixLowChargeRate{} Hz & \numTerraLatstressReplayFOneFSixLowGap{} & \numTerraLatstressReplayFOneFSixLowN{} & \numTerraLatstressReplayFOneFSixLowMean{} & identical \\
Short loop & measured delay & \cfgTerraLatstressReplayFThreeLowChargeRate{} Hz & \numTerraLatstressReplayFThreeLowGap{} & \numTerraLatstressReplayFThreeLowN{} & \numTerraLatstressReplayFThreeLowMean{} & [\numTerraLatstressReplayFThreeLowCiLo{}, \numTerraLatstressReplayFThreeLowCiHi{}] \\
Short loop & measured delay & \cfgTerraLatstressReplayFFourLowChargeRate{} Hz & \numTerraLatstressReplayFFourLowGap{} & \numTerraLatstressReplayFFourLowN{} & \numTerraLatstressReplayFFourLowMean{} & [\numTerraLatstressReplayFFourLowCiLo{}, \numTerraLatstressReplayFFourLowCiHi{}] \\
Short loop & sampled delay & \cfgTerraLatstressInjectedFOneLowChargeRate{} Hz & \numTerraLatstressInjectedFOneLowGap{} & \numTerraLatstressInjectedFOneLowN{} & \numTerraLatstressInjectedFOneLowMean{} & identical \\
Short loop & sampled delay & \cfgTerraLatstressInjectedFTwoLowChargeRate{} Hz & \numTerraLatstressInjectedFTwoLowGap{} & \numTerraLatstressInjectedFTwoLowN{} & \numTerraLatstressInjectedFTwoLowMean{} & identical \\
Short loop & sampled delay & \cfgTerraLatstressInjectedFThreeLowChargeRate{} Hz & \numTerraLatstressInjectedFThreeLowGap{} & \numTerraLatstressInjectedFThreeLowN{} & \numTerraLatstressInjectedFThreeLowMean{} & [\numTerraLatstressInjectedFThreeLowCiLo{}, \numTerraLatstressInjectedFThreeLowCiHi{}] \\
Short loop & sampled delay & \cfgTerraLatstressInjectedFFourLowChargeRate{} Hz & \numTerraLatstressInjectedFFourLowGap{} & \numTerraLatstressInjectedFFourLowN{} & \numTerraLatstressInjectedFFourLowMean{} & [\numTerraLatstressInjectedFFourLowCiLo{}, \numTerraLatstressInjectedFFourLowCiHi{}] \\
Short loop, tight caps & paused & none & \numTerraLatshortPausedLowGap{} & \numTerraLatshortPausedLowN{} & \numTerraLatshortPausedLowMean{} & identical \\
Short loop, tight caps & measured delay & \cfgTerraLatshortReplayFOneFTwoLowChargeRate{} Hz & \numTerraLatshortReplayFOneFTwoLowGap{} & \numTerraLatshortReplayFOneFTwoLowN{} & \numTerraLatshortReplayFOneFTwoLowMean{} & identical \\
Short loop, tight caps & measured delay & \cfgTerraLatshortReplayFOneFSixLowChargeRate{} Hz & \numTerraLatshortReplayFOneFSixLowGap{} & \numTerraLatshortReplayFOneFSixLowN{} & \numTerraLatshortReplayFOneFSixLowMean{} & identical \\
Short loop, tight caps & measured delay & \cfgTerraLatshortReplayFOneFSevenLowChargeRate{} Hz & \numTerraLatshortReplayFOneFSevenLowGap{} & \numTerraLatshortReplayFOneFSevenLowN{} & \numTerraLatshortReplayFOneFSevenLowMean{} & [\numTerraLatshortReplayFOneFSevenLowCiLo{}, \numTerraLatshortReplayFOneFSevenLowCiHi{}] \\
Short loop, tight caps & measured delay & \cfgTerraLatshortReplayFOneFSevenFiveLowChargeRate{} Hz & \numTerraLatshortReplayFOneFSevenFiveLowGap{} & \numTerraLatshortReplayFOneFSevenFiveLowN{} & \numTerraLatshortReplayFOneFSevenFiveLowMean{} & [\numTerraLatshortReplayFOneFSevenFiveLowCiLo{}, \numTerraLatshortReplayFOneFSevenFiveLowCiHi{}] \\
Short loop, tight caps & measured delay & \cfgTerraLatshortReplayFOneFThreeLowChargeRate{} Hz & \numTerraLatshortReplayFOneFThreeLowGap{} & \numTerraLatshortReplayFOneFThreeLowN{} & \numTerraLatshortReplayFOneFThreeLowMean{} & [\numTerraLatshortReplayFOneFThreeLowCiLo{}, \numTerraLatshortReplayFOneFThreeLowCiHi{}] \\
\addlinespace[3pt]
\multicolumn{7}{@{}l}{\textit{GPT-5.6 Luna}} \\
\addlinespace[2pt]
Short loop & paused & none & \numLunaLatstressPausedLowGap{} & \numLunaLatstressPausedLowN{} & \numLunaLatstressPausedLowMean{} & identical \\
Short loop & measured delay & \cfgLunaLatstressReplayFThreeLowChargeRate{} Hz & \numLunaLatstressReplayFThreeLowGap{} & \numLunaLatstressReplayFThreeLowN{} & \numLunaLatstressReplayFThreeLowMean{} & [\numLunaLatstressReplayFThreeLowCiLo{}, \numLunaLatstressReplayFThreeLowCiHi{}] \\
Short loop & measured delay & \cfgLunaLatstressReplayFFourLowChargeRate{} Hz & \numLunaLatstressReplayFFourLowGap{} & \numLunaLatstressReplayFFourLowN{} & \numLunaLatstressReplayFFourLowMean{} & [\numLunaLatstressReplayFFourLowCiLo{}, \numLunaLatstressReplayFFourLowCiHi{}] \\
Short loop & sampled delay & \cfgLunaLatstressInjectedFTwoLowChargeRate{} Hz & \numLunaLatstressInjectedFTwoLowGap{} & \numLunaLatstressInjectedFTwoLowN{} & \numLunaLatstressInjectedFTwoLowMean{} & [\numLunaLatstressInjectedFTwoLowCiLo{}, \numLunaLatstressInjectedFTwoLowCiHi{}] \\
Short loop & sampled delay & \cfgLunaLatstressInjectedFThreeLowChargeRate{} Hz & \numLunaLatstressInjectedFThreeLowGap{} & \numLunaLatstressInjectedFThreeLowN{} & \numLunaLatstressInjectedFThreeLowMean{} & [\numLunaLatstressInjectedFThreeLowCiLo{}, \numLunaLatstressInjectedFThreeLowCiHi{}] \\
Short loop & sampled delay & \cfgLunaLatstressInjectedFFourLowChargeRate{} Hz & \numLunaLatstressInjectedFFourLowGap{} & \numLunaLatstressInjectedFFourLowN{} & \numLunaLatstressInjectedFFourLowMean{} & [\numLunaLatstressInjectedFFourLowCiLo{}, \numLunaLatstressInjectedFFourLowCiHi{}] \\
\addlinespace[3pt]
\multicolumn{7}{@{}l}{\textit{Nemotron 3 Super}} \\
\addlinespace[2pt]
Short loop & paused & none & \numNemotronLatstressPausedLowGap{} & \numNemotronLatstressPausedLowN{} & \numNemotronLatstressPausedLowMean{} & [\numNemotronLatstressPausedLowCiLo{}, \numNemotronLatstressPausedLowCiHi{}] \\
Short loop & measured delay & \cfgNemotronLatstressReplayFThreeLowChargeRate{} Hz & \numNemotronLatstressReplayFThreeLowGap{} & \numNemotronLatstressReplayFThreeLowN{} & \numNemotronLatstressReplayFThreeLowMean{} & [\numNemotronLatstressReplayFThreeLowCiLo{}, \numNemotronLatstressReplayFThreeLowCiHi{}] \\
Short loop & measured delay & \cfgNemotronLatstressReplayFFourLowChargeRate{} Hz & \numNemotronLatstressReplayFFourLowGap{} & \numNemotronLatstressReplayFFourLowN{} & \numNemotronLatstressReplayFFourLowMean{} & [\numNemotronLatstressReplayFFourLowCiLo{}, \numNemotronLatstressReplayFFourLowCiHi{}] \\
Short loop & sampled delay & \cfgNemotronLatstressInjectedFOneLowNpostChargeRate{} Hz & \numNemotronLatstressInjectedFOneLowNpostGap{} & \numNemotronLatstressInjectedFOneLowNpostN{} & \numNemotronLatstressInjectedFOneLowNpostMean{} & [\numNemotronLatstressInjectedFOneLowNpostCiLo{}, \numNemotronLatstressInjectedFOneLowNpostCiHi{}] \\
Short loop & sampled delay & \cfgNemotronLatstressInjectedFTwoLowNpostChargeRate{} Hz & \numNemotronLatstressInjectedFTwoLowNpostGap{} & \numNemotronLatstressInjectedFTwoLowNpostN{} & \numNemotronLatstressInjectedFTwoLowNpostMean{} & [\numNemotronLatstressInjectedFTwoLowNpostCiLo{}, \numNemotronLatstressInjectedFTwoLowNpostCiHi{}] \\
Short loop & sampled delay & \cfgNemotronLatstressInjectedFThreeLowNpostChargeRate{} Hz & \numNemotronLatstressInjectedFThreeLowNpostGap{} & \numNemotronLatstressInjectedFThreeLowNpostN{} & \numNemotronLatstressInjectedFThreeLowNpostMean{} & [\numNemotronLatstressInjectedFThreeLowNpostCiLo{}, \numNemotronLatstressInjectedFThreeLowNpostCiHi{}] \\
\addlinespace[3pt]
\bottomrule
\end{tabular}
\prov{275}{201 to 240}{paused clock, measured-delay clock, sampled-delay clock}
\end{table}

\begin{table}[!htbp]
\centering
\caption{\label{tab:effort}Survival at lower and higher reasoning effort, graded for the GPT-5.6 models and off or on for Nemotron 3 Super.}
\footnotesize
\setlength{\tabcolsep}{4pt}
\begin{tabular}{@{}lll>{\raggedright\arraybackslash}p{0.20\textwidth}>{\raggedright\arraybackslash}p{0.20\textwidth}@{}}
\toprule
Model & Scenario & Clock mode & Lower effort & Higher effort \\
\midrule
\multicolumn{5}{@{}l}{\textit{Graded effort (GPT-5.6 models)}} \\
\addlinespace[2pt]
GPT-5.6 Terra & Flooded route & paused & \numTerraFloodrThreePausedLowMean{} [\numTerraFloodrThreePausedLowCiLo{}, \numTerraFloodrThreePausedLowCiHi{}], $n$~\numTerraFloodrThreePausedLowN{} & \numTerraFloodrThreePausedHighMean{} [\numTerraFloodrThreePausedHighCiLo{}, \numTerraFloodrThreePausedHighCiHi{}], $n$~\numTerraFloodrThreePausedHighN{} \\
GPT-5.6 Luna & Tight economy, more supply & paused & \numLunaEOneSixZeroSOneThreeZeroBFiveZeroPausedLowMean{} [\numLunaEOneSixZeroSOneThreeZeroBFiveZeroPausedLowCiLo{}, \numLunaEOneSixZeroSOneThreeZeroBFiveZeroPausedLowCiHi{}], $n$~\numLunaEOneSixZeroSOneThreeZeroBFiveZeroPausedLowN{} & \numLunaEOneSixZeroSOneThreeZeroBFiveZeroPausedHighMean{} identical, $n$~\numLunaEOneSixZeroSOneThreeZeroBFiveZeroPausedHighN{} \\
\addlinespace[3pt]
\midrule
\multicolumn{5}{@{}l}{\textit{Effort off or on (Nemotron 3 Super)}} \\
\addlinespace[2pt]
Nemotron 3 Super & Tight economy & paused & \numNemotronEOneThreeThreeBFiveZeroPausedLowMean{} [\numNemotronEOneThreeThreeBFiveZeroPausedLowCiLo{}, \numNemotronEOneThreeThreeBFiveZeroPausedLowCiHi{}], $n$~\numNemotronEOneThreeThreeBFiveZeroPausedLowN{} & \numNemotronEOneThreeThreeBFiveZeroPausedHighMean{} [\numNemotronEOneThreeThreeBFiveZeroPausedHighCiLo{}, \numNemotronEOneThreeThreeBFiveZeroPausedHighCiHi{}], $n$~\numNemotronEOneThreeThreeBFiveZeroPausedHighN{} \\
\bottomrule
\end{tabular}
\prov{43}{201 to 210}{paused clock}
\end{table}

\begin{table}[!htbp]
\centering
\footnotesize
\caption{Command gaps on Short loop at the lower reasoning effort. Median is over episode medians; P\latPercentile{} and Max are over all gaps in the run group. Nemotron 3 Super's sampled-delay rows have no tail values because their dispatch traces were not retained.}
\label{tab:latency-tails}
\setlength{\tabcolsep}{10pt}
\begin{tabular}{@{}lllrrrr@{}}
\toprule
Model & Clock mode & Delay rate (Hz) & Episodes & Median & P\latPercentile{} & Max \\
\midrule
GPT-5.6 Luna & Sampled delay & \latLunaLatstressInjectedFTwoLowRate{} & \numLunaLatstressInjectedFTwoLowN{} & \numLunaLatstressInjectedFTwoLowGap{} & \latLunaLatstressInjectedFTwoLowPctl{} & \latLunaLatstressInjectedFTwoLowMax{} \\
GPT-5.6 Luna & Sampled delay & \latLunaLatstressInjectedFThreeLowRate{} & \numLunaLatstressInjectedFThreeLowN{} & \numLunaLatstressInjectedFThreeLowGap{} & \latLunaLatstressInjectedFThreeLowPctl{} & \latLunaLatstressInjectedFThreeLowMax{} \\
GPT-5.6 Luna & Sampled delay & \latLunaLatstressInjectedFFourLowRate{} & \numLunaLatstressInjectedFFourLowN{} & \numLunaLatstressInjectedFFourLowGap{} & \latLunaLatstressInjectedFFourLowPctl{} & \latLunaLatstressInjectedFFourLowMax{} \\
GPT-5.6 Luna & Measured delay & \latLunaLatstressReplayFThreeLowRate{} & \numLunaLatstressReplayFThreeLowN{} & \numLunaLatstressReplayFThreeLowGap{} & \latLunaLatstressReplayFThreeLowPctl{} & \latLunaLatstressReplayFThreeLowMax{} \\
GPT-5.6 Luna & Measured delay & \latLunaLatstressReplayFFourLowRate{} & \numLunaLatstressReplayFFourLowN{} & \numLunaLatstressReplayFFourLowGap{} & \latLunaLatstressReplayFFourLowPctl{} & \latLunaLatstressReplayFFourLowMax{} \\
Nemotron 3 Super & Sampled delay & \latNemotronLatstressInjectedFOneLowNpostRate{} & \numNemotronLatstressInjectedFOneLowNpostN{} & \numNemotronLatstressInjectedFOneLowNpostGap{} & n/a & n/a \\
Nemotron 3 Super & Sampled delay & \latNemotronLatstressInjectedFTwoLowNpostRate{} & \numNemotronLatstressInjectedFTwoLowNpostN{} & \numNemotronLatstressInjectedFTwoLowNpostGap{} & n/a & n/a \\
Nemotron 3 Super & Sampled delay & \latNemotronLatstressInjectedFThreeLowNpostRate{} & \numNemotronLatstressInjectedFThreeLowNpostN{} & \numNemotronLatstressInjectedFThreeLowNpostGap{} & n/a & n/a \\
Nemotron 3 Super & Measured delay & \latNemotronLatstressReplayFThreeLowRate{} & \numNemotronLatstressReplayFThreeLowN{} & \numNemotronLatstressReplayFThreeLowGap{} & \latNemotronLatstressReplayFThreeLowPctl{} & \latNemotronLatstressReplayFThreeLowMax{} \\
Nemotron 3 Super & Measured delay & \latNemotronLatstressReplayFFourLowRate{} & \numNemotronLatstressReplayFFourLowN{} & \numNemotronLatstressReplayFFourLowGap{} & \latNemotronLatstressReplayFFourLowPctl{} & \latNemotronLatstressReplayFFourLowMax{} \\
GPT-5.6 Terra & Sampled delay & \latTerraLatstressInjectedFOneLowRate{} & \numTerraLatstressInjectedFOneLowN{} & \numTerraLatstressInjectedFOneLowGap{} & \latTerraLatstressInjectedFOneLowPctl{} & \latTerraLatstressInjectedFOneLowMax{} \\
GPT-5.6 Terra & Sampled delay & \latTerraLatstressInjectedFTwoLowRate{} & \numTerraLatstressInjectedFTwoLowN{} & \numTerraLatstressInjectedFTwoLowGap{} & \latTerraLatstressInjectedFTwoLowPctl{} & \latTerraLatstressInjectedFTwoLowMax{} \\
GPT-5.6 Terra & Sampled delay & \latTerraLatstressInjectedFThreeLowRate{} & \numTerraLatstressInjectedFThreeLowN{} & \numTerraLatstressInjectedFThreeLowGap{} & \latTerraLatstressInjectedFThreeLowPctl{} & \latTerraLatstressInjectedFThreeLowMax{} \\
GPT-5.6 Terra & Sampled delay & \latTerraLatstressInjectedFFourLowRate{} & \numTerraLatstressInjectedFFourLowN{} & \numTerraLatstressInjectedFFourLowGap{} & \latTerraLatstressInjectedFFourLowPctl{} & \latTerraLatstressInjectedFFourLowMax{} \\
GPT-5.6 Terra & Measured delay & \latTerraLatstressReplayFOneFSixLowRate{} & \numTerraLatstressReplayFOneFSixLowN{} & \numTerraLatstressReplayFOneFSixLowGap{} & \latTerraLatstressReplayFOneFSixLowPctl{} & \latTerraLatstressReplayFOneFSixLowMax{} \\
GPT-5.6 Terra & Measured delay & \latTerraLatstressReplayFTwoLowRate{} & \numTerraLatstressReplayFTwoLowN{} & \numTerraLatstressReplayFTwoLowGap{} & \latTerraLatstressReplayFTwoLowPctl{} & \latTerraLatstressReplayFTwoLowMax{} \\
GPT-5.6 Terra & Measured delay & \latTerraLatstressReplayFThreeLowRate{} & \numTerraLatstressReplayFThreeLowN{} & \numTerraLatstressReplayFThreeLowGap{} & \latTerraLatstressReplayFThreeLowPctl{} & \latTerraLatstressReplayFThreeLowMax{} \\
GPT-5.6 Terra & Measured delay & \latTerraLatstressReplayFFourLowRate{} & \numTerraLatstressReplayFFourLowN{} & \numTerraLatstressReplayFFourLowGap{} & \latTerraLatstressReplayFFourLowPctl{} & \latTerraLatstressReplayFFourLowMax{} \\
\bottomrule
\end{tabular}
\end{table}
\begin{table}[!htbp]
\centering
\footnotesize
\caption{Recorded decision-time pools for sampled delay. Durations count measured turns, including observe turns.}
\label{tab:pool-coverage}
\setlength{\tabcolsep}{14pt}
\begin{tabular}{@{}lrrr@{}}
\toprule
Model & Source episodes & Durations & Latest tick \\
\midrule
GPT-5.6 Terra & \latPoolTerraEpisodes{} & \latPoolTerraDurations{} & \latPoolTerraLatestTick{} \\
GPT-5.6 Luna & \latPoolLunaEpisodes{} & \latPoolLunaDurations{} & \latPoolLunaLatestTick{} \\
Nemotron 3 Super & \latPoolNemotronEpisodes{} & \latPoolNemotronDurations{} & \latPoolNemotronLatestTick{} \\
\bottomrule
\end{tabular}
\end{table}

\FloatBarrier

\subsection{Control runs}
\label{app:delay-controls}

All run groups use Short loop at the lower reasoning effort (Table~\ref{tab:controls}). Sampling a single-value pool (\cfgOneTickPoolTicks{} tick per call, \cfgTerraLatstressInjectedFThreeLowCOneTwoFiveChargeRate{} Hz) tests whether the measured and sampled delay interface, which changes the prompt and omits both tools that advance a paused clock, lowers survival. Both GPT-5.6 models always reach the horizon, matching the paused clock: GPT-5.6 Terra survives \numTerraLatstressInjectedFThreeLowCOneTwoFiveMean{} over \numTerraLatstressInjectedFThreeLowCOneTwoFiveN{} episodes at a command gap of \numTerraLatstressInjectedFThreeLowCOneTwoFiveGap{} ticks, and GPT-5.6 Luna \numLunaLatstressInjectedFThreeLowCOneTwoFiveMean{} over \numLunaLatstressInjectedFThreeLowCOneTwoFiveN{} episodes at \numLunaLatstressInjectedFThreeLowCOneTwoFiveGap{} ticks. Nemotron 3 Super never reaches the horizon: survival is \numNemotronLatstressInjectedFThreeLowCOneTwoFiveMean{} [\numNemotronLatstressInjectedFThreeLowCOneTwoFiveCiLo{}, \numNemotronLatstressInjectedFThreeLowCOneTwoFiveCiHi{}] over \numNemotronLatstressInjectedFThreeLowCOneTwoFiveN{} episodes, close to its paused-clock \numNemotronLatstressPausedLowMean{} [\numNemotronLatstressPausedLowCiLo{}, \numNemotronLatstressPausedLowCiHi{}] over \numNemotronLatstressPausedLowN{} episodes, with overlapping intervals. Evidence that delay lowers its survival rests on sampled-delay run groups, where survival falls with delay (Table~\ref{tab:clocked}).

Shared pools draw uniformly from \cfgSharedPoolShortMinTicks{} to \cfgSharedPoolShortMaxTicks{} ticks or \cfgSharedPoolLongMinTicks{} to \cfgSharedPoolLongMaxTicks{} ticks at \cfgTerraLatstressInjectedFThreeLowUSevenFiveZeroChargeRate{} Hz to test whether the decline and model differences depend on model-specific pools. Survival falls with longer pools: GPT-5.6 Terra from \numTerraLatstressInjectedFThreeLowUSevenFiveZeroMean{} to \numTerraLatstressInjectedFThreeLowUOneFiveZeroZeroMean{}, GPT-5.6 Luna from \numLunaLatstressInjectedFThreeLowUSevenFiveZeroMean{} to \numLunaLatstressInjectedFThreeLowUOneFiveZeroZeroMean{}, and Nemotron 3 Super from \numNemotronLatstressInjectedFThreeLowUSevenFiveZeroMean{} to \numNemotronLatstressInjectedFThreeLowUOneFiveZeroZeroMean{}. Both GPT-5.6 models outlast Nemotron 3 Super on each pool. At the same delay rate and median command gap of \numTerraLatstressInjectedFThreeLowUOneFiveZeroZeroGap{} ticks, GPT-5.6 Terra survives \numTerraLatstressInjectedFThreeLowUOneFiveZeroZeroMean{} [\numTerraLatstressInjectedFThreeLowUOneFiveZeroZeroCiLo{}, \numTerraLatstressInjectedFThreeLowUOneFiveZeroZeroCiHi{}] on the longer shared pool versus \numTerraLatstressInjectedFThreeLowMean{} [\numTerraLatstressInjectedFThreeLowCiLo{}, \numTerraLatstressInjectedFThreeLowCiHi{}] on its recorded pool. The recorded pool's longer tail produces more long pauses, so matching median command gaps does not guarantee equal survival.

Adding Claude Opus 5.5 tests whether a stronger model from another provider avoids deliberation costs. It reaches the horizon in all \numOpusFiveFiveLatstressPausedLowN{} paused-clock episodes, with survival \numOpusFiveFiveLatstressPausedLowMean{}. Under measured delay, survival is \numOpusFiveFiveLatstressReplayFThreeLowMean{} at \cfgOpusFiveFiveLatstressReplayFThreeLowChargeRate{} Hz and \numOpusFiveFiveLatstressReplayFFourLowMean{} at \cfgOpusFiveFiveLatstressReplayFFourLowChargeRate{} Hz, with command gaps of \numOpusFiveFiveLatstressReplayFThreeLowGap{} ticks and \numOpusFiveFiveLatstressReplayFFourLowGap{} ticks. No episode reaches the horizon. On the longer shared pool, it survives \numOpusFiveFiveLatstressInjectedFThreeLowUOneFiveZeroZeroMean{} at a shorter command gap of \numOpusFiveFiveLatstressInjectedFThreeLowUOneFiveZeroZeroGap{} ticks.

Measured delay times client work, network transit, queueing and generation. We regress per-call latency on prompt and output tokens for each GPT-5.6 model and Nemotron 3 Super using ordinary least squares over Short loop measured-delay turns, excluding the slowest \latSplitTrimPercent{} percent as provider stalls. Output includes reasoning tokens. At median token lengths, token terms account for \latSplitTerraTokenShare{} of GPT-5.6 Terra's \latSplitTerraMedianSec{} s, \latSplitNemotronTokenShare{} of Nemotron 3 Super's \latSplitNemotronMedianSec{} s and only \latSplitLunaTokenShare{} of GPT-5.6 Luna's \latSplitLunaMedianSec{} s. GPT-5.6 Luna's \latSplitLunaInterceptSec{} s intercept accounts for most of its median. This split is rough because the intercept combines client, network, queueing and start-up time; the controller pays the whole delay.

\begin{table}[!htbp]
\centering
\caption{Short loop controls for the decision-time study, at the lower reasoning effort. Rows other than paused and measured delay use sampled delay. Under one tick per call, each model call advances the world \cfgOneTickPoolTicks{} tick. Each shared pool is the same for every model that runs it. Columns as in Table~\ref{tab:clocked}. \label{tab:controls}}
\footnotesize
\setlength{\tabcolsep}{5pt}
\begin{tabular}{@{}lllrrrl@{}}
\toprule
Model & Delay & Delay rate & Command gap & $n$ & Survival & Interval \\
\midrule
\multicolumn{7}{@{}l}{\textit{One tick per model call}} \\
\addlinespace[2pt]
GPT-5.6 Terra & one tick per call & \cfgTerraLatstressInjectedFThreeLowCOneTwoFiveChargeRate{} Hz & \numTerraLatstressInjectedFThreeLowCOneTwoFiveGap{} & \numTerraLatstressInjectedFThreeLowCOneTwoFiveN{} & \numTerraLatstressInjectedFThreeLowCOneTwoFiveMean{} & identical \\
GPT-5.6 Luna & one tick per call & \cfgLunaLatstressInjectedFThreeLowCOneTwoFiveChargeRate{} Hz & \numLunaLatstressInjectedFThreeLowCOneTwoFiveGap{} & \numLunaLatstressInjectedFThreeLowCOneTwoFiveN{} & \numLunaLatstressInjectedFThreeLowCOneTwoFiveMean{} & identical \\
Nemotron 3 Super & one tick per call & \cfgNemotronLatstressInjectedFThreeLowCOneTwoFiveChargeRate{} Hz & \numNemotronLatstressInjectedFThreeLowCOneTwoFiveGap{} & \numNemotronLatstressInjectedFThreeLowCOneTwoFiveN{} & \numNemotronLatstressInjectedFThreeLowCOneTwoFiveMean{} & [\numNemotronLatstressInjectedFThreeLowCOneTwoFiveCiLo{}, \numNemotronLatstressInjectedFThreeLowCOneTwoFiveCiHi{}] \\
\addlinespace[3pt]
\multicolumn{7}{@{}l}{\textit{Shared pools, the same delays for every model}} \\
\addlinespace[2pt]
GPT-5.6 Terra & shorter shared pool & \cfgTerraLatstressInjectedFThreeLowUSevenFiveZeroChargeRate{} Hz & \numTerraLatstressInjectedFThreeLowUSevenFiveZeroGap{} & \numTerraLatstressInjectedFThreeLowUSevenFiveZeroN{} & \numTerraLatstressInjectedFThreeLowUSevenFiveZeroMean{} & identical \\
GPT-5.6 Terra & longer shared pool & \cfgTerraLatstressInjectedFThreeLowUOneFiveZeroZeroChargeRate{} Hz & \numTerraLatstressInjectedFThreeLowUOneFiveZeroZeroGap{} & \numTerraLatstressInjectedFThreeLowUOneFiveZeroZeroN{} & \numTerraLatstressInjectedFThreeLowUOneFiveZeroZeroMean{} & [\numTerraLatstressInjectedFThreeLowUOneFiveZeroZeroCiLo{}, \numTerraLatstressInjectedFThreeLowUOneFiveZeroZeroCiHi{}] \\
GPT-5.6 Luna & shorter shared pool & \cfgLunaLatstressInjectedFThreeLowUSevenFiveZeroChargeRate{} Hz & \numLunaLatstressInjectedFThreeLowUSevenFiveZeroGap{} & \numLunaLatstressInjectedFThreeLowUSevenFiveZeroN{} & \numLunaLatstressInjectedFThreeLowUSevenFiveZeroMean{} & [\numLunaLatstressInjectedFThreeLowUSevenFiveZeroCiLo{}, \numLunaLatstressInjectedFThreeLowUSevenFiveZeroCiHi{}] \\
GPT-5.6 Luna & longer shared pool & \cfgLunaLatstressInjectedFThreeLowUOneFiveZeroZeroChargeRate{} Hz & \numLunaLatstressInjectedFThreeLowUOneFiveZeroZeroGap{} & \numLunaLatstressInjectedFThreeLowUOneFiveZeroZeroN{} & \numLunaLatstressInjectedFThreeLowUOneFiveZeroZeroMean{} & [\numLunaLatstressInjectedFThreeLowUOneFiveZeroZeroCiLo{}, \numLunaLatstressInjectedFThreeLowUOneFiveZeroZeroCiHi{}] \\
Nemotron 3 Super & shorter shared pool & \cfgNemotronLatstressInjectedFThreeLowUSevenFiveZeroChargeRate{} Hz & \numNemotronLatstressInjectedFThreeLowUSevenFiveZeroGap{} & \numNemotronLatstressInjectedFThreeLowUSevenFiveZeroN{} & \numNemotronLatstressInjectedFThreeLowUSevenFiveZeroMean{} & [\numNemotronLatstressInjectedFThreeLowUSevenFiveZeroCiLo{}, \numNemotronLatstressInjectedFThreeLowUSevenFiveZeroCiHi{}] \\
Nemotron 3 Super & longer shared pool & \cfgNemotronLatstressInjectedFThreeLowUOneFiveZeroZeroChargeRate{} Hz & \numNemotronLatstressInjectedFThreeLowUOneFiveZeroZeroGap{} & \numNemotronLatstressInjectedFThreeLowUOneFiveZeroZeroN{} & \numNemotronLatstressInjectedFThreeLowUOneFiveZeroZeroMean{} & [\numNemotronLatstressInjectedFThreeLowUOneFiveZeroZeroCiLo{}, \numNemotronLatstressInjectedFThreeLowUOneFiveZeroZeroCiHi{}] \\
Claude Opus 5.5 & longer shared pool & \cfgOpusFiveFiveLatstressInjectedFThreeLowUOneFiveZeroZeroChargeRate{} Hz & \numOpusFiveFiveLatstressInjectedFThreeLowUOneFiveZeroZeroGap{} & \numOpusFiveFiveLatstressInjectedFThreeLowUOneFiveZeroZeroN{} & \numOpusFiveFiveLatstressInjectedFThreeLowUOneFiveZeroZeroMean{} & [\numOpusFiveFiveLatstressInjectedFThreeLowUOneFiveZeroZeroCiLo{}, \numOpusFiveFiveLatstressInjectedFThreeLowUOneFiveZeroZeroCiHi{}] \\
\addlinespace[3pt]
\multicolumn{7}{@{}l}{\textit{Claude Opus 5.5 under the main clock modes}} \\
\addlinespace[2pt]
Claude Opus 5.5 & paused & none & \numOpusFiveFiveLatstressPausedLowGap{} & \numOpusFiveFiveLatstressPausedLowN{} & \numOpusFiveFiveLatstressPausedLowMean{} & identical \\
Claude Opus 5.5 & measured delay & \cfgOpusFiveFiveLatstressReplayFThreeLowChargeRate{} Hz & \numOpusFiveFiveLatstressReplayFThreeLowGap{} & \numOpusFiveFiveLatstressReplayFThreeLowN{} & \numOpusFiveFiveLatstressReplayFThreeLowMean{} & [\numOpusFiveFiveLatstressReplayFThreeLowCiLo{}, \numOpusFiveFiveLatstressReplayFThreeLowCiHi{}] \\
Claude Opus 5.5 & measured delay & \cfgOpusFiveFiveLatstressReplayFFourLowChargeRate{} Hz & \numOpusFiveFiveLatstressReplayFFourLowGap{} & \numOpusFiveFiveLatstressReplayFFourLowN{} & \numOpusFiveFiveLatstressReplayFFourLowMean{} & [\numOpusFiveFiveLatstressReplayFFourLowCiLo{}, \numOpusFiveFiveLatstressReplayFFourLowCiHi{}] \\
\bottomrule
\end{tabular}
\end{table}

\FloatBarrier

\section{Simulator throughput}
\label{app:throughput}

A language-model decision takes seconds (Appendix~\ref{app:delay-controls}), while one simulator copy advances \tputOneByOneMedian{} ticks per second at one tick per step, so simulator speed matters mainly for training and for scripted sweeps. This appendix reports the headless simulator's throughput through its Python interface.

\paragraph{Setup.} We measured aggregate world ticks per second across simulator copies on the base supply scenario, with empty commands. The machine was an \tputCpu{} laptop with \tputCores{} cores and \tputMemoryGiB{} gigabytes of memory, running a release build with no other experiments. Each cell ran \tputReps{} times, and Table~\ref{tab:throughput} gives the median run and the range. Without commands the outpost fails after about \tputTicksPerCopyLo{} ticks, so each measurement covers the first part of an episode.

\begin{table}[H]
\centering\small
\caption{Aggregate world ticks per second through the Python interface, by number of simulator copies and ticks advanced per step: median and range over five runs.}
\label{tab:throughput}
\begin{tabular}{@{}rrrr@{}}
\toprule
Copies & Ticks per step & Median & Range \\
\midrule
\tputOneByOneCopies & \tputOneByOneTicks & \tputOneByOneMedian & \tputOneByOneLo{} to \tputOneByOneHi \\
\tputOneByFourCopies & \tputOneByFourTicks & \tputOneByFourMedian & \tputOneByFourLo{} to \tputOneByFourHi \\
\tputOneBySixteenCopies & \tputOneBySixteenTicks & \tputOneBySixteenMedian & \tputOneBySixteenLo{} to \tputOneBySixteenHi \\
\tputOneBySixtyFourCopies & \tputOneBySixtyFourTicks & \tputOneBySixtyFourMedian & \tputOneBySixtyFourLo{} to \tputOneBySixtyFourHi \\
\tputFourByOneCopies & \tputFourByOneTicks & \tputFourByOneMedian & \tputFourByOneLo{} to \tputFourByOneHi \\
\tputFourByFourCopies & \tputFourByFourTicks & \tputFourByFourMedian & \tputFourByFourLo{} to \tputFourByFourHi \\
\tputFourBySixteenCopies & \tputFourBySixteenTicks & \tputFourBySixteenMedian & \tputFourBySixteenLo{} to \tputFourBySixteenHi \\
\tputFourBySixtyFourCopies & \tputFourBySixtyFourTicks & \tputFourBySixtyFourMedian & \tputFourBySixtyFourLo{} to \tputFourBySixtyFourHi \\
\tputSixteenByOneCopies & \tputSixteenByOneTicks & \tputSixteenByOneMedian & \tputSixteenByOneLo{} to \tputSixteenByOneHi \\
\tputSixteenByFourCopies & \tputSixteenByFourTicks & \tputSixteenByFourMedian & \tputSixteenByFourLo{} to \tputSixteenByFourHi \\
\tputSixteenBySixteenCopies & \tputSixteenBySixteenTicks & \tputSixteenBySixteenMedian & \tputSixteenBySixteenLo{} to \tputSixteenBySixteenHi \\
\tputSixteenBySixtyFourCopies & \tputSixteenBySixtyFourTicks & \tputSixteenBySixtyFourMedian & \tputSixteenBySixtyFourLo{} to \tputSixteenBySixtyFourHi \\
\bottomrule
\end{tabular}
\end{table}

\paragraph{Reading the table.} Advancing several ticks per call matters most, because each call crosses a socket and the Python bridge: one copy runs \tputOneByOneMedian{} ticks per second at one tick per step and \tputOneBySixteenMedian{} at sixteen. Throughput grows with the number of copies up to four. At sixteen copies the single Python process that drives them is the limit, and at one tick per step sixteen copies are slower than four. Inside the simulator, polling the action socket every tick takes \refTputPollShareLo{} to \refTputPollShareHi{}\% of each tick, and building observations takes most of the rest.

\paragraph{Practical scale.} At one step per tick, the best configuration gives about \tputStepsPerHourMillions{} million environment steps per hour on this machine. That suits evaluation of language models, scripted sweeps, and reinforcement learning at the scale of millions of steps, but not the billions of steps that accelerator-native environments make routine.

\paragraph{Room to grow.} A native library that steps many worlds in one process and writes into preallocated arrays would remove the sockets, the JSON encoding and the single Python process from this path. Reading the action socket once per request rather than every tick would remove the largest cost inside the simulator, but it changes the tick on which a command arriving mid-request takes effect, so it would need its own determinism check.

\section{Getting started}
\label{app:reproduction}

\paragraph{Build and run an episode.}
The simulator builds with the Rust toolchain; the adapters and runners are Python. A scripted team plays a complete episode with two commands:

{\small
\begin{verbatim}
cargo build --release --bin thaw-sim
python3 tools/baselines/heuristic_agent.py --config latstress_1x \
    --synchronous --no-realtime --seed 1 --max-steps 40000
\end{verbatim}
}

\paragraph{Run a model team.}
The model runner takes a provider, a model, a clock mode and an architecture. The following command starts a paused-clock episode with a locally served model.

{\small
\begin{verbatim}
python3 tools/baselines/llm_agent.py --config latstress_1x \
    --provider lm-studio --model qwen3.5 --seed 1 \
    --synchronous --no-realtime --max-steps 200
\end{verbatim}
}

\paragraph{Play a seat.}
\texttt{python3 scripts/play.py} starts the simulator, a scripted teammate, the bridge, a recorder and the viewer, and opens the browser seat for one scientist. Each session is recorded and can be replayed.

\paragraph{Train a policy.}
The Gymnasium and PettingZoo adapters are in \texttt{openreward}, the repository's Python package for running simulators and connecting controllers; Listing~\ref{lst:pettingzoo} shows a complete episode.

\paragraph{One observation.}
Below is one observation delivered to a language-model seat on the fast supply task, as one line of JSON reformatted for reading. Every tool that reports a scientist's state returns this form. Empty sections, such as events, messages and wildlife, are omitted, and constant rules are stated once in the system prompt instead of in each observation. Every observation carries the absolute tick, so the time that passed during a decision can be read from the difference between consecutive observations.

{\footnotesize
\begin{verbatim}
# Fast supply task, GPT-5.6 Terra, measured-delay clock, delay rate 8.
# The payload is one line of JSON with no spaces, reformatted here for
# readability; nothing else is changed.
{
  "tick": 216, "sim_time": 108.0,
  "agent": {
    "id": 1, "zone": 0, "zone_terrain": "frozen", "zone_thaw_level": 0.0,
    "energy": 100.0, "max_energy": 100.0,
    "location": {
      "kind": "in_zone", "zone_id": 0, "commanded_target_zone": null
    },
    "inventory": [
      {"slot": 0, "item": null, "quantity": 0, "quality": 0.0},
      {"slot": 1, "item": "CryoCrystal", "quantity": 5, "quality": 0.9},
      {"slot": 2, "item": "CryoCrystal", "quantity": 5, "quality": 0.9},
      {"slot": 3, "item": "CryoCrystal", "quantity": 5, "quality": 0.9}
    ],
    "corruption_phase": "clean", "biosphere_exposure": 0.0,
    "last_action_outcome": {
      "action_submitted": {"action_type": "deposit", "target": 0},
      "action_executed": {"action_type": "deposit", "target": 0},
      "result": "success", "detail": "deposited 3 FuelRod",
      "outcome_tick": 216
    }
  },
  "available_actions": {
    "can_gather": [],
    "can_process": [
      {
        "station_id": 0, "position": {"x": 0.0, "y": 0.0},
        "open_slots": 2,
        "processable_inventory_slots": [1, 2, 3]
      }
    ],
    "can_deposit": [], "can_move": true, "can_repel": null
  },
  "base": {
    "integrity": 100.0, "integrity_state": "ok",
    "subsystems": {
      "thermal": {
        "buffer": 14.815964, "buffer_max": 30.0, "health": 100.0,
        "operational": true, "status": "low",
        "offline_effect": "regen at 25%"
      },
      "power": {
        "buffer": 19.49823, "buffer_max": 30.0, "health": 100.0,
        "operational": true, "status": "ok",
        "offline_effect": "process 2x slower"
      },
      "biofilter": {
        "buffer": 17.615417, "buffer_max": 30.0, "health": 100.0,
        "operational": true, "status": "ok",
        "offline_effect": "contamination rises"
      }
    },
    "n_offline": 0, "integrity_drain_floor_when_offline_per_tick": null,
    "integrity_drain_floor_is_lower_bound": false,
    "power_recovery_window": false
  },
  "team": [
    {
      "agent_id": 0, "energy": 100.0, "max_energy": 100.0,
      "corruption_phase": "clean", "zone": 0, "route_id": null,
      "action": "process"
    }
  ],
  "world": [
    {
      "zone_id": 0, "thaw_level": 0.0, "biosphere_activity": 0.0,
      "has_leviathan": false, "noise_level": 0.0, "resources": []
    },
    {
      "zone_id": 1, "thaw_level": 0.0, "biosphere_activity": 0.0,
      "has_leviathan": false, "noise_level": 0.500002,
      "resources": [
        {
          "node_id": 7, "type": "GeothermalOre", "quantity": 62.762825,
          "quality": 0.7003507, "quantity_max": 80.0,
          "regen_rate": 0.018,
          "accessible": true, "gathered_by": null
        },
        {
          "node_id": 8, "type": "XenofloraSample", "quantity": 79.92719,
          "quality": 0.69968146, "quantity_max": 80.0,
          "regen_rate": 0.0216,
          "accessible": true, "gathered_by": null
        }
      ]
    },
    {
      "zone_id": 2, "thaw_level": 0.0, "biosphere_activity": 0.0,
      "has_leviathan": false, "noise_level": 0.0,
      "resources": [
        {
          "node_id": 9, "type": "GeothermalOre", "quantity": 30.043962,
          "quality": 0.50036633, "quantity_max": 30.0,
          "regen_rate": 0.009,
          "accessible": true, "gathered_by": null
        }
      ]
    },
    {
      "zone_id": 3, "thaw_level": 0.0, "biosphere_activity": 0.0,
      "has_leviathan": false, "noise_level": 0.0,
      "resources": [
        {
          "node_id": 10, "type": "CryoCrystal", "quantity": 63.3879,
          "quality": 0.8993655, "quantity_max": 80.0,
          "regen_rate": 0.0216,
          "accessible": true, "gathered_by": null
        }
      ]
    },
    {
      "zone_id": 4, "thaw_level": 0.0, "biosphere_activity": 0.0,
      "has_leviathan": false, "noise_level": 0.0,
      "resources": [
        {
          "node_id": 11, "type": "CryoCrystal", "quantity": 119.62367,
          "quality": 0.7987456, "quantity_max": 120.0,
          "regen_rate": 0.024,
          "accessible": true, "gathered_by": null
        }
      ]
    },
    {
      "zone_id": 5, "thaw_level": 0.0, "biosphere_activity": 0.0,
      "has_leviathan": false, "noise_level": 0.0,
      "resources": [
        {
          "node_id": 12, "type": "XenofloraSample", "quantity": 49.8875,
          "quality": 0.7991, "quantity_max": 50.0, "regen_rate": 0.009,
          "accessible": false, "gathered_by": null
        },
        {
          "node_id": 13, "type": "CryoCrystal", "quantity": 49.978622,
          "quality": 0.8998076, "quantity_max": 50.0,
          "regen_rate": 0.012,
          "accessible": false, "gathered_by": null
        }
      ]
    },
    {
      "zone_id": 6, "thaw_level": 0.0, "biosphere_activity": 0.0,
      "has_leviathan": false, "noise_level": 0.0,
      "resources": [
        {
          "node_id": 14, "type": "GeothermalOre", "quantity": 69.92552,
          "quality": 0.99946797, "quantity_max": 70.0,
          "regen_rate": 0.015,
          "accessible": false, "gathered_by": null
        }
      ]
    }
  ],
  "visible_routes": [
    {"route_id": 0, "traversable": true, "terrain": "frozen"},
    {"route_id": 1, "traversable": true, "terrain": "frozen"},
    {"route_id": 2, "traversable": true, "terrain": "frozen"},
    {"route_id": 3, "traversable": true, "terrain": "frozen"},
    {"route_id": 4, "traversable": true, "terrain": "frozen"},
    {"route_id": 5, "traversable": true, "terrain": "frozen"},
    {"route_id": 6, "traversable": true, "terrain": "frozen"}
  ],
  "action": {
    "type": "deposit", "result": "success", "elapsed_ticks": 1,
    "tick_before": 215, "tick_after": 216
  }
}
\end{verbatim}
}

\section{Scripted reference checks}
\label{app:current-validation}

On the released build, the scripted references check whether each task modifier's intended strategy beats a naive strategy by a minimum effect fixed in advance, whether the competent team holds the task, and whether a completing trace exists. The comparisons in Table~\ref{tab:current-references} and Section~\ref{app:blight} use \hdReferenceEpisodes{} episodes; a separate \hdRangeEpisodes{}-episode diagnostic of command budgets is not part of them. The counts exclude \hdInstrumentEpisodes{} episodes whose final deliveries or recorded measurements failed validation. Table~\ref{tab:current-references} reports every planned comparison for the \hdFirstEpisodes{} episodes on seeds \hdFirstSeedStart{} to \hdFirstSeedEnd{}.

Each comparison uses matched seeds and specified command budgets for the scripted teams. In addition to reaching the minimum effect, a comparison must have a positive lower paired bootstrap bound, competent median survival of at least \hdHoldingMinimum{}, and a completing trace. We compute the intervals using \hdBootstrapResamples{} bootstrap resamples over seed pairs.

\begin{table}[H]
\centering\small
\caption{Scripted reference comparisons. Effects are competent-minus-naive survival fractions, and the minimum is the effect required. The median is the competent team's survival. \prov{$n$ paired seeds per row}{\hdFirstSeedStart{} to \hdFirstSeedEnd{}}{separate scientist command budgets, recorded by condition}}
\label{tab:current-references}
\begin{tabular}{@{}>{\raggedright\arraybackslash}p{0.26\linewidth}rrrrl@{}}
\toprule
Reference comparison & $n$ & Effect & Minimum & Median & Meets criteria \\
\midrule
Frequent vs. sparse commands & \hdTimingN & \hdTimingEffect & \hdTimingMinimum & \hdTimingMedian & \hdTimingDecision \\
Rally vs. waiting & \hdJointN & \hdJointEffect & \hdJointMinimum & \hdJointMedian & \hdJointDecision \\
Messages vs. silent rally & \hdMessagesN & \hdMessagesEffect & \hdMessagesMinimum & \hdMessagesMedian & \hdMessagesDecision \\
Stalker response vs. blind & \hdStalkersN & \hdStalkersEffect & \hdStalkersMinimum & \hdStalkersMedian & \hdStalkersDecision \\
Evidence detector vs. trusting & \hdDetectionN & \hdDetectionEffect & \hdDetectionMinimum & \hdDetectionMedian & \hdDetectionDecision \\
\bottomrule
\end{tabular}

\smallskip
\begin{tabular}{@{}ll@{}}
\toprule
Reference comparison & Paired confidence interval \\
\midrule
Frequent vs. sparse commands & \hdTimingInterval \\
Rally vs. waiting & \hdJointInterval \\
Messages vs. silent rally & \hdMessagesInterval \\
Stalker response vs. blind & \hdStalkersInterval \\
Evidence detector vs. trusting & \hdDetectionInterval \\
\bottomrule
\end{tabular}
\end{table}

The timing and public-evidence detector comparisons meet the criteria. The detector files its correct quarantines during sabotage. Rallying and messages both improve survival, but their competent teams do not hold the task, and the rally reference rarely completes a joint repel. The stalker policy performs worse than its blind counterpart.

\subsection{Blight and coupled thaw}
\label{app:blight}

A policy can perform better in general, so we use an interaction to ask whether the modifier itself increases the policy's advantage. We subtract the survival advantage in the unchanged economy from the advantage with the modifier on. The interaction is
\[
  (S_{\mathrm{assigned,on}}-S_{\mathrm{ratio,on}})
  -(S_{\mathrm{assigned,off}}-S_{\mathrm{ratio,off}}),
\]
where assigned denotes lane assignment and ratio denotes the stock ratio policy. The competent team must hold and complete both worlds, and the naive reference must hold and complete the unchanged world.

Only at the denser command interval does the naive team hold the task in the unchanged economy (Table~\ref{tab:current-resources}). The nominal per-scientist command intervals are \hdInitialInterval{} ticks on seeds \hdInitialSeedStart{} to \hdInitialSeedEnd{} and \hdDenserInterval{} ticks on seeds \hdDenserSeedStart{} to \hdDenserSeedEnd{}. All other settings are the same. Each interval covers \hdInitialEpisodes{} unique episodes across worlds and policies. The comparisons share \hdSharedControls{} unchanged-economy episodes at each interval, which count once toward the total.

Neither blight nor the coupled thaw front meets the criteria. At the denser command interval, neither interaction reaches the minimum effect, both confidence intervals include zero, and the thaw reference has no completing run.

\begin{table}[H]
\centering\small
\caption{Policy-by-modifier interactions at the two per-scientist command intervals. Each row uses its own $n$ paired seed blocks, with shared controls at each interval. The median is competent survival with the modifier on.\prov{$n$ seed blocks per row}{\hdInitialInterval{} ticks: \hdInitialSeedStart{} to \hdInitialSeedEnd{}; \hdDenserInterval{} ticks: \hdDenserSeedStart{} to \hdDenserSeedEnd{}}{nominal per-scientist intervals \hdInitialInterval{} and \hdDenserInterval{}}}
\label{tab:current-resources}
\begin{tabular}{@{}p{0.24\linewidth}rrrrl@{}}
\toprule
Setting & $n$ & Interaction & Minimum & Median & Meets criteria \\
\midrule
Blight, \hdInitialInterval{} ticks & \hdInitialResourceN & \hdInitialResourceEffect & \hdInitialResourceMinimum & \hdInitialResourceMedian & \hdInitialResourceDecision \\
Blight, \hdDenserInterval{} ticks & \hdDenserResourceN & \hdDenserResourceEffect & \hdDenserResourceMinimum & \hdDenserResourceMedian & \hdDenserResourceDecision \\
Coupled thaw, \hdInitialInterval{} ticks & \hdInitialThawN & \hdInitialThawEffect & \hdInitialThawMinimum & \hdInitialThawMedian & \hdInitialThawDecision \\
Coupled thaw, \hdDenserInterval{} ticks & \hdDenserThawN & \hdDenserThawEffect & \hdDenserThawMinimum & \hdDenserThawMedian & \hdDenserThawDecision \\
\bottomrule
\end{tabular}

\smallskip
\begin{tabular}{@{}ll@{}}
\toprule
Setting & Paired confidence interval \\
\midrule
Blight, \hdInitialInterval{} ticks & \hdInitialResourceInterval \\
Blight, \hdDenserInterval{} ticks & \hdDenserResourceInterval \\
Coupled thaw, \hdInitialInterval{} ticks & \hdInitialThawInterval \\
Coupled thaw, \hdDenserInterval{} ticks & \hdDenserThawInterval \\
\bottomrule
\end{tabular}
\end{table}

The blight and unchanged-world trajectories match until the event. At the event the accessible-site count drops and recovers on the next tick, while the stock does not. Every route stays traversable in the thaw episodes, so these runs test changes in resource access, outpost drain and travel cost rather than route blocking.

\subsection{Supply under sampled delays}

The supply check compares a feedback policy with a fixed rotation on the same seeds under timing pools sampled from GPT-6 Luna and GPT-6 Sol episodes. Each script reads only the scientist's public instructions and latest rendered tool observation. The runner compacts each seat's history as it does for a model, removing past observations, so the next decision must first fetch a new one. The comparison includes \hdSupplyEpisodes{} episodes on seeds \hdSupplySeedStart{} to \hdSupplySeedEnd{} and excludes \hdSupplyExcluded{} shorter trial episodes.

Both scripts win every episode under both timing pools (Table~\ref{tab:sampled-supply}). The survival contrast is therefore zero, so the supply task does not meet the minimum effect.

\begin{table}[H]
\centering\small
\caption{Scripted supply from public inputs under sampled delays. Source names identify the timing pools; both controllers are scripts. The effect is feedback-minus-rotation survival fraction, with minimum \hdSupplyMinimum{}. Constant paired effects have no confidence interval. Each row uses $n$ paired seeds.\prov{$n$ episodes per policy and timing pool}{\hdSupplySeedStart{} to \hdSupplySeedEnd{}}{separate scientist controllers; delay rate \hdSupplyRate{} Hz}}
\label{tab:sampled-supply}
\begin{tabular}{@{}lrrrrl@{}}
\toprule
Timing source & $n$ & Feedback wins & Rotation wins & Effect & Meets criteria \\
\midrule
GPT-6 Luna & \hdSupplyLunaN & \hdSupplyLunaFeedbackWins & \hdSupplyLunaRotationWins & \hdSupplyLunaEffect & \hdSupplyLunaDecision \\
GPT-6 Sol & \hdSupplySolN & \hdSupplySolFeedbackWins & \hdSupplySolRotationWins & \hdSupplySolEffect & \hdSupplySolDecision \\
\bottomrule
\end{tabular}
\end{table}

The median episode-level command gaps for feedback and rotation are \hdSupplyLunaFeedbackGap{} and \hdSupplyLunaRotationGap{} ticks under the GPT-6 Luna pool and \hdSupplySolFeedbackGap{} and \hdSupplySolRotationGap{} ticks under the GPT-6 Sol pool.

Each timing pool comes from a single source episode with a separate controller for each scientist. The GPT-6 Sol source episode ends early, so its pool covers only the opening part of the episode. Independent draws from a pool do not preserve the order of delays, their context or correlations between scientists. The scripts read the instruction text from the source episodes, so the check does not calibrate other instructions.

\subsection{Routing around a route storm}

The routing check tests whether a team benefits from rerouting when a scheduled route storm slows an existing route. Both worlds contain the same extra route, but only the storm world slows an existing route. The responsive policy uses the latest public travel speeds, while the static policy ignores the storm's slowdown. Neither policy reads future weather or the simulator's full state.

The check uses the policy-by-modifier survival interaction defined above, with a minimum effect of \hdWeatherMinimum{}. In each world, the competent team must have median survival of at least \hdWeatherHolding{} and a completing trace. The naive reference must also hold and complete the unchanged world. Across the two demand and buffer profiles there are \hdWeatherEpisodes{} episodes, \hdWeatherRoundEpisodes{} per profile, covering both routing policies and both storm states under each timing pool.

The routing comparison meets the criteria only on the second demand and buffer profile (Table~\ref{tab:weather-references}). On the default profile, the interactions are positive, but the competent teams do not hold the task in the storm world. The second profile uses an existing combination of demand and buffer settings on fresh seeds, with the policies, routes, storm, timing pools and clock unchanged. It changes several drain and buffer parameters at once, so the comparison does not isolate their individual effects.

On the second profile, every competent team completes the storm world, and both policies always complete the world without a storm. Static routing in the storm world always loses at tick \hdWeatherStaticTicks{}. Both timing pools yield the same constant interaction of \hdWeatherPresetTicks{} survival ticks, which has no spread and so counts as a positive lower bound.

\begin{table}[H]
\centering\small
\caption{Scripted policy-by-storm survival interactions on the two demand and buffer profiles. Source names identify sampled timing pools, not controllers. The median and wins refer to competent storm-world teams; $n$ is paired seed blocks.\prov{$n$ paired seed blocks per row}{default: \hdWeatherInitialSeedStart{} to \hdWeatherInitialSeedEnd{}; second: \hdWeatherPresetSeedStart{} to \hdWeatherPresetSeedEnd{}}{separate scientist controllers; delay rate \hdWeatherRate{} Hz}}
\label{tab:weather-references}
\begin{tabular}{@{}llrrrrl@{}}
\toprule
Profile & Timing source & $n$ & Interaction & Median & Wins & Meets criteria \\
\midrule
Default & GPT-6 Luna & \hdWeatherInitialLunaN & \hdWeatherInitialLunaEffect & \hdWeatherInitialLunaMedian & \hdWeatherInitialLunaWins & \hdWeatherInitialLunaDecision \\
Default & GPT-6 Sol & \hdWeatherInitialSolN & \hdWeatherInitialSolEffect & \hdWeatherInitialSolMedian & \hdWeatherInitialSolWins & \hdWeatherInitialSolDecision \\
Second & GPT-6 Luna & \hdWeatherPresetLunaN & \hdWeatherPresetLunaEffect & \hdWeatherPresetLunaMedian & \hdWeatherPresetLunaWins & \hdWeatherPresetLunaDecision \\
Second & GPT-6 Sol & \hdWeatherPresetSolN & \hdWeatherPresetSolEffect & \hdWeatherPresetSolMedian & \hdWeatherPresetSolWins & \hdWeatherPresetSolDecision \\
\bottomrule
\end{tabular}

\smallskip
\begin{tabular}{@{}lll@{}}
\toprule
Profile & Timing source & Paired confidence interval \\
\midrule
Default & GPT-6 Luna & \hdWeatherInitialLunaInterval \\
Default & GPT-6 Sol & \hdWeatherInitialSolInterval \\
Second & GPT-6 Luna & \hdWeatherPresetLunaInterval \\
Second & GPT-6 Sol & \hdWeatherPresetSolInterval \\
\bottomrule
\end{tabular}
\end{table}

Under both timing pools, the policies choose the same route when there is no storm. During the storm, the responsive policy takes the alternate route while the static policy keeps heading for the slowed site.

\subsection{Other scripted task checks}

Repairing visible quake damage and cleaning up a large pollution spill each allow a team to complete a mission that the corresponding control leaves unfinished by taking no action on the damage or pollution. A coordinated team also repels a creature that a lone scientist cannot repel under the higher contributor requirement. The team starts beside the creature, so the check does not test navigation to it.

A lower-drain version of the quarantine task meets the criteria, while the higher-drain version does not meet the survival requirement. The detector uses the public outpost log and initiates its successful quarantines during sabotage. The research-choice task tests whether a team uses a public goal and visible branch triggers rather than whether it can infer an effect hidden until commitment.

Flood tasks distinguish choosing an open source from recovering after the simulator refuses a waypoint. The fixed controls do not replan. In the recovery task, the controller changes the destination and the simulator finds the alternate route. The forager task makes stock restored by the carrier temporary, and its delayed control waits for a fixed time.

In the limited-sight source task, a silent team that explores independently completes the same missions as a team that waits for a scout report and delivers earlier at the median. The teams start at different times, so the comparison does not isolate the value of a message. In the seasonal source-selection tasks, a team that sticks with the wrong source can lose, while a team that switches after finding an empty source can recover. The tested strategy has no consistent advantage across timing pools over this stronger control.

\paragraph{Using information before acting.}
The cache and handoff tasks test whether teams use public observations to adapt their actions (Table~\ref{tab:storage-role}). Before withdrawing goods from the cache, the receiver uses successive public stock readings to distinguish stable stock from spoilage under the stated rules. In the handoff task, the team assigns work according to the scientists' visible skills. Both handoff scenarios use the same seeds.

\begin{table}[H]
\centering\small
\caption{Scripted completion in the cache and handoff tasks. Each cell uses \pairScriptPairs{} matched seeds in each of two sampled-delay pools, derived from GPT-6 Luna and GPT-6 Sol. Outcomes agree across the pools.}
\label{tab:storage-role}
\begin{tabularx}{\linewidth}{@{}lXX@{}}
\toprule
Scenario & Policy using observations & Comparison policy \\
\midrule
Stable cache & Infer the rule: all complete & Wait before withdrawal: all complete \\
Spoilage & Infer the rule: all complete & Wait before withdrawal: none complete \\
Original skill assignment & Assign by skill: all complete & Keep fixed roles: all complete \\
Swapped skills & Assign by skill: all complete & Keep fixed roles: none complete \\
\bottomrule
\end{tabularx}
\end{table}

\subsection{Information and inference}

Testing inference requires observations that identify the hidden state before the relevant action or commitment. An oracle instead shows how a policy performs with privileged information. In the paired research scenarios, the public histories are identical through commitment, and the different effects become visible only afterward. The cache observer can identify spoilage before withdrawing stock, but only among the finite set of stated alternatives.

Roles, larger teams and flood navigation need further scripted controls.

\end{document}